\pdfoutput=1
\documentclass{article}
\usepackage[preprint]{cpal_2027}
\makeatletter
\renewcommand{\@notice}{}
\makeatother
\usepackage{amsmath,amssymb,amsthm,mathtools}
\usepackage{microtype,xcolor,booktabs,longtable,array,refcount,placeins}
\usepackage{pgfplots}
\usepgfplotslibrary{groupplots}
\pgfplotsset{compat=1.18}
\usepackage[colorlinks=true,allcolors=blue!40!black]{hyperref}
\newcommand{\R}{\mathbb R}
\newcommand{\dist}{\operatorname{dist}}
\newcommand{\argmin}{\operatorname*{argmin}}
\newcommand{\norm}[1]{\lVert#1\rVert}

\theoremstyle{definition}
\newtheorem{definition}{Definition}

\newtheorem{designproblem}{Learning problem}

\theoremstyle{plain}
\newtheorem{assumption}{Assumption}
\newtheorem{lemma}{Lemma}
\newtheorem{theorem}[lemma]{Theorem}
\newtheorem{corollary}[lemma]{Corollary}
\newtheorem{proposition}[lemma]{Proposition}
\title{Drift, Computation, and Prediction: Toward an\\
Optimization Foundation for Continual Learning}
\author{%
  \begin{tabular}{@{}c@{}}
    \large\bfseries Yury Demidovich \qquad Peter Richt\'{a}rik \\[4pt]
    King Abdullah University of Science and Technology (KAUST), Thuwal, Saudi Arabia
  \end{tabular}%
}
\hypersetup{
  pdftitle={Drift, Computation, and Prediction: Toward an Optimization Foundation for Continual Learning},
  pdfauthor={Yury Demidovich and Peter Richt\'{a}rik}
}
\begin{document}
\maketitle
\begin{abstract}
Continual learning must choose which observations to retain and how much
optimization to perform as their distribution changes. We study both choices
in noisy regression with a drifting coefficient and an idealized optimizer:
exact ball-proximal calls, whose radius is a step size times the gradient
norm. With changing feature covariance and irregular arrivals, a window of
recent batches attains the minimax prediction error up to conditioning
factors. For isotropic regression we prove bounds that match up to constants
when the weights, call counts, and step sizes ignore the labels. The optimal
error is a statistical term, set by data age and noise, plus a delay term,
set by the step-size bound and the call budget. At a fixed step size, the
window needed to attain it depends on whether calls may be skipped. With
smaller steps the current batch alone suffices. Below an explicit threshold
window further calls can raise the error. Without a step-size bound, one
exact call removes the delay. This separates statistical limits from
restrictions on the optimizer. Experiments with a small neural network and on
rotating MNIST show the same effect of the window outside these assumptions.
We count calls, not their computational cost.
\end{abstract}

\section{Introduction}
Continual learning asks how a learning system can adapt to successive
observations while preserving useful earlier capabilities~\cite{cl-survey}. Observations may become outdated before the system has finished processing
them. Retaining more
history reduces sampling noise but can bias predictions toward an earlier
rule. Performing more optimization fits the retained observations more
accurately, but need not improve predictions under the current rule.
For regression we prove that with too little retained history further
optimization can make predictions worse.
A foundation for these decisions must separate the error that noisy,
outdated observations make unavoidable from the error that a restricted
optimizer adds.

Foundational treatments of continual learning address feasibility and memory
\cite{perfect-memory-cl,memory-cl,memory-statistics}, compatible optima and generalization
\cite{ideal-cl}, and replay constraints~\cite{dpp-cl}. Tracking,
dynamic regret, and distributional-drift theory study moving objectives and
reference predictors~\cite{averaged-tracking,hall-willett,distributional-drift,ljung-tracking,nonstationary,zinkevich}.
Empirical studies of online continual learning examine repeated updates per
incoming batch and fixed computation budgets~\cite{rar,budgeted-cl,realtime-cl}.
Our scope is current prediction, rather than preservation of every historical
capability. We ask how retention and available optimization jointly determine
the error of a learner facing a changing prediction rule.
Parsimony~\cite{parsimony} here means a short window of sufficient statistics
and a small number of calls. Our bounds prescribe both rather than assume
them, and retaining older data or executing further calls can raise the risk.

At times $0=t_0<t_1<\cdots$, observations arrive and define a retained loss
$f_i$. During $[t_i,t_{i+1})$, the learner optimizes this fixed loss from its
current parameter. The number of calls it can make is the interval length multiplied by its
computation rate, rounded down. We study exact minimization over Euclidean
balls whose radii equal a fixed or bounded step size times the current
gradient norm. Linearizing the loss in such a ball gives a gradient step. We
keep the original loss, which separates this idealized model from questions of
approximation.

\paragraph{The central advance: separating statistical error from optimization delay.}
The error of current prediction in noisy regression has two sources. The first is statistical. The noise and the number and ages
of batches fix a
statistical term, denoted $\Psi_i$ below. Least squares on a causally chosen
window of recent batches attains it up to a conditioning factor, for changing
feature covariances and irregular arrivals. No causal estimator improves on it by more than such a
factor. The second source is the delay of the optimizer. With a small step
size, an
exact ball-proximal minimization (BPM) call covers only part of the distance
to the minimizer of the retained loss. For isotropic regression we prove that the best total error is, up to
constants, the statistical term plus a delay term. The lower bound covers all deterministic nonnegative
weights on past batches and step sizes below a bound, if neither depends on
the labels. The window we prescribe grows as the delay falls, because a slow optimizer
already averages past batches.

The delay exists only because the step size is bounded. Without a bound, one
fixed step size solves every retained loss in one exact call, so the
statistical rate proved here never requires more than one call. A bound models
gradient steps, which Proposition~\ref{prop:stream-gd}
covers only for step sizes at most $1/L$. The bounded-step result concerns this class of methods only. It does not
restrict other estimators or bound physical runtime. For changing
anisotropic covariance we prove that an explicit number of calls suffices
(Theorem~\ref{thm:stream-budget}) and claim no matching lower bound.
Calls can still matter without a bound
(Proposition~\ref{prop:spectral-rate}, Table~\ref{tab:intro-results}).
Section~\ref{sec:stream-costs} adds experiments outside these assumptions.

\begin{table}[t]\centering\small
\caption{Main results on worst-case prediction error. In the streaming model,
the noise is Gaussian and the covariance eigenvalues lie in $[\mu,L]$.
The comparisons $\asymp$ and $\gtrsim$ are up to universal constants.}
\label{tab:intro-results}
\begin{tabular*}{\linewidth}{@{}>{\raggedright\arraybackslash\bfseries}p{.205\linewidth}
  @{\hspace{10pt}}>{\raggedright\arraybackslash}p{.65\linewidth}
  @{\extracolsep{\fill}}r@{}}
\toprule
Which batches should we keep? &
Keep the most recent batches up to the cutoff in~\eqref{eq:stream-root}.
Even with irregular arrivals and changing covariances, the risk of least
squares on this window is at most $20(L/\mu)^2$ times the causal minimax risk. &
Thm.~\ref{thm:stream-minimax}\\
\midrule
How many calls suffice? &
At step size $1/\mu$, one exact call per batch recovers this least-squares
fit from any starting point. & Cor.~\ref{cor:stream-onecall}\\
\addlinespace[3pt]
& With a smaller fixed step size and bounded initial error, the budget
in~\eqref{eq:stream-needed-calls} keeps the risk within four times the upper
bound in Theorem~\ref{thm:stream-minimax}. & Thm.~\ref{thm:stream-budget}\\
\midrule
What does a step-size bound cost? &
Take covariance $aI$, equal gaps, and a step-size bound $\gamma_\star\le1/a$.
Weights, call counts, and step sizes ignore the labels. & Thm.~\ref{thm:noisy-matching}\\
\addlinespace[3pt]
& \centering$\displaystyle
\text{Optimal limiting risk}\;\asymp\;
\underbrace{\hspace{8pt}Z_{\rm iso}\hspace{8pt}}_{\text{\scriptsize statistical error}}
\;+\;\underbrace{\hspace{11pt}\mathsf a\mathsf L_m^2\hspace{11pt}}_{\text{\scriptsize squared drift over the delay}}$ &\\
\addlinespace[3pt]
& The window in~\eqref{eq:noisy-window} attains this rate. Here $\mathsf L_m$
is the delay in stages after $m$ calls at step size $\gamma_\star$. &\\
\midrule
How much history is necessary? &
Allow each loss to use only the last $W$ batches. Skipping calls can reduce
the required window by an arbitrarily large factor. Here $r_\star$ is
the window scale that balances drift and noise. & Prop.~\ref{prop:window-limit}\\
\addlinespace[5pt]
\multicolumn{3}{@{}c@{}}{%
\setlength{\tabcolsep}{4pt}%
\begin{tabular*}{\linewidth}{@{\extracolsep{\fill}}lccc@{}}
& \multicolumn{2}{c}{Step size fixed at $\gamma_\star$} &
Step size bounded by $\gamma_\star$\\
\cmidrule(lr){2-3}\cmidrule(l){4-4}
& All $m$ calls required & Calls may be skipped & Smaller steps allowed\\
\cmidrule(l){2-4}
Condition for the optimal rate & $W+\mathsf L_m\gtrsim r_\star$ &
$W(1+2\mathsf L_1)\gtrsim r_\star$ & $W\ge1$\\[3pt]
Required $W$ if $m=1$, $\mathsf L_1=k$, $r_\star=k^2$ &
$\Theta(k^2)$ & $\Theta(k)$ & $1$\\
\end{tabular*}}\\
\midrule
When do extra calls hurt? &
Fix a uniform window of $h$ batches. For covariance $aI$ and fixed
step size $\gamma_\star<1/a$, let $h_{\rm c}^2(h_{\rm c}-1)=2r_\star^3$.
If $h<h_{\rm c}$, extra calls eventually raise the risk.
If $h\ge h_{\rm c}$, every extra call lowers it. & Cor.~\ref{cor:noisy-window-threshold}\\
\addlinespace[3pt]
& For fixed anisotropic covariance $H$ and step size
$0<\gamma\le1/\lambda_{\max}(H)$, the risk eventually rises with each
further gradient step for every fixed $h$. & Cor.~\ref{cor:aniso-late-steps}\\
\midrule
Can more calls help without a step-size bound? &
In a separate example with curvature ratio $\rho$, signal and noise
lie in different directions and have equal weights. $O(\log\rho)$ calls improve
on the best single call by a factor of order $\rho/(\log\rho)^2$. &
Prop.~\ref{prop:spectral-rate}\\
\bottomrule
\end{tabular*}
\end{table}

\paragraph{What is inherited and what is added.}
Local averaging, minimax estimation under drift, and the classical cube-root
bias--variance balance are established~\cite{donoho-recovery,mazzetto-drift}.
Nonstationary regression also has dynamic-regret guarantees~\cite{moroshko-drift};
our criterion is the prediction error right after the present batch is
received.
The brox--prox relation and the radius scaled by the gradient norm are
inherited from BPM~\cite{brox,sharper-bpm}. What we add is a link between causal retention in physical time and a
statistical benchmark and, for the policies of
Definition~\ref{def:noisy-policy}, a proof of how a restriction on exact calls
changes that benchmark.
The lower bound covers all deterministic retention weights that ignore the
labels, and so goes beyond the evaluation of one exponential average. Its ingredients belong
to classical minimax filtering~\cite{minimax-filter}, and in the isotropic
model each exact BPM call even equals a gradient step. We therefore claim the
characterization of retention and number of calls for this restricted class,
and no new filter.
Our rule discards old sufficient statistics and supplies a sufficient number of calls; neither is proved to be minimal in
general. Convex guarantees without an upper curvature bound are in the supplement; the
matching statistical claims here are for quadratic losses.

\section{A causal regression problem and its oracle}\label{sec:stream-model}
At each arrival time $t_i$ the learner receives a batch of features (its
design) and responses (labels), retains some recent batches, and makes $m_i$ exact calls
on their loss; its output $x_{i+1}$ is judged against the current coefficient
$\theta_i$.
Fix integers $d\ge1$, $n\ge d$, known constants $0<\mu\le L$, $\sigma>0$,
$v\ge0$, and deterministic arrival times $0=t_0<t_1<\cdots\to\infty$.
Write $I$ for the identity, $[z]_+:=\max\{z,0\}$,
$\norm{x}:=\sqrt{x^\top x}$, and $\norm{x}_H:=\sqrt{x^\top Hx}$.
The order $H\preceq G$ means that $G-H$ is positive semidefinite.
Write $\operatorname{tr}$ for matrix trace, and $\lambda_{\min},\lambda_{\max}$
for the smallest and largest eigenvalues of a symmetric matrix.

\begin{assumption}[Observations and distribution drift]\label{ass:stream-data}
Batch $j$ consists of $n$ feature--response pairs, collected as a deterministic
matrix $A_j\in\R^{n\times d}$ and a response vector $Y_j\in\R^n$, with
\begin{equation}\label{eq:stream-data}
H_j:=A_j^\top A_j/n,\qquad \mu I\preceq H_j\preceq LI,\qquad
Y_j:=A_j\theta_j+\epsilon_j,\quad
\epsilon_j\sim\mathcal N(0,\sigma^2I_n).
\end{equation}
The noises are independent across batches. The unknown deterministic
coefficient path belongs to
\begin{equation}\label{eq:stream-paths}
\Theta_v:=\{(\theta_j)_{j\ge0}:\theta_j\in\R^d,
\ \norm{\theta_{j+1}-\theta_j}\le v(t_{j+1}-t_j)\ \text{for every }j\ge0\}.
\end{equation}
There is no bound on $\theta_0$. At time $t_j$, the learner receives $A_j,Y_j$;
it has no future responses or future covariance matrices.
\end{assumption}
Covariances may change arbitrarily within the stated bounds. The speed $v$ bounds the change of the coefficient per unit of physical time. Every batch is full rank;
unobserved directions and singular covariances require different guarantees.

A fresh test feature at stage $i$ has mean zero and covariance $H_i$; its
conditional mean response is its inner product with $\theta_i$, with independent
mean-zero noise of finite variance. Thus the squared prediction error in excess
of the irreducible test noise is $\norm{x-\theta_i}_{H_i}^2$.
Expectations below concern training noise and any independent algorithmic
randomness. Define $\nu^2:=\sigma^2/n$, $\mathsf s:=d\nu^2$, and
$\chi:=L/\mu$. A causal estimator at stage $i$ is any measurable function of
$(A_j,Y_j)_{j\le i}$ and independent randomness. Our statistical benchmark is
\begin{equation}\label{eq:stream-minimax-def}
\mathfrak R_i:=\inf_{\widehat\theta_i\ \mathrm{causal}}
\ \sup_{\theta\in\Theta_v}
\mathbb E_\theta\norm{\widehat\theta_i-\theta_i}_{H_i}^2.
\end{equation}
The covariance and arrival histories are fixed in this comparison. The
benchmark is taken stage by stage; the least favorable path may change with $i$.

\paragraph{Retained loss and the exact-call oracle.}
Choose a nonempty suffix $\mathcal J_i\subseteq\{0,\ldots,i\}$ without using
responses, and let $h_i:=|\mathcal J_i|$. Its loss, curvature, and minimizer are
\begin{equation}\label{eq:stream-loss}
\begin{aligned}
f_i(x)&:=\frac1{2nh_i}\sum_{j\in\mathcal J_i}\norm{A_jx-Y_j}^2,
&M_i&:=\sum_{j\in\mathcal J_i}H_j,\qquad G_i:=M_i/h_i,\\
c_j&:=A_j^\top Y_j/n,
&s_i&:=M_i^{-1}\sum_{j\in\mathcal J_i}c_j.
\end{aligned}
\end{equation}
Here $s_i$ is an empirical minimizer; $\theta_i$ is the current population
coefficient. They differ even when optimization is exact.
For an incoming parameter $x_i$, a supplied step size (multiplier) $\gamma>0$, and
$m_i$ calls, ball-proximal minimization (BPM) uses the broximity operator
of~\cite{brox}:
\begin{equation}\label{eq:stream-brox}
\begin{aligned}
y_{i,0}&:=x_i,\qquad r_{i,k}:=\gamma\norm{\nabla f_i(y_{i,k})},\\
y_{i,k+1}&\in\argmin_{\norm{y-y_{i,k}}\le r_{i,k}}f_i(y)
\quad(0\le k<m_i),\qquad x_{i+1}:=y_{i,m_i}.
\end{aligned}
\end{equation}
A policy may stop early and return its last iterate; the fixed-budget
analysis uses all $m_i$ calls. Balls are minimized exactly; zero-radius balls
return their center. Quadratic
strict convexity makes the output unique. The first-order Taylor loss on this
ball is minimized at $y_{i,k}-\gamma\nabla f_i(y_{i,k})$ when the gradient
is nonzero, which motivates the radius. Theorem~\ref{thm:stream-budget} holds
for such gradient steps when $\gamma\le1/L$ (Proposition~\ref{prop:stream-gd});
the one-call result, Corollary~\ref{cor:stream-onecall}, does not.

If $\kappa_i>0$ is the available call rate during stage $i$, define
\begin{equation}\label{eq:stream-clock}
\tau_i:=t_{i+1}-t_i,\qquad m_i:=\lfloor\kappa_i\tau_i\rfloor\ge1.
\end{equation}
The learner knows $\tau_i$ and $\kappa_i$. The coefficient moves by at most
$v\tau_i$ during the stage, whatever $m_i$ is. Call counts exclude data processing and
internal solves; Section~\ref{sec:stream-costs} accounts for those operations
separately. The prediction target at the end of stage $i$ is $\theta_i$,
corresponding to the loss optimized during that interval.

\section{How much recent history is sufficient?}\label{sec:stream-minimax}
Old batches describe an earlier coefficient and bias the estimate; an average
of few batches is noisy. Among windows of the $h$ most recent batches, whose
oldest has age $t_i-t_{i-h+1}$, the best balance is
\begin{equation}\label{eq:stream-window-scale}
 \Psi_i:=\min_{1\le h\le i+1}
 \{L v^2(t_i-t_{i-h+1})^2+\mathsf s/h\}.
\end{equation}
The first term is the squared drift over the oldest age; the second is the
noise after averaging $h$ batches. Conditioning enters the risk bounds below
through $\chi=L/\mu$, and only observed arrival times are used. The rule below
attains the order of $\Psi_i$ and never needs a batch it has discarded.

Define $a_i>0$ as the unique solution of
\begin{equation}\label{eq:stream-root}
\sum_{j=0}^i[a_i-v(t_i-t_j)]_+^2=\frac{\mathsf s}{4L},
\qquad \mathcal J_i:=\{j\le i:v(t_i-t_j)<a_i\}.
\end{equation}
The left side is continuous, strictly increasing for positive $a_i$, starts
at zero, and tends to infinity. The rule keeps the batches whose
coefficients lie within $a_i$ of $\theta_i$ on every path;
Theorem~\ref{thm:stream-minimax} shows that $a_i$ is the accuracy attainable
at stage $i$, up to conditioning. The rule uses past times and supplied
$(v,\mathsf s,L)$ only. It keeps all batches when $v=0$.
When $v>0$, its cutoff is $\ell_i:=t_i-a_i/v$.

\begin{theorem}[Causal retention and a matching statistical scale]\label{thm:stream-minimax}
Under Assumption~\ref{ass:stream-data}, for every fixed admissible covariance
and arrival sequence and every stage $i\ge0$, the estimator in
\eqref{eq:stream-loss} using \eqref{eq:stream-root} satisfies
\begin{equation}\label{eq:stream-minimax}
\frac{\mu a_i^2}{4}\le\mathfrak R_i
\le\sup_{\theta\in\Theta_v}\mathbb E_\theta\norm{s_i-\theta_i}_{H_i}^2
\le 5\chi L a_i^2.
\end{equation}
The lower bound allows all causal estimators, arbitrary retention, and unlimited
computation. The upper/lower ratio is $20\chi^2$; constants and dependence on
$\chi$ are not claimed optimal. For $v>0$, $\ell_{i+1}\ge\ell_i$, so a discarded
batch is never needed again.
\end{theorem}
\begin{proof}
Let $d_j:=\theta_j-\theta_i$ and $b:=M_i^{-1}\sum_{j\in\mathcal J_i}H_jd_j$.
Independence of batch noises and \eqref{eq:stream-data} give
\begin{equation}\label{eq:stream-risk-decomp}
\mathbb E\norm{s_i-\theta_i}_{H_i}^2
\overset{\eqref{eq:stream-data},\eqref{eq:stream-loss}}{=}\norm b_{H_i}^2+
\nu^2\operatorname{tr}(H_iM_i^{-1}).
\end{equation}
Weighted least-squares projection, or expansion of
$\sum_j\norm{d_j-b}_{H_j}^2\ge0$, gives
\begin{equation}\label{eq:stream-bias-bound}
\begin{aligned}
\norm b^2&\overset{\eqref{eq:stream-data}}{\le}
\frac{1}{\mu h_i}\sum_{j\in\mathcal J_i}\norm{d_j}_{H_j}^2\\
&\overset{\eqref{eq:stream-data},\eqref{eq:stream-paths}}{\le}
\frac{\chi v^2}{h_i}\sum_{j\in\mathcal J_i}(t_i-t_j)^2
\overset{\eqref{eq:stream-root}}{\le}\chi a_i^2.
\end{aligned}
\end{equation}
Moreover, \eqref{eq:stream-root} implies $\mathsf s/(4L)\le h_i a_i^2$.
Since $M_i\succeq\mu h_i I$, the Euclidean noise variance is at most
$\mathsf s/(\mu h_i)\le4\chi a_i^2$. Multiplying the Euclidean risk by $L$
proves the upper bound in \eqref{eq:stream-minimax}.

For the lower bound, put $\psi_j:=[a_i-v(t_i-t_j)]_+$ for $0\le j\le i$.
For each sign vector $\omega\in\{-1,1\}^d$, choose
$\theta_j^\omega:=\psi_j\omega/\sqrt d$ and extend constantly after stage $i$.
These paths belong to $\Theta_v$. Let $P_\omega$ be the law of all responses
through $i$. If $\omega^{(k)}$ differs only in coordinate $k$, their Gaussian
Kullback--Leibler divergence satisfies
\begin{equation}\label{eq:stream-kl}
\mathrm{KL}(P_\omega,P_{\omega^{(k)}})
\overset{\eqref{eq:stream-data}}{=}\frac{2}{d\nu^2}
\sum_{j=0}^i\psi_j^2(H_j)_{kk}
\overset{\eqref{eq:stream-root}}{\le}\frac12.
\end{equation}
Pinsker's inequality bounds their total variation distance by $1/2$.
Under uniform signs, every test for coordinate $k$ therefore errs with
probability at least $1/4$. A wrong estimated sign incurs squared coordinate
error at least $a_i^2/d$. Summing over coordinates gives Euclidean risk at
least $a_i^2/4$ for some sign vector; $H_i\succeq\mu I$ gives the lower bound.
This argument also permits randomized estimators.

Finally, for $v>0$, the cutoff solves
$\sum_{j\le i}(t_j-\ell_i)_+^2=\mathsf s/(4Lv^2)$.
Adding the next batch increases the left side at the old cutoff. Restoring
the same value requires a nondecreasing cutoff.
\end{proof}

\paragraph{The statistical term $\Psi_i$.}
For any $1\le h\le i+1$, set $b_h:=v(t_i-t_{i-h+1})$.
The last $h$ summands of \eqref{eq:stream-root} imply
$a_i\le b_h+\sqrt{\mathsf s/(4Lh)}$. Squaring and minimizing gives
\begin{equation}\label{eq:stream-root-comparison}
 La_i^2\overset{\eqref{eq:stream-root},\eqref{eq:stream-window-scale}}{\le}2\Psi_i.
\end{equation}
For the rule's own suffix, $b_{h_i}<a_i$ and
$\mathsf s/h_i\le4La_i^2$, so
\begin{equation}\label{eq:stream-window-upper}
 \Psi_i\overset{\eqref{eq:stream-root},\eqref{eq:stream-window-scale}}{\le}5La_i^2.
\end{equation}
Consequently
\begin{equation}\label{eq:stream-general-window-rate}
 \frac{\Psi_i}{20\chi}
 \overset{\eqref{eq:stream-window-upper},\eqref{eq:stream-minimax}}{\le}\mathfrak R_i
 \overset{\eqref{eq:stream-minimax},\eqref{eq:stream-root-comparison}}{\le}
 10\chi\Psi_i.
\end{equation}
Thus $\Psi_i$ is the best achievable risk up to conditioning factors, and the
rule attains it without ever restoring a discarded batch.

\paragraph{Interpretation and boundary cases.}
The lower bound describes the uncertainty that remains after all observations
to date have been seen. It holds for every optimization method and radius.
For $v=0$, all batches are retained and, more sharply,
$\mathfrak R_i=\nu^2\operatorname{tr}(H_i(\sum_{j=0}^iH_j)^{-1})$:
pooled least squares attains it, and a diffuse Gaussian prior proves the reverse
inequality (Appendix~\ref{app:stream-boundaries}). For zero observation noise,
excluded from Assumption~\ref{ass:stream-data}, the current full-rank batch
identifies $\theta_i$ exactly and retaining that batch suffices.

For equally spaced arrivals $t_i=i\tau$, put $N:=i+1$ and $\delta:=v\tau$.
Appendix~\ref{app:stream-clock-proof} proves
\begin{equation}\label{eq:stream-rate}
\mathfrak R_i\asymp_{\chi}
\max\left\{\frac{\mathsf s}{N},\,
\min\{\mathsf s,(L\delta^2\mathsf s^2)^{1/3}\}\right\},
\end{equation}
where $\asymp_\chi$ means equality up to constants depending only on $\chi$.
For $v>0$, the balance retains order
$(\mathsf s/(L\delta^2))^{1/3}$ batches, truncated to $[1,N]$;
$\Psi_i$ extends this classical rate to irregular arrivals.

Appendix~\ref{app:stream-average} proves a lower bound for the risk averaged
over a finite horizon, using a single path.

\section{When are more optimization calls needed?}\label{sec:stream-computation}
With step size $1/\mu$, one exact call per stage attains the accuracy of
Theorem~\ref{thm:stream-minimax} (Corollary~\ref{cor:stream-onecall}). For a
smaller prescribed step size, Theorem~\ref{thm:stream-budget} gives a number
of calls that is enough.
\begin{lemma}[Inherited exact-call contraction]\label{lem:stream-contract}
Let $\gamma,\mu_f>0$ and let differentiable $f:\R^d\to\R$ have minimizer $s$
and satisfy $f(z)\ge f(x)+\nabla f(x)^\top(z-x)+\mu_f\norm{z-x}^2/2$
for every $x,z\in\R^d$. One exact call with radius
$\gamma\norm{\nabla f(x)}$ returns $u$ satisfying
\begin{equation}\label{eq:stream-contraction}
\norm{u-s}\le[1-\gamma\mu_f]_+\norm{x-s}.
\end{equation}
In particular, $\gamma\ge1/\mu_f$ gives $u=s$.
\end{lemma}
\begin{proof}
Strong convexity implies $\norm{\nabla f(x)}\ge\mu_f\norm{x-s}$,
which proves attainment when $\gamma\mu_f\ge1$. Otherwise consider a
nonoptimal output. Ball optimality gives $x-u=\eta\nabla f(u)$ and
$\norm{x-u}=\gamma\norm{\nabla f(x)}$. Strong gradient monotonicity and
Cauchy--Schwarz imply
$\norm{\nabla f(u)}\le(1-\gamma\mu_f)\norm{\nabla f(x)}$, hence
$\eta\ge\gamma/(1-\gamma\mu_f)$. Again using strong monotonicity,
$\norm{x-s}\norm{u-s}\ge(1+\eta\mu_f)\norm{u-s}^2$.
Division gives \eqref{eq:stream-contraction}; optimal outputs are immediate.
This is the existing BPM geometry~\cite{brox,sharper-bpm}.
\end{proof}

\begin{corollary}[One-call statistical sufficiency]\label{cor:stream-onecall}
Under Assumption~\ref{ass:stream-data}, use the retention rule
\eqref{eq:stream-root} and the single fixed multiplier $\gamma:=1/\mu$.
For any incoming parameters and at least one call per stage,
$x_{i+1}=s_i$, and \eqref{eq:stream-minimax} applies to the outputs.
Thus one call already attains the minimax scale within $20\chi^2$;
allowing arbitrary per-call retuning or further calls cannot improve its order
for fixed $\chi$. This statement does not assert optimal constants or runtime.
\end{corollary}
Indeed, $G_i\succeq\mu I$, so Lemma~\ref{lem:stream-contract} applies.
The choice of $\gamma$ uses the constant $\mu$ and no knowledge of $s_i$.

\paragraph{A smaller prescribed step size.}
Fix $\gamma>0$ in advance. For the retained window define the deterministic
statistical envelope and contraction factor
\begin{equation}\label{eq:stream-b-envelope}
 b_i^2:=\frac{\chi v^2}{h_i}\sum_{j\in\mathcal J_i}(t_i-t_j)^2
       +\nu^2\operatorname{tr}(M_i^{-1}),\qquad
 q_i:=[1-\gamma\lambda_{\min}(G_i)]_+.
\end{equation}
The proof of Theorem~\ref{thm:stream-minimax} gives
$\mathbb E\norm{s_i-\theta_i}^2\le b_i^2\le5\chi a_i^2$.
In Theorem~\ref{thm:stream-budget}, $d_i$ and $U_i$ bound the root-mean-square
error at the start and at the end of stage $i$. Only this statement needs an
initialization bound $\norm{x_0-\theta_0}\le b_{\rm init}$, because with $q_i>0$ no finite number of calls corrects an
unbounded initial error.

\begin{theorem}[A retention--budget--prediction certificate]\label{thm:stream-budget}
Use \eqref{eq:stream-root} and a fixed $\gamma>0$.
Under Assumption~\ref{ass:stream-data} and the initialization bound, set
\begin{equation}\label{eq:stream-rms-recursion}
 d_0:=b_{\rm init},\qquad
 U_i:=q_i^{m_i}d_i+(1+q_i^{m_i})b_i,\qquad
 d_{i+1}:=U_i+v\tau_i.
\end{equation}
Then every coefficient path satisfying these assumptions obeys
$\mathbb E\norm{x_{i+1}-\theta_i}_{H_i}^2\le L U_i^2$ for all $i\ge0$.
In particular, $U_i\le2b_i$ whenever
\begin{equation}\label{eq:stream-needed-calls}
 m_i\ge m_i^{\rm req}:=
 \begin{cases}
 1,&q_i=0,\\
 \displaystyle\max\!\left\{1,
 \left\lceil\frac{\log(1+d_i/b_i)}{-\log q_i}\right\rceil\right\},&0<q_i<1.
 \end{cases}
\end{equation}
At each such stage the prediction error is at most $20\chi L a_i^2$.
For physical budgets, the sufficient condition is
$\lfloor\kappa_i\tau_i\rfloor\ge m_i^{\rm req}$.
\end{theorem}
\begin{proof}
Use the norm $\|Z\|_{L^2}:=(\mathbb E\norm Z^2)^{1/2}$ for random vectors.
Inductively $\|x_i-\theta_i\|_{L^2}\le d_i$. Repeated contraction and the
triangle inequality in this norm give
\begin{equation}\label{eq:stream-correlated-proof}
\begin{aligned}
\|x_{i+1}-\theta_i\|_{L^2}
&\overset{\eqref{eq:stream-contraction}}{\le}
 q_i^{m_i}\|x_i-s_i\|_{L^2}+b_i\\
&\overset{\eqref{eq:stream-b-envelope}}{\le}q_i^{m_i}(d_i+b_i)+b_i
\overset{\eqref{eq:stream-rms-recursion}}{=}U_i.
\end{aligned}
\end{equation}
The next coefficient change is at most $v\tau_i$. No independence between
$x_i$ and $s_i$ is used, so overlapping windows cause no missing covariance
term. Condition \eqref{eq:stream-needed-calls} gives
$q_i^{m_i}(d_i+b_i)\le b_i$, and $H_i\preceq LI$ finishes the proof.
\end{proof}
This number of calls is sufficient; we do not show that it is necessary. The substitutes $b_i:=\sqrt{5\chi}a_i$ and
$q_i:=[1-\gamma\mu]_+$ avoid matrix computations. More calls lower $U_i$; the
error itself need not fall (Section~\ref{sec:noisy-matching}).

\section{Matching noisy retention--computation bounds}\label{sec:noisy-matching}
Theorem~\ref{thm:stream-budget} is an upper bound obtained from triangle
inequalities. Fixing every covariance at $aI$, with $a>0$ unrelated to $a_i$ in
\eqref{eq:stream-root}, isolates the effect of computation, and upper and lower bounds then match up to constants (Theorem~\ref{thm:noisy-matching}). The
comparison is among methods whose weights, call counts, and step sizes
ignore the labels.

\begin{definition}[Policies compared in the noisy bound]\label{def:noisy-policy}
Fix a deterministic $x_0\in\R^d$, finite $B\ge0$, and $0<\gamma_\star\le1/a$. Restrict
Assumption~\ref{ass:stream-data} to $H_i=aI$ (take $\mu=L=a$), and put
$\Theta_{v,B}:=\{\theta\in\Theta_v:\norm{\theta_0-x_0}\le B\}$.
The independent batch estimates are $z_j:=c_j/a$, with
$z_j\sim\mathcal N(\theta_j,\nu^2I/a)$.
At stage $i$ a policy chooses nonnegative weights $w_{ij}$, $0\le j\le i$,
summing to one, and optimizes
$f_i(x):=(a/2)\sum_{j\le i}w_{ij}\norm{x-z_j}^2$.
The weights stay fixed throughout the stage. The policy executes at most
$m_i$ exact brox calls and returns the last iterate. Budgets are deterministic.
Weights, executed counts, and multipliers are deterministic functions only of
supplied constants, designs, and known clock/budget information, using the
same rule for every coefficient path. They cannot use responses, iterates,
or estimates fitted from responses, including earlier batches.
The fixed class uses $\gamma_{i,k}=\gamma_\star$ at every executed call;
the capped class permits $0<\gamma_{i,k}\le\gamma_\star$.
Both classes may retain all previous batches. No extrapolation or additional
output estimator is allowed. Weight selection, storage, and internal ball
solves are not counted as brox calls.
\end{definition}
The restriction is on these choices only; gradients, radii, and outputs still
depend on the labels. It is stronger than fixing the choices before the current batch arrives, since the noise of earlier batches must not
influence them either
(Appendix~\ref{app:noisy-independence}).

For an executed count $k_i\in\{0,\ldots,m_i\}$, let
$Q_i:=\prod_{k=0}^{k_i-1}(1-a\gamma_{i,k})$, with empty product one.
Writing $s_i:=\sum_{j\le i}w_{ij}z_j$, the exact isotropic update is
\begin{equation}\label{eq:noisy-main-stage}
 x_{i+1}\overset{\eqref{eq:stream-brox}}{=}Q_i x_i+(1-Q_i)s_i.
\end{equation}
Indeed, each call moves toward $s_i$ by the fraction $a\gamma_{i,k}$; since
$\nabla f_i(y)=a(y-s_i)$, its output is the gradient step
$y-\gamma_{i,k}\nabla f_i(y)$. This identity holds only for this isotropic
quadratic and $\gamma_{i,k}\le1/a$. Thus $x_{i+1}$ averages the previous
iterate and the weighted mean $s_i$ with weights $Q_i$ and $1-Q_i$, so a slow optimizer (large $Q_i$) leaves
weight on old batches. The $k_i$ calls together equal one gradient step of size
$(1-Q_i)/a$, which can exceed $\gamma_\star$.

\paragraph{A matching rate and an explicit window.}
Now take $t_i=i\tau$, $m_i=m\ge1$, and $v>0$. Define
\begin{equation}\label{eq:noisy-scales}
\begin{gathered}
 \delta:=v\tau,\quad \mathsf a:=a\delta^2,\quad
 Q_\star:=(1-a\gamma_\star)^m,\quad \mathsf L_m:=Q_\star/(1-Q_\star),\\
 Z_{\rm iso}:=\min\{\mathsf s,(\mathsf a\mathsf s^2)^{1/3}\},\qquad
 r_\star:=(\mathsf s/\mathsf a)^{1/3}.
\end{gathered}
\end{equation}
$Z_{\rm iso}$ is the order of the statistical term of
Section~\ref{sec:stream-minimax} here, $r_\star$ the window balancing drift
and noise, and $\mathsf L_m$ the delay in stages.
For either class $\Pi_m$, define the best limiting risk on the least favorable path,
\begin{equation}\label{eq:noisy-policy-risk}
 \mathcal R_m(\Pi_m):=\inf_{\pi\in\Pi_m}\sup_{\theta\in\Theta_{v,B}}
 \limsup_{i\to\infty}\mathbb E_\theta\norm{x_{i+1}^{\pi}-\theta_i}_{aI}^2.
\end{equation}
\begin{theorem}[Noisy bounds for fixed or capped multipliers]\label{thm:noisy-matching}
Under these assumptions, for each of the two classes separately,
\begin{equation}\label{eq:noisy-matching}
 \frac{Z_{\rm iso}+\mathsf a\mathsf L_m^2}{17}
 \le\mathcal R_m(\Pi_m)
 \le2(Z_{\rm iso}+\mathsf a\mathsf L_m^2).
\end{equation}
More precisely, the lower bound is
$\max\{Z_{\rm iso}/16,\mathsf a\mathsf L_m^2\}$.
A policy satisfying the upper bound executes all $m$ calls
with $\gamma_\star$ and retains the most recent
\begin{equation}\label{eq:noisy-window}
 h_m:=\begin{cases}1,&r_\star\le1,\\
 \max\{1,\lceil2(r_\star-\mathsf L_m)\rceil\},&r_\star>1
 \end{cases}
\end{equation}
batches uniformly, truncated to the available history during startup.
The constants do not depend on $d,m,B,\gamma_\star$, or the drift/noise scales.
\end{theorem}
Appendix~\ref{app:noisy-matching-proof} proves the theorem. Every policy
outputs a deterministic weighted average of $x_0$ and the batch estimates. On
the straight path $\theta_j=x_0-(B+j\delta)u$, with $u$ a unit vector, the mean
age of this average sets the bias and its squared weights set the variance.
Each stage keeps at least the fraction $Q_\star$ of the previous iterate, so
the mean age is at least $\mathsf L_m$ in the limit, and an average of small
mean age cannot have small variance. For the upper bound, a uniform window $h$
with all $m$ calls at $\gamma_\star$ has, on the least favorable path, the
exact limiting risk
\begin{equation}\label{eq:noisy-window-risk-main}
 \mathsf a[\mathsf L_m+(h-1)/2]^2+\mathsf s\mathsf V_h(Q_\star),\qquad
 \mathsf V_h(Q):=\frac{1-Q}{1+Q}\,
 \frac{h+2\sum_{l=1}^{h-1}(h-l)Q^l}{h^2}.
\end{equation}
The first term is the squared drift over the mean age of what the iterate
holds, which is the delay plus half the window. The second is the noise left
after averaging by the window and by the optimizer, and $\mathsf
V_h(Q)\le\min\{1/h,(1-Q)/(1+Q)\}$.

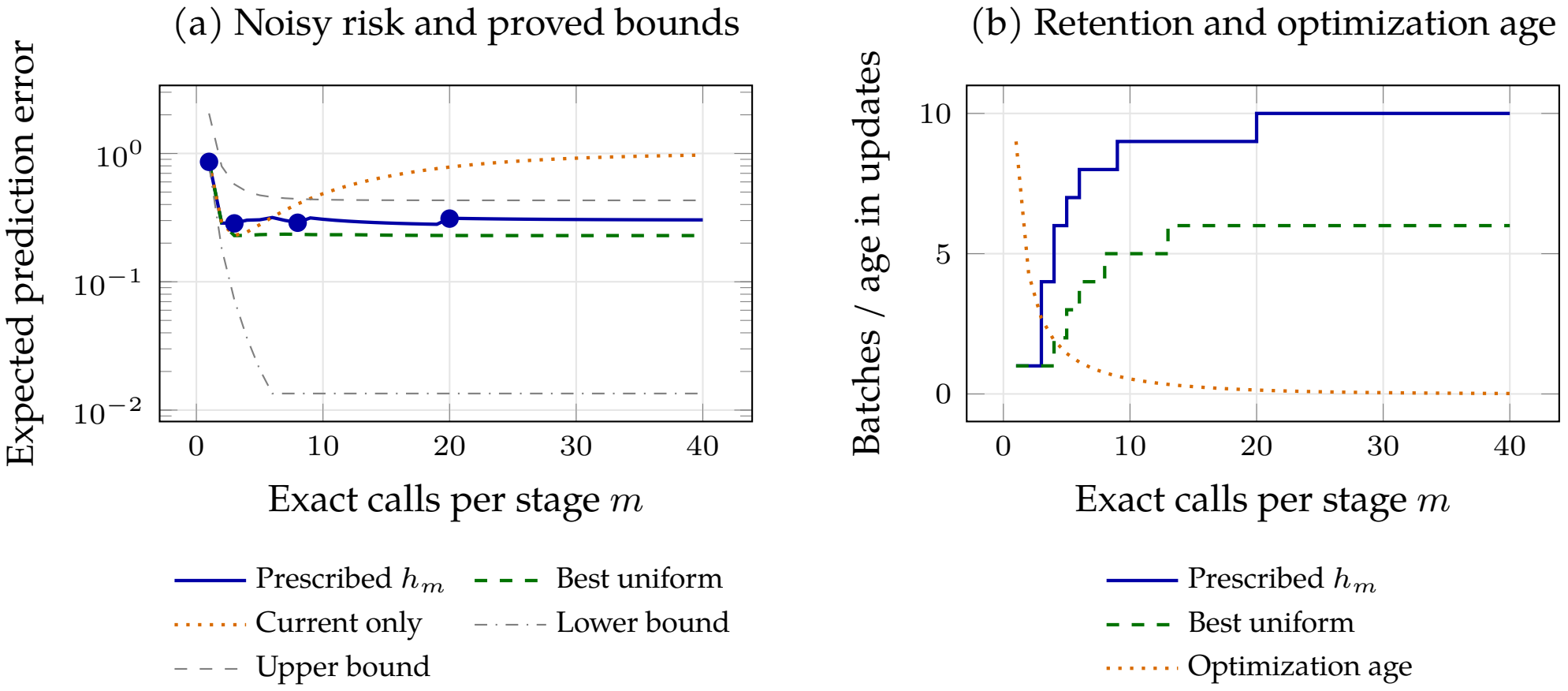
\begin{figure}[!t]\centering
\begin{tikzpicture}
\begin{groupplot}[group style={group size=2 by 1,horizontal sep=1.8cm},width=.43\linewidth,height=4.4cm,tick label style={font=\scriptsize},label style={font=\small},title style={font=\small},legend style={font=\scriptsize,draw=none,fill=none,at={(0.5,-0.38)},anchor=north,/tikz/every even column/.append style={column sep=4pt}},legend cell align=left,grid=major,grid style={black!10}]
\nextgroupplot[title={(a) Noisy risk and proved bounds},xlabel={Exact calls per stage $m$},ylabel={Expected prediction error},ymode=log,legend columns=2]
\addplot[blue!65!black,thick] coordinates {(1,0.8626315789) (2,0.286717528) (3,0.2860115311) (4,0.3020608298) (5,0.3040877757) (6,0.3167615164) (7,0.3007538292) (8,0.2896281819) (9,0.3144531363) (10,0.3070040353) (11,0.3011938992) (12,0.2965696061) (13,0.2928284103) (14,0.2897605862) (15,0.2872164181) (16,0.2850862917) (17,0.2832882049) (18,0.2817596635) (19,0.280452267) (20,0.3126798355) (21,0.3114936772) (22,0.3104615657) (23,0.3095603114) (24,0.3087708494) (25,0.3080773801) (26,0.307466714) (27,0.3069277681) (28,0.3064511733) (29,0.3060289655) (30,0.3056543415) (31,0.3053214624) (32,0.3050252964) (33,0.3047614901) (34,0.3045262642) (35,0.3043163265) (36,0.3041288015) (37,0.3039611698) (38,0.3038112196) (39,0.3036770039) (40,0.3035568057)};\addlegendentry{Prescribed $h_m$}
\addplot[green!45!black,dashed,thick] coordinates {(1,0.8626315789) (2,0.286717528) (3,0.2291009841) (4,0.2299260698) (5,0.2329772059) (6,0.2341982974) (7,0.2349446897) (8,0.2343003982) (9,0.2331485831) (10,0.2326882097) (11,0.2326219834) (12,0.2327840609) (13,0.2322763037) (14,0.2314685895) (15,0.2308587135) (16,0.2303962557) (17,0.2300448877) (18,0.2297779491) (19,0.2295755818) (20,0.2294228162) (21,0.2293082594) (22,0.2292231754) (23,0.2291608258) (24,0.22911599) (25,0.2290846107) (26,0.2290635279) (27,0.229050278) (28,0.22904294) (29,0.229040017) (30,0.2290403449) (31,0.2290430203) (32,0.2290473453) (33,0.2290527831) (34,0.2290589234) (35,0.2290654555) (36,0.2290721466) (37,0.2290788246) (38,0.229085365) (39,0.2290916798) (40,0.2290977096)};\addlegendentry{Best uniform}
\addplot[orange!85!black,dotted,thick] coordinates {(1,0.8626315789) (2,0.286717528) (3,0.2291009841) (4,0.2440543919) (5,0.2782661024) (6,0.3188237138) (7,0.3613134061) (8,0.4038573131) (9,0.4455238664) (10,0.4857990625) (11,0.5243808912) (12,0.5610890174) (13,0.5958206308) (14,0.6285265265) (15,0.6591967367) (16,0.6878509945) (17,0.7145318276) (18,0.739299212) (19,0.7622262481) (20,0.7833955753) (21,0.8028963705) (22,0.8208218352) (23,0.8372671077) (24,0.8523275487) (25,0.8660973586) (26,0.8786684852) (27,0.8901297848) (28,0.9005664013) (29,0.9100593309) (30,0.9186851415) (31,0.9265158203) (32,0.9336187244) (33,0.940056614) (34,0.9458877495) (35,0.9511660366) (36,0.9559412066) (37,0.9602590211) (38,0.9641614918) (39,0.9676871085) (40,0.9708710695)};\addlegendentry{Current only}
\addplot[gray,dashdotted] coordinates {(1,0.81) (2,0.1817451524) (3,0.07236298525) (4,0.03639784941) (5,0.02079199066) (6,0.01346521681) (7,0.01346521681) (8,0.01346521681) (9,0.01346521681) (10,0.01346521681) (11,0.01346521681) (12,0.01346521681) (13,0.01346521681) (14,0.01346521681) (15,0.01346521681) (16,0.01346521681) (17,0.01346521681) (18,0.01346521681) (19,0.01346521681) (20,0.01346521681) (21,0.01346521681) (22,0.01346521681) (23,0.01346521681) (24,0.01346521681) (25,0.01346521681) (26,0.01346521681) (27,0.01346521681) (28,0.01346521681) (29,0.01346521681) (30,0.01346521681) (31,0.01346521681) (32,0.01346521681) (33,0.01346521681) (34,0.01346521681) (35,0.01346521681) (36,0.01346521681) (37,0.01346521681) (38,0.01346521681) (39,0.01346521681) (40,0.01346521681)};\addlegendentry{Lower bound}
\addplot[gray,dashed] coordinates {(1,2.050886938) (2,0.7943772427) (3,0.5756129085) (4,0.5036826368) (5,0.4724709193) (6,0.4566152646) (7,0.4476973475) (8,0.4423123713) (9,0.4388865741) (10,0.4366187149) (11,0.4350698352) (12,0.4339852212) (13,0.4332100752) (14,0.4326466844) (15,0.4322313897) (16,0.4319215965) (17,0.4316881499) (18,0.4315107004) (19,0.4313748019) (20,0.4312700473) (21,0.4311888418) (22,0.43112558) (23,0.4310760832) (24,0.4310372087) (25,0.4310065743) (26,0.4309823616) (27,0.4309631743) (28,0.4309479339) (29,0.4309358035) (30,0.4309261306) (31,0.4309184048) (32,0.4309122251) (33,0.4309072757) (34,0.430903307) (35,0.4309001213) (36,0.4308975619) (37,0.4308955038) (38,0.4308938477) (39,0.4308925141) (40,0.4308914396)};\addlegendentry{Upper bound}
\addplot[blue!65!black,only marks,forget plot,mark=*,error bars/.cd,y dir=both,y explicit] coordinates {(1,0.8600779515) +- (0,0.005947491326) (3,0.2850779406) +- (0,0.004520337226) (8,0.2884259308) +- (0,0.004500975783) (20,0.3106224751) +- (0,0.004519927538)};
\nextgroupplot[title={(b) Retention and optimization age},xlabel={Exact calls per stage $m$},ylabel={Batches / age in updates},legend columns=1]
\addplot[blue!65!black,thick,const plot] coordinates {(1,1) (2,1) (3,4) (4,6) (5,7) (6,8) (7,8) (8,8) (9,9) (10,9) (11,9) (12,9) (13,9) (14,9) (15,9) (16,9) (17,9) (18,9) (19,9) (20,10) (21,10) (22,10) (23,10) (24,10) (25,10) (26,10) (27,10) (28,10) (29,10) (30,10) (31,10) (32,10) (33,10) (34,10) (35,10) (36,10) (37,10) (38,10) (39,10) (40,10)};\addlegendentry{Prescribed $h_m$}
\addplot[green!45!black,dashed,thick,const plot] coordinates {(1,1) (2,1) (3,1) (4,2) (5,3) (6,4) (7,4) (8,5) (9,5) (10,5) (11,5) (12,5) (13,6) (14,6) (15,6) (16,6) (17,6) (18,6) (19,6) (20,6) (21,6) (22,6) (23,6) (24,6) (25,6) (26,6) (27,6) (28,6) (29,6) (30,6) (31,6) (32,6) (33,6) (34,6) (35,6) (36,6) (37,6) (38,6) (39,6) (40,6)};\addlegendentry{Best uniform}
\addplot[orange!85!black,dotted,thick] coordinates {(1,9) (2,4.263157895) (3,2.6900369) (4,1.907822041) (5,1.44194281) (6,1.13420295) (7,0.9167990376) (8,0.7558251563) (9,0.6324411477) (10,0.5353399328) (11,0.4573235819) (12,0.3935913626) (13,0.3408179271) (14,0.2966265691) (15,0.2592731808) (16,0.2274487272) (17,0.2001514356) (18,0.1766015859) (19,0.1561832071) (20,0.1384032599) (21,0.1228624772) (22,0.1092341516) (23,0.09724845125) (24,0.08668065023) (25,0.07734217818) (26,0.06907372909) (27,0.0617398957) (28,0.05522494788) (29,0.04942947905) (30,0.04426771812) (31,0.03966535682) (32,0.03555777994) (33,0.03188861312) (34,0.02860852319) (35,0.02567422072) (36,0.02304762566) (37,0.02069516565) (38,0.01858718261) (39,0.01669742853) (40,0.01500263514)};\addlegendentry{Optimization age}
\end{groupplot}\end{tikzpicture}
\caption{Exact BPM with fixed $\gamma=0.1$, isotropic curvature $a=1$, coefficient increment $0.1$, and total batch prediction-noise variance $\mathsf s=1$. The straight coefficient path attains each policy's worst risk. (a) Lines show exact limiting risks; gray bounds enclose the optimal risk over the response-independent policy class, not every policy's risk. Dots test the prescribed windows using 10,000 independent streams at stage 400; bars are $\pm2$ standard errors. (b) The explicit prescription adds retention as optimization delay falls. ``Best uniform'' minimizes over integer windows, not all policies. Appendix~\ref{app:noisy-experiment} specifies the experiment and verifies startup effects.}
\label{fig:noisy-v175}
\end{figure}

\paragraph{What this teaches about continual learning.}
$Z_{\rm iso}$ is the statistical term; $\mathsf a\mathsf L_m^2$ is the
delay term, which no policy in these classes avoids. The delay term is at most
$Z_{\rm iso}$ exactly when
\begin{equation}\label{eq:noisy-budget-prescription}
 m\ge\max\left\{1,\left\lceil
 \frac{\log(1+\sqrt{\mathsf a/Z_{\rm iso}})}{-\log(1-a\gamma_\star)}
 \right\rceil\right\}\qquad(0<a\gamma_\star<1).
\end{equation}
Then the prescribed policy has limiting risk at most $4Z_{\rm iso}$.
As $m$ grows, $\mathsf L_m$ falls and the prescribed $h_m$ does not decrease, because the window must replace the averaging that a slower
optimizer performed itself.
A larger \emph{available} budget cannot worsen the best policy, which may
leave calls unused. For $a\gamma_\star=1$, one call removes the delay term.
These statements do not cover label-dependent weights or step sizes, or
matching bounds for changing anisotropic covariances.

\paragraph{Further calls at a fixed window.}
Fix the window $h$ and execute all $m$ calls. As $m$ grows the delay falls
but the noise variance rises, since
$\mathsf V_h(Q)=1/h-2\sum_{l=1}^hQ^l/[h^2(1+Q)]$ decreases with $Q$. For
$0<a\gamma_\star<1$ the risk \eqref{eq:noisy-window-risk-main} tends to
$\mathsf a(h-1)^2/4+\mathsf s/h$. Over real $h\ge1$ this limit is smallest at
the root $h_{\rm c}$ of
\begin{equation}\label{eq:noisy-threshold-main}
 h_{\rm c}^2(h_{\rm c}-1)=2r_\star^3,
\end{equation}
and this root is a threshold (Corollary~\ref{cor:noisy-window-threshold}).
At a window $h\ge h_{\rm c}$ every further call lowers the risk. At a window
$h<h_{\rm c}$ there is a number of calls beyond which every further call
raises it. The reason is that, to first order, a delay $\ell$ acts like a
window longer by $2\ell$, and further calls remove this averaging. In
Figure~\ref{fig:noisy-v175}, $r_\star^3=100$ and $h_{\rm c}\simeq6.2$. The ``Current only'' curve ($h=1$) is lowest at $m=3$, where the risk is $0.229$,
and reaches $0.971$ at $m=40$. With a fixed anisotropic covariance no window is protected
from late gradient steps. At every $h$ the risk for the least favorable drift
eventually rises (Corollary~\ref{cor:aniso-late-steps}).

\paragraph{How much history is needed.}
Theorem~\ref{thm:noisy-matching} shows that the window $h_m$ suffices. Now
let each loss use only the last $W$ batches
(Proposition~\ref{prop:window-limit}). If all $m$ calls are executed with
$\gamma_\star$, the rate of Theorem~\ref{thm:noisy-matching} is attained
exactly when $W+\mathsf L_m$ is at least of order $r_\star$, because the
window must supply the averaging that the optimizer does not. If stages may
skip calls, the condition becomes $W(1+2\mathsf L_1)\gtrsim r_\star$, up to
a universal constant. For $m=1$, $\mathsf L_1=k$ and $r_\star=k^2$, the required
window is of order $k^2$ if every stage executes its call and of order $k$ if
stages may skip calls. If the step size may also be reduced, the current
batch alone attains the rate.

For irregular arrivals and budgets, Proposition~\ref{prop:noisy-clock} gives
the exact risk at every finite stage and a recursion for the age in physical
gaps and supplied call counts. It accounts for initialization and every reuse
of a noisy batch. Theorem~\ref{thm:noisy-matching} is proved for equal gaps and budgets only, and substituting one stage's gap or
budget into it does not give a theorem.

\section{Implementation, evidence, and scope}\label{sec:stream-costs}
\paragraph{Implementation.}
The rule \eqref{eq:stream-root} and the minimizer $s_i$ need only the
summaries $(t_j,H_j,c_j)$ of the retained batches. Appendix~\ref{app:stream-queue} keeps them in a queue
with $O(d^2)$ amortized arithmetic per batch and never rereads raw responses.
An exact call hides the $O(d^3)$ solve for $s_i$. This cost is not counted and must be added before a call rate $\kappa_i$ is
read as physical runtime.

\paragraph{Within the assumptions.}
Figure~\ref{fig:noisy-v175} checks Theorem~\ref{thm:noisy-matching} on the
straight path, which is the least favorable one. The risk of the
prescribed window need not be monotone in $m$, as the figure shows, because the theorem fixes
the risk only up to a constant factor. The best risk of
the capped class cannot rise with its available budget.
Appendix~\ref{app:stream-experiment} adds experiments with rotating
covariance and irregular arrivals.

\begin{figure}[!t]\centering
\begin{tikzpicture}
\begin{groupplot}[group style={group size=3 by 1,horizontal sep=1.25cm},width=.348\linewidth,height=4.3cm,tick label style={font=\scriptsize},label style={font=\small},title style={font=\small},legend style={font=\scriptsize,draw=none,fill=none,at={(0.5,-0.4)},anchor=north,/tikz/every even column/.append style={column sep=4pt}},legend cell align=left,grid=major,grid style={black!10},xmode=log,ymode=log,log ticks with fixed point,every axis plot/.append style={mark size=1.3pt}]
\nextgroupplot[title={(a) Linear model, exact BPM},xlabel={Exact calls per batch $m$},ylabel={Current prediction error},log basis x=2,xtick={1,4,16,64},ytick={0.2,0.5,1,2},legend columns=3]
\addplot[blue!65!black,mark=*,thick] coordinates {(1,0.2368) (2,0.348) (4,0.5396) (8,0.7897) (16,1.091) (32,1.429) (64,1.757)};\addlegendentry{$h=1$}
\addplot[green!45!black,mark=square*,thick] coordinates {(1,0.2015) (2,0.173) (4,0.1691) (8,0.1709) (16,0.1728) (32,0.1738) (64,0.1741)};\addlegendentry{$h=8$}
\addplot[orange!85!black,mark=triangle*,thick] coordinates {(1,1.022) (2,0.8838) (4,0.8257) (8,0.8029) (16,0.7951) (32,0.7931) (64,0.7929)};\addlegendentry{$h=32$}
\nextgroupplot[title={(b) Network, same windows},xlabel={Calls or steps per batch $m$},log basis x=2,xtick={1,4,16,64},ytick={0.03,0.05,0.1,0.2},legend columns=2]
\addplot[blue!65!black,mark=*,thick,forget plot] coordinates {(1,0.04539) (4,0.04446) (16,0.08821) (64,0.1874)};
\addplot[blue!65!black,mark=*,densely dashed,mark options={solid,fill=white},forget plot] coordinates {(1,0.05166) (4,0.04951) (16,0.09053) (64,0.1739)};
\addplot[green!45!black,mark=square*,thick,forget plot] coordinates {(1,0.0571) (4,0.03609) (16,0.0368) (64,0.06172)};
\addplot[green!45!black,mark=square*,densely dashed,mark options={solid,fill=white},forget plot] coordinates {(1,0.06538) (4,0.04167) (16,0.04171) (64,0.0597)};
\addplot[orange!85!black,mark=triangle*,thick,forget plot] coordinates {(1,0.1308) (4,0.08512) (16,0.07757) (64,0.09478)};
\addplot[orange!85!black,mark=triangle*,densely dashed,mark options={solid,fill=white},forget plot] coordinates {(1,0.1383) (4,0.09062) (16,0.08309) (64,0.09547)};
\addlegendimage{black,thick,mark=*}\addlegendentry{inexact ball calls}
\addlegendimage{black,densely dashed,mark=*,mark options={solid,fill=white}}\addlegendentry{SGD}
\nextgroupplot[title={(c) Network: best window},xlabel={Step size $\times$ steps per batch},ylabel={Best window $h$},xtick={0.02,0.1,0.5,2.5},ytick={1,2,4,8,16},ymax=22,legend columns=2]
\addplot[blue!65!black,thick,mark=none] coordinates {(0.02,1) (0.021515,1) (0.0231447,1) (0.0248979,1) (0.0267839,1) (0.0288127,1) (0.0309952,1) (0.033343,1) (0.0358687,1) (0.0385857,1) (0.0415086,1) (0.0446528,1) (0.0480351,1) (0.0516737,1) (0.0555879,1) (0.0597987,1) (0.0643283,1) (0.0692011,1) (0.074443,1) (0.0800819,1.42) (0.086148,2.075) (0.0926736,2.684) (0.0996935,3.25) (0.107245,3.775) (0.115369,4.263) (0.124108,4.715) (0.133509,5.136) (0.143622,5.526) (0.154501,5.888) (0.166204,6.224) (0.178794,6.535) (0.192337,6.824) (0.206907,7.092) (0.222579,7.339) (0.23944,7.569) (0.257577,7.781) (0.277088,7.977) (0.298077,8.158) (0.320656,8.325) (0.344945,8.479) (0.371074,8.621) (0.399182,8.751) (0.42942,8.87) (0.461948,8.979) (0.496939,9.079) (0.534582,9.17) (0.575076,9.252) (0.618637,9.327) (0.665498,9.394) (0.715908,9.454) (0.770137,9.507) (0.828474,9.555) (0.891229,9.596) (0.958739,9.633) (1.03136,9.664) (1.10949,9.691) (1.19353,9.714) (1.28394,9.733) (1.38119,9.749) (1.48582,9.762) (1.59836,9.772) (1.71944,9.78) (1.84968,9.786) (1.98979,9.79) (2.14052,9.793) (2.30266,9.796) (2.47708,9.797) (2.66472,9.798) (2.86656,9.799) (3.0837,9.799) (3.31729,9.8) (3.56857,9.8) (3.83888,9.8) (4.12967,9.8) (4.44249,9.8) (4.779,9.8) (5.141,9.8) (5.53042,9.8) (5.94935,9.8) (6.4,9.8)};\addlegendentry{form of \eqref{eq:noisy-window}}
\addplot[black!75,only marks,mark=o,mark size=1.6pt,error bars/.cd,y dir=both,y explicit] coordinates {(0.02,1) += (0,0) -= (0,0) (0.04,1) += (0,0) -= (0,0) (0.08,1.5) += (0,0.18) -= (0,0.505) (0.16,4.72) += (0,0.735) -= (0,0.551) (0.32,7.9) += (0,0.782) -= (0,0.586) (0.64,9.63) += (0,0.49) -= (0,0.537) (1.28,9.33) += (0,0.754) -= (0,0.671)};\addlegendentry{step size 0.02}
\addplot[black!75,only marks,mark=square*,mark options={fill=black!30},mark size=1.6pt,error bars/.cd,y dir=both,y explicit] coordinates {(0.05,1) += (0,0) -= (0,0) (0.1,3.69) += (0,0.294) -= (0,0.397) (0.2,5.86) += (0,1.08) -= (0,0.595) (0.4,8.05) += (0,1.06) -= (0,0.509) (0.8,9.46) += (0,0.74) -= (0,0.797) (1.6,10.2) += (0,0.615) -= (0,0.473) (3.2,10.8) += (0,1.06) -= (0,0.74)};\addlegendentry{step size 0.05}
\addplot[black!75,only marks,mark=triangle*,mark size=1.6pt,error bars/.cd,y dir=both,y explicit] coordinates {(0.1,2.8) += (0,0.316) -= (0,0.194) (0.2,6) += (0,1.42) -= (0,1.29) (0.4,8.4) += (0,1.1) -= (0,1.47) (0.8,8.92) += (0,1.13) -= (0,0.794) (1.6,9.56) += (0,1.3) -= (0,1.06) (3.2,11.1) += (0,0.911) -= (0,0.508) (6.4,16.2) += (0,1.49) -= (0,1.15)};\addlegendentry{step size 0.1}
\end{groupplot}\end{tikzpicture}
\caption{Outside the assumptions of Theorem~\ref{thm:noisy-matching}; $h$ is the number of retained batches. (a) Anisotropic regression with randomly drawn features, exact BPM calls with $\gamma=1/\lambda_{\max}(G_i)$. (b) A two-layer network tracking a drifting teacher: inexact ball calls with $\gamma=0.05$ and stochastic gradient steps of the same size. (c) The same network: best window for three step sizes; bars are bootstrap 10--90\% ranges; the curve has the form of \eqref{eq:noisy-window} with two fitted constants. Appendix~\ref{app:beyond} gives protocols and standard errors.}
\label{fig:beyond}
\end{figure}
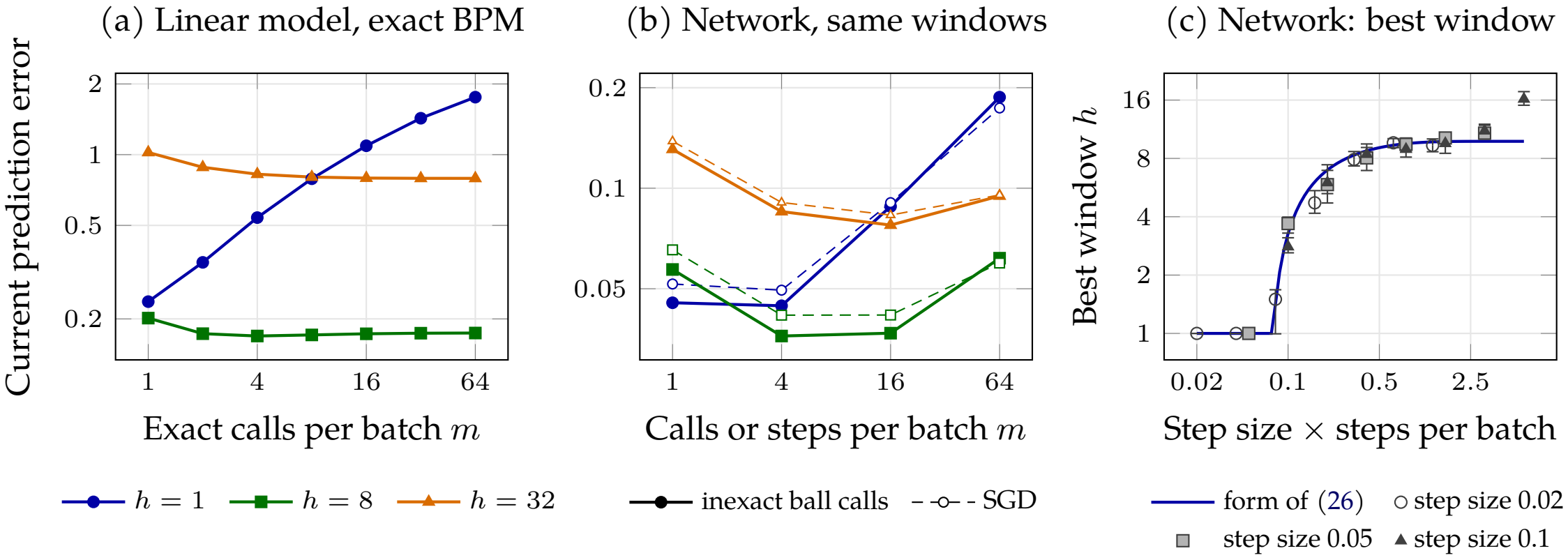

\paragraph{Outside the assumptions.}
In Figure~\ref{fig:beyond}, panel~(a) applies exact
BPM calls to anisotropic regression with randomly drawn features.
From 1 to 64 calls the error rises by a factor of 7.4 at $h=1$ and falls by
a factor of 1.29 at $h=32$. At $h=8$ it is lowest at four calls ($0.169$) and
rises to $0.174$ at 64.
In panel~(b) a two-layer network tracks a drifting teacher. With $h=1$, 64
inexact ball calls multiply the one-call error by 4.1; with $h=32$ the error
is lowest at 16 calls, a factor 1.69 below the one-call error. Stochastic
gradient steps show the same pattern.
In panel~(c) the best window generally grows with the product of step size
and number of steps, as in \eqref{eq:noisy-window}. At 16 stochastic gradient
steps per batch we tuned the step size separately for $h=1$ and $h=8$
($0.006$ and $0.015$) and tested on 20 new streams. Each window is better at
its own step size, and with both tuned $h=8$ has $5.2\%$ lower mean error
(Appendix~\ref{app:beyond}).
As the drift speed varies, the best window scales with exponent $-0.65$
(bootstrap $5$--$95\%$: $-0.69$ to $-0.62$), against $-2/3$ in the linear
model (Appendix~\ref{app:beyond}).
These network results only illustrate the mechanism. The model is outside our
guarantees, and the best error grows with exponent $0.27$ in the drift speed,
where the linear model gives $2/3$.
On rotating MNIST~\cite{mnist} the formula of
Corollary~\ref{cor:aniso-late-steps}, with no fitted constant, predicts
least-squares risk within $10\%$ in $908$ of $909$ cases
(Appendix~\ref{app:mnist}).

\paragraph{Scope.}\label{sec:practice}
Theorem~\ref{thm:noisy-matching} is for isotropic covariance and policies
that ignore the labels; independent randomization does not change it
(Proposition~\ref{prop:noisy-randomized}). For $r_\star\ge1$, a constant-factor
error in the drift or noise level costs a constant factor
(Corollary~\ref{cor:noisy-misspecified}).
Matching bounds for anisotropic covariance and for label-dependent policies,
adaptation to unknown drift and noise levels, singular designs, optimal
conditioning factors, and the preservation of earlier tasks remain open.
Theorem~\ref{thm:stream-budget} extends to gradient steps
and bounded additive call errors
(Propositions~\ref{prop:stream-gd} and~\ref{prop:stream-inexact}), not to
general inexact calls.

\FloatBarrier
\par\label{page:main-end}

\section*{Acknowledgments}
The research reported in this publication was supported by funding from King
Abdullah \mbox{University} of Science and Technology (KAUST): i)~KAUST
Baseline Research Scheme, ii)~CRG Grant \mbox{ORFS-CRG12-2024-6460}, and
iii)~Center of Excellence for Generative AI, under award number~5940.

\clearpage
\appendix
\part*{SUPPLEMENTARY MATERIAL}
\addcontentsline{toc}{part}{Supplementary material}
Appendices~\ref{app:stream-details} and~\ref{app:noisy-proofs} give the
expanded main proofs, boundary cases, and experiments; the proof of
Theorem~\ref{thm:noisy-matching} is in
Appendix~\ref{app:noisy-matching-proof}. Appendix~\ref{app:beyond}
specifies the experiments of Figure~\ref{fig:beyond} and tests
Corollary~\ref{cor:aniso-late-steps} on rotating MNIST. The later appendices
are separate extensions and benchmarks, not additional assumptions needed
for the main theorems. Table~\ref{tab:supplement-map} identifies their models
and information requirements. Appendix~\ref{app:notation} collects notation;
Appendix~\ref{app:discussion} discusses open directions.

\begin{table}[!htbp]\centering\small
\begin{tabular}{@{}p{.26\linewidth}p{.69\linewidth}@{}}
\toprule
Material & Role, assumptions, and information available\\\midrule
Main proof details (\ref{app:stream-details}--\ref{app:noisy-proofs}) &
Gaussian regression from stage zero; current prediction. Causal retention uses
past designs and times. The noisy matching theorem additionally restricts
controls to response-independent choices; Proposition~\ref{prop:noisy-randomized}
permits independent randomization. Propositions~\ref{prop:stream-gd}
and~\ref{prop:stream-inexact} extend the certificate of
Theorem~\ref{thm:stream-budget} to gradient steps and to calls with bounded
additive errors. Corollary~\ref{cor:aniso-late-steps} computes the risk of one
family of policies under a fixed anisotropic covariance.
Proposition~\ref{prop:window-limit} bounds the isotropic risk when each
loss may use only the last $W$ batches.\\[4pt]
Convex tracking (\ref{sec:adaptive-question}--\ref{sec:adaptive-foundation},
\ref{sec:adaptive-finite}--\ref{app:scalar-clock}) &
Differentiable convex objectives and exact gradient-scaled calls; growth or
total-movement assumptions provide optimization certificates. No Gaussian
sampling or matching statistical lower bound is asserted.\\[4pt]
Matrix/spectral benchmarks (\ref{sec:matrix-prediction}--\ref{app:anisotropic}) &
The matrix policy may be planned using the full deterministic covariance/clock
sequence; realizing its radius already solves a linear system. The spectral
frontier uses a separate two-observation noise model and supplied signal/noise
amplitudes. Neither is a matching noisy theorem for the main fixed/capped
anisotropic policy.\\
\bottomrule
\end{tabular}
\caption{Reading and oracle guide. Update and accuracy assumptions are stated in each result.
The main paper is self-contained apart from the proof of
Theorem~\ref{thm:noisy-matching}; these extensions change the model only as stated.}
\label{tab:supplement-map}
\end{table}
\FloatBarrier

\section{Causal retention: complete details and extensions}\label{app:stream-details}
This appendix concerns Assumption~\ref{ass:stream-data}, rather than the
separate two-observation model in Appendix~\ref{sec:anisotropic-frontier}.
All covariance matrices and arrival times are deterministic; noise is independent
across batches, but estimates using overlapping windows are correlated.
The constants $(\mu,L,\sigma,v)$ are supplied. The retention rule estimates
none of them and is not an adaptive guarantee for unknown drift or noise.

\subsection{The exact window risk and its upper bound}\label{app:stream-risk}
For any deterministic nonempty suffix $\mathcal J$ ending at $i$, define
$M:=\sum_{j\in\mathcal J}H_j$, $h:=|\mathcal J|$, and
$C_j:=M^{-1}H_j$. The estimator $s:=M^{-1}\sum_{j\in\mathcal J}c_j$
satisfies
\begin{equation}\label{eq:stream-expanded-output}
 s-\theta_i
 \overset{\eqref{eq:stream-data},\eqref{eq:stream-loss}}{=}
 \sum_{j\in\mathcal J} C_j(\theta_j-\theta_i)
 +M^{-1}\sum_{j\in\mathcal J}A_j^\top\epsilon_j/n.
\end{equation}
The last sum is centered Gaussian with covariance $\nu^2M^{-1}$.
This proves \eqref{eq:stream-risk-decomp} directly; no independence between
retained estimators at different stages is needed. If
$b:=\sum_jC_j(\theta_j-\theta_i)$, expansion gives
\begin{equation}\label{eq:stream-projection-expansion}
 0\le\sum_{j\in\mathcal J}\norm{\theta_j-\theta_i-b}_{H_j}^2
 =\sum_{j\in\mathcal J}\norm{\theta_j-\theta_i}_{H_j}^2-\norm b_M^2.
\end{equation}
Consequently a covariance-sensitive, deterministic Euclidean envelope is
\begin{equation}\label{eq:stream-exact-window-envelope}
 \mathbb E\norm{s-\theta_i}^2
 \overset{\eqref{eq:stream-expanded-output},\eqref{eq:stream-projection-expansion}}{\le}
 \frac{v^2}{\lambda_{\min}(M)}
 \sum_{j\in\mathcal J}(t_i-t_j)^2\lambda_{\max}(H_j)
 +\nu^2\operatorname{tr}(M^{-1}).
\end{equation}
Using $\lambda_{\min}(M)\ge\mu h$ and $\lambda_{\max}(H_j)\le L$
yields \eqref{eq:stream-b-envelope}.

For completeness, the exact worst-case bias for this window is also available.
Let $j_0:=\min\mathcal J$ and $M_p:=\sum_{j=j_0}^pH_j$ for $j_0\le p<i$.
Then, for any positive-definite prediction metric $H$,
\begin{equation}\label{eq:stream-window-exact-bias}
 \sup_{\theta\in\Theta_v}\norm{\mathbb E s-\theta_i}_H
\overset{\eqref{eq:stream-expanded-output},\eqref{eq:stream-paths}}{=}
 v\max_{\norm u=1}\sum_{p=j_0}^{i-1}\tau_p
       \norm{M_pM^{-1}H^{1/2}u}.
\end{equation}
To see this, write the bias as
$-\sum_{p=j_0}^{i-1}M^{-1}M_p(\theta_{p+1}-\theta_p)$,
use the dual representation of the Euclidean norm, and maximize independently
over the increment balls. This is the window specialization of
Theorem~\ref{thm:matrix-risk}. It requires a sphere maximization; that computation
is unnecessary for the retention rule \eqref{eq:stream-root}.
Its dependence on the full covariance geometry is sharper than the
uniform-conditioning comparison in Theorem~\ref{thm:stream-minimax}.

\subsection{All-estimator lower bound and its quantifiers}\label{app:stream-lower}
Fix a stage $i$, all deterministic features through that stage, and an arbitrary
causal estimator, possibly randomized. For the hypercube paths in the proof of
Theorem~\ref{thm:stream-minimax}, $\psi_j$ is nondecreasing in $j$ and changes
by at most $v(t_{j+1}-t_j)$. Since $\norm{\omega/\sqrt d}=1$, every path is
admissible. Its value at stage $i$ is $a_i\omega/\sqrt d$.
For coordinate $k$, pair each path with the path having the opposite $k$th sign.
Their feature matrices are identical. Gaussian likelihoods with independent
noise give \eqref{eq:stream-kl}, even when the matrices $H_j$ do not commute.
The bound uses the diagonal entry $(H_j)_{kk}\le L$ in an arbitrary fixed
coordinate basis, not a common eigenbasis.

For distributions $P,Q$, write
$\mathrm{TV}(P,Q):=\sup_E|P(E)-Q(E)|$ and
$\mathrm{KL}(P,Q):=\int\log(dP/dQ)\,dP$ when $P\ll Q$.
Pinsker's inequality is $\mathrm{TV}(P,Q)\le\sqrt{\mathrm{KL}(P,Q)/2}$.
The average error of any test between equally likely $P,Q$ is at least
$(1-\mathrm{TV}(P,Q))/2$. If the estimator's $k$th coordinate has the wrong
sign, including any fixed tie-breaking rule at zero, its squared error is at
least $a_i^2/d$. Summing the paired testing inequalities gives
\begin{equation}\label{eq:stream-assouad-expanded}
 2^{-d}\sum_{\omega}\mathbb E_\omega
 \norm{\widehat\theta_i-a_i\omega/\sqrt d}_{H_i}^2
 \overset{\eqref{eq:stream-kl}}{\ge}\frac{\mu a_i^2}{4}.
\end{equation}
Hence some deterministic admissible path attains at least this lower bound.
Independent algorithmic randomness can be included in both observation laws
without changing their divergence. The estimator may retain all observations,
postprocess arbitrarily, and perform unlimited optimization. The path selected
by this argument can depend on $i$ and on the estimator. This pointwise result
does not say one path forces the bound at every stage; the following repeated
construction supplies a separate average-error guarantee.

\subsection{A sustained lower bound on one evolving path}\label{app:stream-average}
For equal gaps and $v>0$, let
\begin{equation}\label{eq:stream-average-def}
 \overline{\mathfrak R}_N:=\inf_{(\widehat\theta_i)\ \mathrm{causal}}
 \sup_{\theta\in\Theta_v}\frac1N\sum_{i=0}^{N-1}
 \mathbb E_\theta\norm{\widehat\theta_i-\theta_i}_{H_i}^2,
 \qquad Z:=\min\{\mathsf s,(L\delta^2\mathsf s^2)^{1/3}\}.
\end{equation}
Here one path is chosen for the entire sum.
\begin{theorem}[Persistent average error]\label{thm:stream-average}
For every admissible covariance sequence with equally spaced arrivals and $v>0$,
\begin{equation}\label{eq:stream-average-rate}
 \frac{Z}{2048\chi}\le
 \liminf_{N\to\infty}\overline{\mathfrak R}_N
 \le\limsup_{N\to\infty}\overline{\mathfrak R}_N\le20\chi Z.
\end{equation}
The lower bound holds even with $\theta_0=0$; our retained estimator attains
the upper bound.
\end{theorem}
We prove Theorem~\ref{thm:stream-average}, with the minimax average and $Z$
defined in \eqref{eq:stream-average-def}. Each supremum chooses one path for
the entire sum.

\begin{proof}
Fix an integer $h\ge1$, and let
$A^2:=\min\{\delta^2h^2,\mathsf s/(8Lh)\}$.
Partition the first $N$ stages into $B:=\lfloor N/(2h)\rfloor$ complete
blocks of length $2h$. Give each block $b$ an independent sign vector
$\omega_b\in\{-1,1\}^d$, and set
\begin{equation}\label{eq:stream-tent-path}
 \theta_{2hb+l}:=\frac{A}{\sqrt d}
       \min\{l/h,(2h-l)/h\}\,\omega_b
       \quad(0\le l<2h).
\end{equation}
Set the remaining coefficients to zero. Every adjacent change has norm at
most $A/h\le\delta$, including transitions between blocks and into the
remaining zero segment. Thus this is one admissible path with $\theta_0=0$.
Neighboring sign vectors differing in one coordinate in one block have full
$N$-observation divergence at most
\begin{equation}\label{eq:stream-tent-kl}
 \mathrm{KL}(P_\omega,P_{\omega'})
 \overset{\eqref{eq:stream-data},\eqref{eq:stream-tent-path}}{\le}
 \frac{4LhA^2}{d\nu^2}\le\frac12.
\end{equation}
There are at least $h$ stages in each block with coefficient amplitude at
least $A/2$. At each of these stages the sign-testing argument gives
expected Euclidean error at least $A^2/16$, averaged over all block signs.
This argument permits even a noncausal estimator seeing all $N$ responses,
so applies in particular to a causal learner. For $N\ge2h$,
$Bh/N\ge1/4$, and therefore
\begin{equation}\label{eq:stream-tent-average}
 \overline{\mathfrak R}_N
 \overset{\eqref{eq:stream-tent-kl}}{\ge}\frac{\mu A^2}{64}
 \ge\frac1{512\chi}\min\{L\delta^2h^2,\mathsf s/h\}.
\end{equation}
If $r:=(\mathsf s/(L\delta^2))^{1/3}\le1$, take $h=1$.
Otherwise take $h=\lfloor r\rfloor\ge r/2$. The last minimum is at least
$Z/4$, proving the lower bound for all sufficiently large $N$.
For the upper bound, Appendix~\ref{app:stream-clock-proof} gives pointwise
risk at most $20\chi\max\{\mathsf s/(i+1),Z\}$ for our rule.
Its average is at most $20\chi[Z+\mathsf s(1+\log N)/N]$.
The last term vanishes. Corollary~\ref{cor:stream-onecall} realizes the
estimator in one exact call.
\end{proof}
This statement strengthens the pointwise lower bound without asserting that
a single fixed path forces large error at every time. A hard deterministic
path exists for the whole finite-horizon average; it may depend on the horizon
and the learner. The proof uses classical repeated testing constructions, not
a new information-theoretic inequality~\cite{mazzetto-drift,donoho-recovery}.

\subsection{Irregular windows and the equal-clock rate}\label{app:stream-clock-proof}
The comparisons with $\Psi_i$ were proved in Section~\ref{sec:stream-minimax}.
We now spell out their equal-clock specialization.

For equal gaps, write $a:=L\delta^2$, $N:=i+1$, and
$\Phi_N:=\max\{\mathsf s/N,\min\{\mathsf s,(a\mathsf s^2)^{1/3}\}\}$.
Then
\begin{equation}\label{eq:stream-psi-phi}
 \Phi_N\le\Psi_i\le2\Phi_N.
\end{equation}
For the lower inequality, every candidate is at least $\mathsf s/N$.
The $h=1$ candidate is $\mathsf s$; for $h\ge2$, use
$(h-1)^2\ge h^2/4$ and minimize $a h^2/4+\mathsf s/h$ over positive real
$h$. Its minimum is at least $(a\mathsf s^2)^{1/3}$.
For the upper inequality when $a>0$, set $r:=(\mathsf s/a)^{1/3}$.
If $r\le1$, choose $h=1$. If $1<r\le N$, choose $h=\lceil r\rceil$:
the two terms are each at most $(a\mathsf s^2)^{1/3}$.
If $r>N$, choose $h=N$; the bias term is at most $\mathsf s/N$.
For $a=0$, choose $h=N$ and obtain equality $\Psi_i=\mathsf s/N$.
Equations~\eqref{eq:stream-general-window-rate} and~\eqref{eq:stream-psi-phi}
prove \eqref{eq:stream-rate}, with explicit bounds
$\Phi_N/(20\chi)\le\mathfrak R_i\le20\chi\Phi_N$.
The cube-root dependence is a standard local bias--variance balance.

\subsection{Stationary, noiseless, and initialization boundaries}\label{app:stream-boundaries}
If $v=0$, $\theta_j=\theta$ for all $j$ and pooled least squares has constant
risk $\nu^2\operatorname{tr}(H_i(\sum_{j=0}^iH_j)^{-1})$.
Give $\theta$ a Gaussian prior $\mathcal N(0,\rho^2I)$ with $\rho>0$.
Its posterior covariance is
$(\rho^{-2}I+\nu^{-2}\sum_{j=0}^iH_j)^{-1}$. The Bayes risk for squared
$H_i$ loss is its trace against $H_i$, so it lower-bounds the minimax risk.
Taking $\rho\to\infty$ proves the exact stationary statement in the main text.
The root becomes $a_i^2=\mathsf s/[4L(i+1)]$ and the cutoff construction
is replaced by retaining all sufficient statistics.

If $\sigma=0$, the positive root is not defined and should not be used.
Full column rank gives $\theta_i=H_i^{-1}c_i$ from the current batch, hence
zero minimax prediction error with a current-batch solve. Proposition~\ref{prop:stream-cap}
concerns the residual restriction imposed by a multiplier cap on a last-iterate
BPM learner, even in this statistically identifiable case.

The all-estimator benchmark permits arbitrary initial coefficients. The
one-call procedure has no initialization error because its output is $s_i$.
For a smaller prescribed multiplier, Theorem~\ref{thm:stream-budget} requires
a supplied finite $b_{\rm init}$. It does not claim uniform finite-time accuracy
over an unbounded initialization class. The persistent lower bound in
Theorem~\ref{thm:stream-average} already uses $\theta_0=0$ and hence is not
an initialization artifact.

\subsection{An executable retention update and the counted costs}\label{app:stream-queue}
For $v>0$, set $C:=\mathsf s/(4Lv^2)$. Keep a queue of the active tuples
$(t_j,H_j,c_j)$ and their sums. After appending the new tuple, let $a$ denote
the oldest retained time. If $\sum_{j\ \mathrm{active}}(t_j-a)^2\ge C$,
remove that oldest tuple and repeat. The queue never becomes empty because
at the single newest time that sum is zero. At termination the unique root
$\ell$ is strictly below the oldest active time, and it is
\begin{equation}\label{eq:stream-cutoff-formula}
 \ell:=\frac{T_1-\sqrt{T_1^2-h(T_2-C)}}{h},\qquad
 T_1:=\sum_{j\ \mathrm{active}}t_j,\quad
 T_2:=\sum_{j\ \mathrm{active}}t_j^2,
\end{equation}
where $h$ is the number of active tuples. The preceding removals enforce the
correct positive-part active set, and monotonicity ensures that an earlier
discarded tuple contributes zero. Thus this computes \eqref{eq:stream-root}
using past observations only. In numerical work, subtract a recent reference
time before forming moments to reduce cancellation; this does not alter the
mathematical rule.

Each batch enters and leaves the queue at most once. Cutoff work is $O(1)$
amortized scalar arithmetic per arrival; maintaining matrix/vector sums costs
$O(d^2)$ amortized. Storage after an update is $O(h_i d^2)$ for these tuples;
the arriving dense feature matrix, if materialized, additionally occupies
$O(nd)$ storage. For $v=0$, keep cumulative matrix/vector sums only.
No raw-response replay is needed for these quadratic losses.
These are implementation upper bounds, not memory lower bounds: real-valued
state can summarize data, and the number of retained batches is not a universal
measure of information storage.

Forming $H_j$ costs $O(nd^2)$ dense arithmetic and forming $c_j$ costs $O(nd)$.
A dense factorization and solve for $s_i$ costs $O(d^3)$ per stage. The full
certificate \eqref{eq:stream-b-envelope} also involves eigenvalues and an inverse
trace, whereas $b_i:=\sqrt{5\chi}a_i$, $q_i:=[1-\gamma\mu]_+$ avoid this planning.
The budget counts oracle calls. The arithmetic cost of each call depends on the solver.
The physical capacity $\kappa_i\tau_i$ is meaningful only after specifying
how its processing and solve costs are paid. Choosing $\gamma=1/\mu$ itself
requires no solve, whereas the planned-radius policy in
Appendix~\ref{sec:matrix-prediction} already computes its output while planning
the radius. Implementing the one-call
statistical procedure directly by a linear solve incurs no extra planned-radius
solve. Proposition~\ref{prop:stream-inexact} accounts for inner-solve errors with
supplied bounds; the work needed to meet those bounds is not counted.
Exact real-arithmetic solves are an idealization, not a finite-precision
complexity claim. In the isotropic specialization, a uniform-window sum takes
$O(d)$ work per batch and $O(h_m d)$ storage; each exact call takes $O(d)$ work.
The cap restricts the permitted output trajectory even when the empirical
center is already computable. It does not impose a runtime lower bound.

\subsection{Fixed multipliers, retention choices, and causal certificates}\label{app:stream-budget-details}
Theorem~\ref{thm:stream-budget} permits replacing $b_i$ by any deterministic
upper bound on $\|s_i-\theta_i\|_{L^2}$ and $q_i$ by any deterministic valid
contraction factor in $[0,1)$. If $q_i=0$, the output equals $s_i$ and its
risk uses $b_i$, with no logarithm. If $0<q_i<1$, $b_i>0$ under $\sigma>0$,
so \eqref{eq:stream-needed-calls} is defined. If the available budget is
smaller, recursion \eqref{eq:stream-rms-recursion} still supplies a valid bound.

For constant bounds $b_i\le b$, $v\tau_i\le\delta$, and $q_i^{m_i}\le Q<1$,
unrolling the scalar inequality gives
\begin{equation}\label{eq:stream-uniform-floor}
 \limsup_i\|x_{i+1}-\theta_i\|_{L^2}
 \overset{\eqref{eq:stream-rms-recursion}}{\le}\frac{(1+Q)b+Q\delta}{1-Q}.
\end{equation}
Thus $Q\le b/(3b+\delta)$ suffices for a limiting bound $2b$.
This bound is conservative because it uses the triangle inequality through
correlated windows. Proposition~\ref{prop:stream-cap} supplies an exact
noiseless obstruction under a cap; it does not prove that the noisy bound
\eqref{eq:stream-uniform-floor} is optimal.

If a finite family of suffixes is already available in retained storage,
let $b_i(h)$ be the \emph{square root} of the right side of
\eqref{eq:stream-exact-window-envelope}, evaluated for that suffix, and
$q_i(h):=[1-\gamma\lambda_{\min}(M_i(h)/h)]_+$. For a supplied incoming
bound $d_i$, selecting
\begin{equation}\label{eq:stream-budget-window-choice}
 h_i\in\argmin_{h\ \mathrm{available}}
 \{q_i(h)^{m_i}d_i+[1+q_i(h)^{m_i}]b_i(h)\}
\end{equation}
gives the smallest certified Euclidean error among those candidates.
This is a finite, deterministic optimization using features, times, and supplied
bounds. It gives a retention--budget prescription, not a minimax theorem for
that optimized policy. Evaluating all matrix certificates is extra planning
work, and a previously discarded suffix cannot be selected without an explicit
retrieval resource. The main monotone-cutoff policy requires no such retrieval.

\paragraph{Gradient steps on the retained quadratic.}
Theorem~\ref{thm:stream-budget} uses an exact call only through the
contraction \eqref{eq:stream-contraction}. A gradient step with a small
multiplier has the same factor. Replace each call in \eqref{eq:stream-brox} by
\begin{equation}\label{eq:stream-gd-step}
 y_{i,k+1}:=y_{i,k}-\gamma\nabla f_i(y_{i,k})
 =s_i+(I-\gamma G_i)(y_{i,k}-s_i),\qquad 0<\gamma\le1/L.
\end{equation}
\begin{proposition}[The certificate holds for gradient steps]\label{prop:stream-gd}
With the steps \eqref{eq:stream-gd-step} in place of exact calls,
Theorem~\ref{thm:stream-budget} holds unchanged: the same $q_i$, the
recursion \eqref{eq:stream-rms-recursion}, the sufficient counts
\eqref{eq:stream-needed-calls}, and the prediction bound $20\chi La_i^2$.
Here $m_i$ counts gradient steps.
\end{proposition}
\begin{proof}
Since $\mu I\preceq G_i\preceq LI$, the eigenvalues of $I-\gamma G_i$ lie in
$[0,1-\gamma\lambda_{\min}(G_i)]=[0,q_i]$. Thus
$\norm{y_{i,k+1}-s_i}\le q_i\norm{y_{i,k}-s_i}$ pointwise, which is
\eqref{eq:stream-contraction} for this step. The proof of
Theorem~\ref{thm:stream-budget} uses nothing else about the update.
\end{proof}
The restriction $\gamma\le1/L$ matters. For larger steps the factor is
$\max\{|1-\gamma\lambda_{\min}(G_i)|,|1-\gamma\lambda_{\max}(G_i)|\}$, which
is below one only if $\gamma<2/\lambda_{\max}(G_i)$. Hence
Corollary~\ref{cor:stream-onecall} does not transfer: for
$G=\operatorname{diag}(1,4)$ and $\gamma=1$, an exact call returns $s$,
whereas the gradient step multiplies the second error coordinate by $-3$.
The proposition concerns full gradients of the retained quadratic. It is
not a stochastic-gradient or nonconvex guarantee, and it does not equate
the cost of a gradient step with that of an exact ball solve.

\paragraph{Calls with additive errors.}
Let $T_i$ be one exact call on $f_i$ with multiplier $\gamma$, or one step
\eqref{eq:stream-gd-step}. In both cases
$\norm{T_i(y)-s_i}\le q_i\norm{y-s_i}$ for every $y$. Suppose that the
executed updates are
\begin{equation}\label{eq:stream-inexact-model}
 y_{i,0}:=x_i,\qquad y_{i,k+1}:=T_i(y_{i,k})+e_{i,k},\qquad
 \|e_{i,k}\|_{L^2}\le\varepsilon_{i,k}\quad(0\le k<m_i),\qquad
 x_{i+1}:=y_{i,m_i},
\end{equation}
where the deterministic bounds $\varepsilon_{i,k}$ hold for every
coefficient path. The errors may be biased and may depend on the data, on
the iterates, and on one another.
\begin{proposition}[Additive call errors add to the certificate]\label{prop:stream-inexact}
Under the assumptions of Theorem~\ref{thm:stream-budget} and
\eqref{eq:stream-inexact-model}, put
$\mathsf E_i:=\sum_{k=0}^{m_i-1}q_i^{m_i-1-k}\varepsilon_{i,k}$, with
$0^0:=1$, and add this term to \eqref{eq:stream-rms-recursion}:
\begin{equation}\label{eq:stream-inexact-recursion}
 d_0:=b_{\rm init},\qquad
 U_i:=q_i^{m_i}d_i+(1+q_i^{m_i})b_i+\mathsf E_i,\qquad
 d_{i+1}:=U_i+v\tau_i.
\end{equation}
Then $\mathbb E\norm{x_{i+1}-\theta_i}_{H_i}^2\le LU_i^2$ for all $i\ge0$.
If $\varepsilon_{i,k}\le\varepsilon_i$ for all $k$, $0<q_i<1$, and
$\beta_i:=\varepsilon_i/(1-q_i)<b_i$, then $U_i\le2b_i$ whenever
\begin{equation}\label{eq:stream-inexact-calls}
 m_i\ge\max\left\{1,\left\lceil
 \frac{\log[(d_i+b_i)/(b_i-\beta_i)]}{-\log q_i}\right\rceil\right\}.
\end{equation}
\end{proposition}
\begin{proof}
Apply the contraction pointwise and use the triangle inequality in $L^2$:
$\|y_{i,k+1}-s_i\|_{L^2}\le q_i\|y_{i,k}-s_i\|_{L^2}+\varepsilon_{i,k}$.
Unrolling over $k$ gives
$\|x_{i+1}-s_i\|_{L^2}\le q_i^{m_i}\|x_i-s_i\|_{L^2}+\mathsf E_i$, and the
argument of \eqref{eq:stream-correlated-proof} continues unchanged. For
uniform errors, $\mathsf E_i\le\beta_i(1-q_i^{m_i})\le\beta_i$, and
\eqref{eq:stream-inexact-calls} gives $q_i^{m_i}(d_i+b_i)\le b_i-\beta_i$.
\end{proof}
With all $\varepsilon_{i,k}=0$ this is Theorem~\ref{thm:stream-budget}.
If $q_i=0$, then $U_i=b_i+\varepsilon_{i,m_i-1}$. The term $\beta_i$ is a
floor: the scalar recursion $y^+=q_iy+\varepsilon_i$ converges to
$\varepsilon_i/(1-q_i)$, so further calls cannot remove it without more
structure of the errors.

\paragraph{Two ways to certify the errors.}
First, let $u_{i,k}:=T_i(y_{i,k})$ be the exact ball output and let
$y_{i,k+1}$ lie in the same ball. Ball optimality gives
$\nabla f_i(u_{i,k})^\top(z-u_{i,k})\ge0$ for every $z$ in that ball, and
$G_i\succeq\mu I$ then gives
$f_i(z)-f_i(u_{i,k})\ge\mu\norm{z-u_{i,k}}^2/2$. Hence an expected objective
gap $\mathbb E[f_i(y_{i,k+1})-f_i(u_{i,k})]\le\mu\varepsilon_{i,k}^2/2$
implies \eqref{eq:stream-inexact-model}. Second, a step
\eqref{eq:stream-gd-step} that uses $\nabla f_i(y_{i,k})+g_{i,k}$ has
$e_{i,k}=-\gamma g_{i,k}$, so $\|g_{i,k}\|_{L^2}\le\varepsilon_{i,k}/\gamma$
at the visited iterates suffices. These are accuracy conditions. They do
not say how much work an inner solver needs to meet them, and they give no
averaging rate for stochastic gradients. Inexact calls without the
contraction \eqref{eq:stream-contraction} remain open.

\paragraph{Relation to earlier error accounting.}
Online proximal-gradient analysis~\cite[Lemma 1]{inexact-tracking} already
separates contraction, target drift, and solver error;
Proposition~\ref{prop:stream-inexact} uses the same accounting principle.
Abdikarimova et al.~\cite[Lemma 3.1, Theorems 3.2 and 3.4]{perturbed-bpm}
analyze ball-solve errors for one fixed objective, with the same error model:
the distance to the exact ball output. For gradient steps, the condition
$\|g_{i,k}\|_{L^2}\le\varepsilon_{i,k}/\gamma$ is the absolute error condition
surveyed in~\cite[Assumption~7]{demidovich2023guide}, imposed only at the visited
iterates and with a tolerance that may vary across calls.
The additions here are the statistical
envelope $b_i$ of retained noisy batches, the RMS norm, which admits errors
correlated with the data, and the counts \eqref{eq:stream-inexact-calls}.
No new contraction mechanism is claimed.

\subsection{A separate sharp noiseless capped benchmark}
\paragraph{A sharp obstruction when multipliers are capped.}
The following separate noiseless stream identifies a restriction under which
a growing call budget is necessary.
\begin{proposition}[Capped multipliers and persistent drift]\label{prop:stream-cap}
In dimension one, let every batch have covariance $\mu>0$, no response noise,
and coefficient $\theta_i:=\theta_0+vt_i$ with $v>0$. Assume $x_0\le\theta_0$.
At each stage permit any nonnegative weights summing to one on observed batches,
and at most $m_i\ge1$ sequential exact calls with multipliers
$0<\gamma_{i,k}\le\bar\gamma<1/\mu$. Only the last iterate may be returned.
Define $q:=1-\mu\bar\gamma$ and
\begin{equation}\label{eq:stream-cap-recursion}
 e_0^*:=q^{m_0}(\theta_0-x_0),\qquad
 e_i^*:=q^{m_i}(e_{i-1}^*+v\tau_{i-1})\quad(i\ge1).
\end{equation}
Every such causal policy satisfies $\theta_i-x_{i+1}\ge e_i^*$.
Equality is attained by retaining only the current batch and using
$\bar\gamma$ at every call. For constant $\tau,m$,
\begin{equation}\label{eq:stream-cap-floor}
 \lim_{i\to\infty} e_i^*\overset{\eqref{eq:stream-cap-recursion}}{=}\frac{v\tau q^m}{1-q^m}.
\end{equation}
Thus $\limsup_i(\theta_i-x_{i+1})\le\varepsilon$, for $\varepsilon>0$,
is achievable on this stream exactly when
$m\ge\lceil\log(1+v\tau/\varepsilon)/(-\log q)\rceil$.
The prediction-error tolerance is $\mu\varepsilon^2$.
\end{proposition}
\begin{proof}
The retained minimizer is a convex combination of past coefficients, hence
at most $\theta_i$. A scalar call returns
$(1-\mu\gamma_{i,k})y+\mu\gamma_{i,k}s_i$.
Starting below $\theta_i$, its distance below $\theta_i$ is at least $q$
times the previous distance. Iterating proves \eqref{eq:stream-cap-recursion};
the specified policy attains every inequality. The constant-budget recurrence
has the limit \eqref{eq:stream-cap-floor}; solving its tolerance inequality
proves the last claim. Equality concerns the limit, not finite attainment.
\end{proof}
The cap is essential: allowing $\gamma=1/\mu$ removes this obstruction in
one call. This is a sharp result for the restricted noiseless trajectory
class, not a matching lower bound for Theorem~\ref{thm:stream-budget}.

\subsection{Experiments and independent checks}\label{app:stream-experiment}
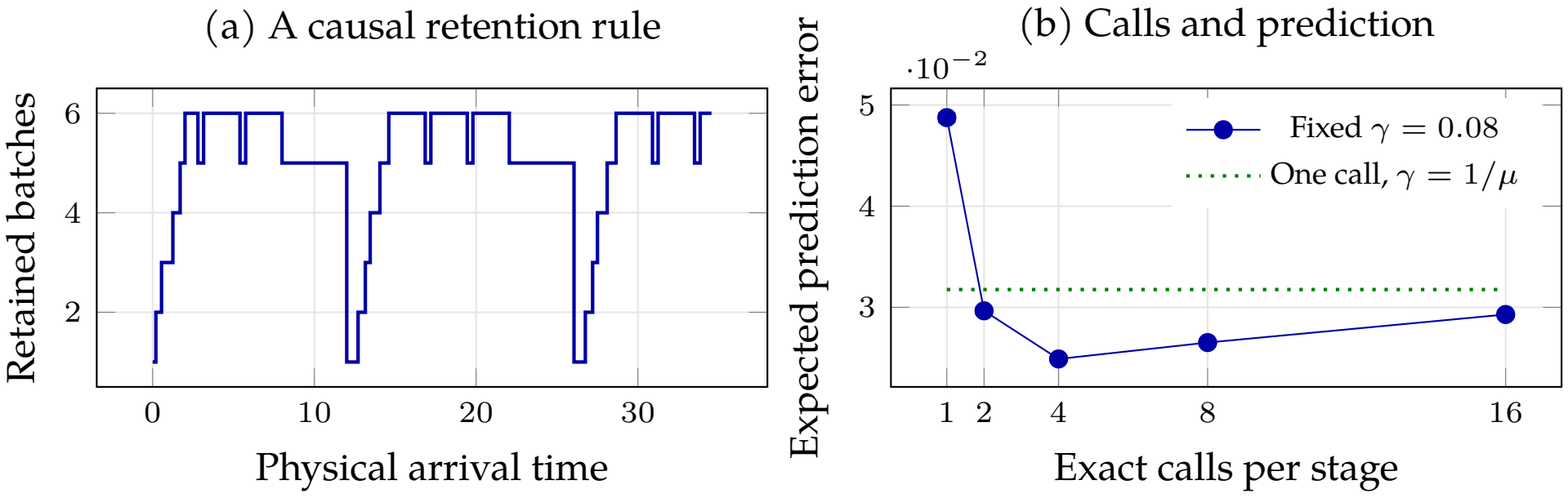
\begin{figure}[t]\centering
\begin{tikzpicture}
\begin{groupplot}[group style={group size=2 by 1,horizontal sep=1cm},width=.46\linewidth,height=4.0cm,tick label style={font=\scriptsize},label style={font=\small},title style={font=\small},legend style={font=\scriptsize,draw=none},grid=major,grid style={black!10}]
\nextgroupplot[title={(a) A causal retention rule},xlabel={Physical arrival time},ylabel={Retained batches}]
\addplot[blue!65!black,thick,const plot] coordinates {(0,1) (0.2,2) (0.55,3) (1.25,4) (1.7,5) (2,6) (2.6,6) (2.8,5) (3.15,6) (3.85,6) (4.3,6) (4.6,6) (5.2,6) (5.4,5) (5.75,6) (6.45,6) (6.9,6) (7.2,6) (7.8,6) (8,5) (12,1) (12.7,2) (13.15,3) (13.45,4) (14.05,5) (14.25,5) (14.6,6) (15.3,6) (15.75,6) (16.05,6) (16.65,6) (16.85,5) (17.2,6) (17.9,6) (18.35,6) (18.65,6) (19.25,6) (19.45,5) (19.8,6) (20.5,6) (20.95,6) (21.25,6) (21.85,6) (22.05,5) (26.05,1) (26.75,2) (27.2,3) (27.5,4) (28.1,5) (28.3,5) (28.65,6) (29.35,6) (29.8,6) (30.1,6) (30.7,6) (30.9,5) (31.25,6) (31.95,6) (32.4,6) (32.7,6) (33.3,6) (33.5,5) (33.85,6) (34.55,6)};
\nextgroupplot[title={(b) Calls and prediction},xlabel={Exact calls per stage},ylabel={Expected prediction error},xtick={1,2,4,8,16},legend pos=north east]
\addplot[blue!65!black,mark=*,error bars/.cd,y dir=both,y explicit] coordinates {(1,0.04875370302) +- (0,0.0004293777306) (2,0.0296569653) +- (0,0.0003540171662) (4,0.0248987027) +- (0,0.0003013488053) (8,0.02652025589) +- (0,0.0002926620733) (16,0.02929339241) +- (0,0.0003022130223)};\addlegendentry{Fixed $\gamma=0.08$}
\addplot[green!50!black,dotted,thick] coordinates {(1,0.03175881958) (16,0.03175881958)};\addlegendentry{One call, $\gamma=1/\mu$}
\end{groupplot}\end{tikzpicture}
\caption{Rotating covariance and irregular arrivals. (a) The past-only cutoff drops old batches after long gaps. (b) Numerical exact-ball solves with fixed $\gamma$ are compared with the exact risk of one-call retained least squares. The conservative RMS certificate is reported in the appendix. Errors average stages 20--63; bars are $\pm2$ standard errors across 4,000 independent complete streams, accounting for overlap within each stream. The lower bound is a worst-case statement and is not plotted as a lower bound on this particular coefficient path. Appendix~\ref{app:stream-experiment} gives the full configuration.}
\label{fig:streaming-v174}
\end{figure}

Figure~\ref{fig:streaming-v174} tests the prescribed retention rule and fixed
multiplier calls on an evolving stream. The covariance rotates,
windows overlap, and arrival gaps vary. The plot separates the risk of the retained estimator from that of an
unfinished solve; the conservative certificate is reported in the appendix. Its
one-call reference uses the same retained loss and available observations;
only the permitted multiplier changes. The all-estimator minimax lower bound
is proved analytically and is not a lower bound on every individual path.

Figure~\ref{fig:streaming-v174} uses $d=2$, $n=16$, $\sigma=1$, $\mu=1$,
$L=2$, $v=0.035$, and 64 stages numbered 0--63. Gaps repeat
$(0.2,0.35,0.7,0.45,0.3,0.6)$, except gaps between stages 19--20 and
43--44 are 4. Let $R(\alpha)$ be the two-dimensional rotation matrix.
The covariances and coefficient increments are
\begin{equation}\label{eq:stream-experiment-path}
 H_i:=R(0.23i)\operatorname{diag}(1,2)R(0.23i)^\top,
 \quad\theta_0:=0,\quad
 \theta_i-\theta_{i-1}:=v\tau_{i-1}
 (\cos(0.085i),\sin(0.085i))^\top.
\end{equation}
These matrices generally do not commute. The path has precisely the allowed
increment norm. To realize actual features, use the first two rows of $A_i$
as $\sqrt n H_i^{1/2}$ and its remaining rows as zero. Simulating the sufficient
statistics $z_i\sim\mathcal N(\theta_i,\nu^2H_i^{-1})$ is then exactly equivalent
to simulating all response vectors for the algorithms under comparison.

With random seed 1742312, for each of 4,000 independent complete streams, the same batch noises are
reused for all budgets $m\in\{1,2,4,8,16\}$. Every policy starts at $x_0=0$
and uses the same past-only retention rule. For fixed $\gamma=0.08$, every
nonterminal quadratic ball solve uses its eigendecomposition and a 44-step
bisection for the secular parameter. The maximum radius-equation residual
in this run is below $3\times10^{-15}$. This is a numerical realization of
exact BPM, not a test of the inexact-call bound in
Proposition~\ref{prop:stream-inexact}.
Terminal calls return the center.
The one-call reference uses $\gamma=1/\mu=1$ and returns the same retained
least-squares center. Its plotted risk is computed exactly by
\eqref{eq:stream-risk-decomp}, using the specified path; its empirical value
agrees within two standard errors.

The plotted risk averages stages 20--63. Standard errors are computed from
one such average per independent complete stream, rather than treating
correlated stage errors as independent. Fixed-$\gamma$ errors at budgets
1, 2, 4, 8, 16 are approximately 0.04875, 0.02966, 0.02490, 0.02652, 0.02929.
The exact one-call retained-estimator risk is 0.03176. Intermediate stopping
can therefore improve this particular path's risk, consistently with the fact
that Corollary~\ref{cor:stream-onecall} concerns the minimax order and not exact
constants or universal superiority of full fitting.

The RMS certificate is conservative: its averaged squared
prediction bounds for those budgets are approximately 22.99, 6.201, 1.605,
0.4313, 0.1341. Every simulated stage mean lies below its certificate within
sampling uncertainty. Improving this bound for anisotropic regression
with noise remains open. Theorem~\ref{thm:noisy-matching}
settles a distinct isotropic, response-independent comparison class.

Independent mathematical checks cover 350 varied arrival/covariance settings,
including covariance rotations; monotone cutoffs; root residuals; the Gaussian
neighboring-sign divergence; support-function window risks; stationary and
fast-drift boundaries; and the equal-clock scale constants. A further 250 independent cases check the queue against the full root, repeated
tent-path divergences, required-call rounding, and the diffuse-prior limit.
One hundred additional noiseless runs verify the capped-multiplier lower recurrence with
random nonnegative retention and per-call multipliers.

\subsection{Novelty and the remaining mathematical gap}\label{app:stream-novelty}
The principal statistical ingredients are classical: local-window estimation,
Gaussian risk calculations, and sign-testing lower
bounds~\cite[Chapter~2]{tsybakov}. Donoho~\cite{donoho-recovery}
relates estimation difficulty to optimal-recovery moduli. Mazzetto and
Upfal~\cite{mazzetto-drift} prove minimax bounds for estimating drifting
probability laws and also treat online average risk. Our Gaussian coefficient
model, current quadratic prediction metric, arbitrary arrival times, and
uniform covariance bounds differ from their density-estimation model, but
windowing and repeated testing are shared mechanisms. Moroshko and
Crammer~\cite{moroshko-drift} derive nonstationary regression algorithms with
worst-case cumulative-regret guarantees; our loss is evaluated on fresh current
observations after the present batch is received. Cutler et
al.~\cite{distributional-drift} analyze stochastic optimization under drift,
including gradient noise and optimization effort. Exact brox calls do
not subsume their implementation guarantees.

Tracking a time-varying linear model is also classical in adaptive filtering:
least mean squares, recursive least squares with a forgetting factor, and
Kalman-filter-based algorithms trade tracking lag against noise
sensitivity~\cite{ljung-tracking}. An exponential forgetting factor is one
member of the weight class in Definition~\ref{def:noisy-policy}. Learning from
the most recent examples under drift goes back to Helmbold and
Long~\cite{helmbold-long}. Dynamic regret~\cite{zinkevich,hall-willett} and
minimax nonstationary optimization~\cite{nonstationary} use different feedback
and performance criteria. Here the current objective is available for repeated
optimization before evaluation. Our retention rule is not adaptive: it uses
supplied drift and noise levels, with the constant-factor robustness of
Corollary~\ref{cor:noisy-misspecified}.

Linear forgetting analyses~\cite{forgetting-linear} connect sequential fitting
to projections, typically with realizability and task-order assumptions.
Levinstein et al.~\cite{optimal-cl} already optimize finite per-task gradient
budgets and regularization schedules for expected average loss. Finite training
per task is not a new principle here; the drifting target and the
current-prediction criterion differ. Statistical memory--risk
tradeoffs~\cite{memory-statistics} address how much historical information to
keep. Our regression benchmark retains full covariance and scores and offers no
compression theorem. We have not found a per-batch call budget combined with a
retention window under drift in these works.

Minimax filtering already combines bounded deterministic signal variation
with Gaussian observation noise~\cite{minimax-filter}. Our noisy isotropic
result should be read in that tradition: its nonnegative observation weights
form a linear filter, and the multiplier cap imposes an additional lower bound
on their mean age. We characterize all deterministic time-varying retention
and capped-call schedules in this class within universal factors. We do not
optimize over arbitrary signed filters or response-adaptive estimators, and
do not claim that the age--variance mechanism itself is new.

The contribution here is a self-contained link from an
explicit causal, irreversibly discardable retention rule to an all-estimator
prediction benchmark, followed by the implications of fixed and capped
brox multipliers. The long-run lower bound uses a changing stream.
The one-call corollary exposes why unrestricted exact-call counts cannot yield
a growing minimax computation lower bound in this model. We do not claim a new
statistical exponent, an exact general-covariance minimax constant, or a new
filtering principle. The matrix and spectral results remain useful sharper
certificates for narrower policy classes. Theorem~\ref{thm:noisy-matching} supplies a matching noisy result for
isotropic covariance and response-independent positive-weight policies.
It uses a single straight path and a coefficient age--variance inequality.
Response-adaptive policies, matching anisotropic bounds,
uniform-conditioning factors, and realistic counted inner work remain open.

\section{Noisy fixed/capped policies: complete proofs and boundaries}\label{app:noisy-proofs}
This section concerns Definition~\ref{def:noisy-policy}, with scalar curvature
$a>0$. Its comparison class is smaller than the class of all causal estimators
in Theorem~\ref{thm:stream-minimax}. In particular, response-dependent retention,
multiplier tuning, stopping, and extrapolation are excluded. The lower bound
allows arbitrary deterministic time-varying weights on the entire observed
history; it is not restricted to uniform or stationary windows.

\paragraph{Exact risk on an arbitrary arrival clock.}
The designs, arrival times, deadlines, and call rates are fixed independently
of all response noises. For this finite-clock extension only, allow
$m_i=\lfloor\kappa_i\tau_i\rfloor\ge0$; an interval may permit no call.
The constant-budget matching theorem still assumes $m\ge1$.
Let $k_i\in\{0,\ldots,m_i\}$ be the executed count; an empty product is one.
Define the full-cap residual
\begin{equation}\label{eq:noisy-clock-cap}
 \underline Q_i:=\prod_{k=1}^{m_i}(1-a\gamma_\star).
\end{equation}
An isotropic exact call moves toward $s_i:=\sum_jw_{ij}z_j$ by fraction
$a\gamma_{i,k}$. Hence, with missing coefficients set to zero,
\begin{equation}\label{eq:noisy-kernel}
\begin{aligned}
 Q_i&:=\prod_{k=0}^{k_i-1}(1-a\gamma_{i,k}),&
 x_{i+1}&\overset{\eqref{eq:stream-brox}}{=}Q_i x_i+(1-Q_i)s_i,\\
 F_{-1}&:=1,\quad K_{-1,j}:=0,&
 F_i&:=Q_iF_{i-1},\quad
 K_{ij}:=Q_iK_{i-1,j}+(1-Q_i)w_{ij}.
\end{aligned}
\end{equation}
Thus $x_{i+1}=F_ix_0+\sum_{j\le i}K_{ij}z_j$, with nonnegative
coefficients summing to one. Define their physical age
$\mathsf T_i:=F_it_i+\sum_{j\le i}K_{ij}(t_i-t_j)$.

\begin{proposition}[Exact noisy risk and physical age]\label{prop:noisy-clock}
For every policy in Definition~\ref{def:noisy-policy}, allowing the zero
budgets just specified, and every $i\ge0$,
\begin{equation}\label{eq:noisy-exact-clock}
 \sup_{\theta\in\Theta_{v,B}}
 \mathbb E_\theta\norm{x_{i+1}-\theta_i}_{aI}^2
 =a(F_iB+v\mathsf T_i)^2+\mathsf s\sum_{j\le i}K_{ij}^2.
\end{equation}
One path, $\theta_j=x_0-(B+vt_j)u$ for any fixed unit vector $u$, attains
this equality at every stage for every such policy. Moreover, $\mathsf T_0=0$
and, for $i\ge1$,
\begin{equation}\label{eq:noisy-age-clock}
\begin{aligned}
 \mathsf T_i&\overset{\eqref{eq:noisy-kernel}}{=}
 Q_i(\mathsf T_{i-1}+\tau_{i-1})
 +(1-Q_i)\sum_{j\le i}w_{ij}(t_i-t_j)\\
 &\overset{\eqref{eq:noisy-kernel},\eqref{eq:noisy-clock-cap}}{\ge}
 \underline Q_i(\mathsf T_{i-1}+\tau_{i-1}).
\end{aligned}
\end{equation}
The empty product is one, including when $a\gamma_\star=1$.
Here $m_i=\lfloor\kappa_i\tau_i\rfloor$; drift still uses physical time.
\end{proposition}
\begin{proof}
Expand \eqref{eq:noisy-kernel}. The mean error is
$F_i(x_0-\theta_i)+\sum_jK_{ij}(\theta_j-\theta_i)$, whose norm is at most
$F_iB+v\mathsf T_i$ by \eqref{eq:stream-paths}. The stated path aligns every
term. Independent batch noises give variance $\mathsf s\sum_jK_{ij}^2$ in
prediction units. Substituting the coefficient recursion proves
\eqref{eq:noisy-age-clock}. Reusing a batch adds its coefficients before
squaring; overlapping windows are not treated as independent.
\end{proof}

\subsection{Why independence from reused responses is necessary}\label{app:noisy-independence}
All design matrices, physical times, and budgets are deterministic in this
model. Fix them and the supplied constants before drawing any response noise.
A permitted policy then chooses the same weights, counts, and multipliers on
every response realization and every unknown coefficient path. In particular,
it may not estimate a drift or noise parameter from past responses and insert
that estimate into the retention rule. Merely choosing controls before the
\emph{current} batch is insufficient when older batches are reused. The
restriction does not apply to the computed gradients or radii themselves.
Theorem~\ref{thm:noisy-matching} is stated for deterministic policies.
Proposition~\ref{prop:noisy-randomized} gives the same bounds under independent
randomization.

Here is a counterexample to extending the deterministic noise identity to
controls depending on past responses. Take $d=n=a=\sigma=1$, $v=B=0$,
$x_0=0$, and $\theta_j=0$ for all $j$, so $z_j\sim\mathcal N(0,1)$
independently. Execute no calls
at stages 0 and 1. Before observing batch 2, select
$J:=\arg\max_{j\in\{0,1\}}|z_j|$, with a fixed tie rule. Retain only batch
$J$ at stage 2, fix $\beta\in(0,1]$, and make one exact call with
$\gamma_\star:=\beta$. The output is $x_3=\beta z_J$.
Every realized coefficient vector has squared sum $\beta^2$, yet
\begin{equation}\label{eq:noisy-adaptive-counterexample}
 \mathbb E x_3^2=\beta^2\mathbb E\max\{z_0^2,z_1^2\}
 =\beta^2(1+2/\pi)>\beta^2.
\end{equation}
Indeed, $U:=(z_0+z_1)/\sqrt2$ and $V:=(z_0-z_1)/\sqrt2$ are independent
standard normals; the maximum equals $(z_0^2+z_1^2)/2+|UV|$, and
$\mathbb E|UV|=2/\pi$. Thus even controls independent of the newest batch
can invalidate the noise calculation through selection of older noise.
This example invalidates that extension of the risk identity; it does not
disprove the matching theorem for its stated policy class.

\subsection{Proof of \texorpdfstring{Theorem~\ref{thm:noisy-matching}}{the noisy matching theorem}}\label{app:noisy-matching-proof}
The three subsections that follow carry out the steps of this proof in full.
\begin{proof}
Unroll \eqref{eq:noisy-main-stage} as
$x_{i+1}=F_ix_0+\sum_{j\le i}K_{ij}z_j$: initially $F_{-1}:=1$ and
$K_{-1,j}:=0$; recursively $F_i:=Q_iF_{i-1}$ and
$K_{ij}:=Q_iK_{i-1,j}+(1-Q_i)w_{ij}$, with missing entries zero.
These deterministic coefficients are nonnegative and sum to one.
Put $\mathsf A_i:=iF_i+\sum_j(i-j)K_{ij}$ and $S_i:=1-F_i$.
For every admissible path, squared bias is at most
$a(F_iB+\delta \mathsf A_i)^2$, and the single path
$\theta_j=x_0-(B+j\delta)u$, with fixed unit $u$, attains it at every stage.
Independent batch noises give variance $\mathsf s\sum_jK_{ij}^2$.
Since $Q_i\ge Q_\star$, the age satisfies $\mathsf A_0=0$ and
$\mathsf A_i\ge Q_\star(\mathsf A_{i-1}+1)$. Thus $\mathsf A_i\ge\sum_{k=1}^iQ_\star^k\to\mathsf L_m$,
and the same path has limit inferior risk at least $\mathsf a\mathsf L_m^2$.
If $F_i$ has a positive limit, then $\mathsf A_i\ge iF_i$ makes this risk infinite.
Otherwise $S_i\to1$. For $S_i>0$, at least half the coefficient mass lies
at integer ages no larger than twice its mean age. Cauchy--Schwarz on these
ages yields
\begin{equation}\label{eq:noisy-moment-bound}
 \sum_{j\le i}K_{ij}^2\ge\frac{S_i^3}{8(\mathsf A_i+1)}.
\end{equation}
Indeed, put $M_i':=\sum_j(i-j)K_{ij}\le\mathsf A_i$. The ages at most
$2M_i'/S_i$ carry at least $S_i/2$ mass on at most $2M_i'/S_i+1$ integers.
Their squared coefficients sum to at least $S_i^3/[4(2M_i'+S_i)]$.
Since $S_i\le1$, risk is at least
$S_i^3[\mathsf a\mathsf A_i^2+\mathsf s/(8(\mathsf A_i+1))]$.
For every $x\ge0$,
$\mathsf a x^2+\mathsf s/[8(x+1)]\ge Z_{\rm iso}/16$:
if $x\le1$ use the noise term; if $x\ge1$ use $x+1\le2x$
and split at $x=r_\star$.
The risk decomposition and \eqref{eq:noisy-moment-bound}, with $S_i\to1$,
prove the second lower bound on the same path.
The maximum of the two bounds is at least their stated sum divided by 17.

For a uniform window $h$ and full calls, the limiting observation kernel is
uniform averaging convolved with the geometric sequence
$(1-Q_\star),(1-Q_\star)Q_\star,\ldots$. Consequently
\begin{equation}\label{eq:noisy-window-risk}
 \sup_{\theta\in\Theta_{v,B}}\limsup_i
 \mathbb E_\theta\norm{x_{i+1}-\theta_i}_{aI}^2
 \overset{\eqref{eq:noisy-main-stage}}{=}\mathsf a[\mathsf L_m+(h-1)/2]^2+\mathsf s\mathsf V_h(Q_\star),
\end{equation}
where its squared coefficient sum satisfies
\begin{equation}\label{eq:noisy-window-variance}
 \mathsf V_h(Q):=\frac{1-Q}{1+Q}
 \frac{h+2\sum_{l=1}^{h-1}(h-l)Q^l}{h^2}
 \le\min\{1/h,(1-Q)/(1+Q)\}.
\end{equation}
The inequality is the $\ell^1$--$\ell^2$ convolution bound in both orders.
For the proof only, extend the attaining ramp and noises to negative indices.
After stage $h-1$, the actual and infinite-history reference recursions use
the same centers; their difference contracts by $Q_\star$ each stage from
states with finite second moments. Cauchy--Schwarz transfers the limiting risk;
no prehistory is supplied to the algorithm. If $r_\star\le1$, $h=1$ gives risk at most
$\mathsf a\mathsf L_m^2+Z_{\rm iso}$. If $r_\star>1$ and
$\mathsf L_m\ge r_\star$, $h=1$ gives at most
$\mathsf a\mathsf L_m^2+Z_{\rm iso}/2$. Otherwise \eqref{eq:noisy-window}
gives mean age at most $r_\star$ and
$\max\{h_m,2\mathsf L_m+1\}\ge r_\star$.
Both squared bias and variance are at most $Z_{\rm iso}$.
This proves the upper bound with one policy belonging to both classes.
\end{proof}

\subsection{Exact calls, deterministic coefficients, and one worst path}
For $f(x)-f(s)=a\norm{x-s}^2/2$, a radius-$a\gamma\norm{x-s}$ ball contains
$s$ precisely when $a\gamma\ge1$ or $x=s$. If $0\le a\gamma\le1$, the unique
ball minimizer is $s+(1-a\gamma)(x-s)$, including the zero-radius and terminal
cases.

For a uniform window and a fixed step size, \eqref{eq:noisy-main-stage} also
describes one round of the local fixed-point method of Malinovskiy et
al.~\cite[Algorithm~1]{malinovskiy2020local}, with one worker per retained batch.
After $m\ge1$ gradient steps of size $\gamma$ from $x_i$, worker $j$ returns
$Q_i x_i+(1-Q_i)z_j$ with $Q_i=(1-a\gamma)^m$. Averaging over the workers
replaces $z_j$ by $s_i$.

Composing calls about the same $s_i$ proves \eqref{eq:noisy-kernel}.
Its induction gives
\begin{equation}\label{eq:noisy-coefficient-mass}
 F_i+\sum_{j=0}^iK_{ij}=1,\qquad F_i\ge0,\quad K_{ij}\ge0,\qquad
 x_{i+1}\overset{\eqref{eq:noisy-kernel}}{=}F_ix_0+\sum_{j=0}^iK_{ij}z_j.
\end{equation}
All coefficients are deterministic, so they can be taken outside expectations.
Writing $\eta_j:=z_j-\theta_j$, independence and
$\operatorname{Cov}(\eta_j)=\nu^2I/a$ yield
\begin{equation}\label{eq:noisy-risk-decomposition}
\begin{aligned}
 \mathbb E_\theta\norm{x_{i+1}-\theta_i}_{aI}^2
 &\overset{\eqref{eq:noisy-coefficient-mass}}{=}
 a\left\|F_i(x_0-\theta_i)+\sum_{j\le i}K_{ij}(\theta_j-\theta_i)\right\|^2
 +\mathsf s\sum_{j\le i}K_{ij}^2\\
 &\overset{\eqref{eq:stream-paths}}{\le}
 a(F_iB+v\mathsf T_i)^2+\mathsf s\sum_{j\le i}K_{ij}^2.
\end{aligned}
\end{equation}
The path $\theta_j=x_0-(B+vt_j)u$ belongs to $\Theta_{v,B}$, and every
vector in the bias sum is a nonnegative multiple of $u$. It attains equality
for all $i$ and all admissible deterministic coefficient arrays. This
simultaneous attainment justifies the order of supremum and limit superior
in \eqref{eq:noisy-policy-risk}; no horizon-dependent path is needed.
The construction is valid also for $B=0$.

At the first stage, $F_0=Q_0$, $K_{00}=1-Q_0$, and $\mathsf T_0=0$, so
\begin{equation}\label{eq:noisy-first-stage}
 \sup_{\theta\in\Theta_{v,B}}\mathbb E_\theta\norm{x_1-\theta_0}_{aI}^2
 \overset{\eqref{eq:noisy-exact-clock},\eqref{eq:noisy-kernel}}{=}
 aQ_0^2B^2+\mathsf s(1-Q_0)^2.
\end{equation}
For no executed call this is $aB^2$; if $Q_0=0$, it is $\mathsf s$.
The initial point $x_0$ is deterministic. Later warm starts $x_i$ are noisy
and correlated with the retained batches; their noise is already included
in $K_{ij}$. Restarting the formula from a data-fitted initial point requires
its original noise coefficients or the corresponding covariance terms.
An RMS bound cannot simply replace the deterministic initialization assumption.

For clarity, write $\zeta_i:=x_{i+1}-\mathbb E x_{i+1}$ for centered output
noise. Shared observations give the cross-stage covariance
\begin{equation}\label{eq:noisy-cross-covariance}
 \operatorname{Cov}(\zeta_i,\zeta_l)
 \overset{\eqref{eq:noisy-coefficient-mass}}{=}
 \frac{\nu^2}{a}\sum_{j=0}^{\min(i,l)}K_{ij}K_{lj}\,I_d.
\end{equation}
Each batch contributes a single noise vector. Its coefficients are summed
before squaring.
For example, in the stationary scalar model with $a=\nu^2=1$, $x_0=0$,
and one call with $\gamma=1/2$ per stage, retain batch 0 first and batches
0 and 1 uniformly next. Then $x_1=z_0/2$ and $x_2=z_0/2+z_1/4$, so
$\operatorname{Var}(x_2)=5/16$. Incorrectly treating the warm start and
new retained center as independent gives $3/16$.

For $i\ge1$, substitute \eqref{eq:noisy-kernel} into the definition of
$\mathsf T_i$. The mass already present at the previous stage is one by
\eqref{eq:noisy-coefficient-mass}; increasing its ages by $\tau_{i-1}$ gives
\eqref{eq:noisy-age-clock}. For irregular computation rates a useful necessary
prediction floor is obtained recursively from
\begin{equation}\label{eq:noisy-irregular-floor}
 \underline F_i:=\prod_{l=0}^i\underline Q_l,\qquad T_0^{\min}:=0,\qquad
 T_i^{\min}:=\underline Q_i(T_{i-1}^{\min}+\tau_{i-1})\quad(i\ge1).
\end{equation}
Each actual residual satisfies $Q_i\ge\underline Q_i$. Products and
induction give $F_i\ge\underline F_i$ and $\mathsf T_i\ge T_i^{\min}$.
In particular, the age floor unrolls as
\begin{equation}\label{eq:noisy-irregular-unrolled}
 T_i^{\min}\overset{\eqref{eq:noisy-irregular-floor}}{=}
 \sum_{j=0}^{i-1}\tau_j\prod_{l=j+1}^i\underline Q_l\qquad(i\ge1).
\end{equation}
On the same straight path,
\begin{equation}\label{eq:noisy-irregular-risk-floor}
 \mathbb E_\theta\norm{x_{i+1}-\theta_i}_{aI}^2
 \overset{\eqref{eq:noisy-exact-clock},\eqref{eq:noisy-irregular-floor}}{\ge}
 a(\underline F_iB+vT_i^{\min})^2\ge av^2(T_i^{\min})^2.
\end{equation}
This is a necessary component of the noisy risk, not the entire optimal noisy
risk. The complete finite-stage answer for a specified policy is
\eqref{eq:noisy-exact-clock}. There is no replacement of $v\tau_{i-1}$ by
$v m_i$: $m_i$ controls contraction during the new interval, while
$\tau_{i-1}$ is the physical time elapsed since the preceding coefficient.

The age $\mathsf T_i$ is measured from $t_i$, because the stipulated target is
$\theta_i$, even though $x_{i+1}$ is returned at the end of that stage.
If instead that output is tested against the next coefficient $\theta_{i+1}$,
then its exact worst risk is
\begin{equation}\label{eq:noisy-next-target}
 \sup_{\theta\in\Theta_{v,B}}\mathbb E_\theta\norm{x_{i+1}-\theta_{i+1}}_{aI}^2
 \overset{\eqref{eq:noisy-coefficient-mass},\eqref{eq:stream-paths}}{=}
 a\{F_iB+v(\mathsf T_i+\tau_i)\}^2+\mathsf s\sum_{j\le i}K_{ij}^2.
\end{equation}
To prove this equality, increase every age in the bias bound by $\tau_i$;
the total coefficient mass is one. The same straight path again attains
all bounds. No law between arrival times is postulated, and no guarantee
for a continuously changing test target is inferred. A zero-budget stage has
$Q_i=\underline Q_i=1$ and simply adds the elapsed time to the age.

\subsection{Full lower-bound argument, including nonstationary policies}
Put $Q:=Q_\star$, $\mathsf A_i:=\mathsf T_i/\tau$, and $S_i:=\sum_jK_{ij}=1-F_i$.
The age recursion and the straight path give
\begin{equation}\label{eq:noisy-age-lower}
 \mathsf A_i\overset{\eqref{eq:noisy-age-clock}}{\ge}\sum_{k=1}^iQ^k,
 \qquad
 \mathbb E_\theta\norm{x_{i+1}-\theta_i}_{aI}^2
 \overset{\eqref{eq:noisy-exact-clock}}{\ge}
 \mathsf a \mathsf A_i^2+\mathsf s\sum_{j\le i}K_{ij}^2.
\end{equation}
The empty sum at $i=0$ is zero. This avoids any ambiguity at $Q=0$.
Since $F_i$ is nonincreasing, it has a limit. If that limit is positive,
$\mathsf A_i\ge iF_i\to\infty$, so the lower bound is immediate. Otherwise $S_i\to1$.
For $S_i>0$, set $M_i':=\sum_j(i-j)K_{ij}$. If $M_i'>0$, Markov's
inequality applied to the normalized masses $K_{ij}/S_i$ puts mass at least
$S_i/2$ on at most $\lfloor2M_i'/S_i\rfloor+1$ ages. Cauchy--Schwarz gives
\begin{equation}\label{eq:noisy-mass-proof}
 \sum_jK_{ij}^2\ge
 \frac{(S_i/2)^2}{2M_i'/S_i+1}
 =\frac{S_i^3}{4(2M_i'+S_i)}
 \ge\frac{S_i^3}{8(\mathsf A_i+1)}.
\end{equation}
For $M_i'=0$, all mass lies at age zero and the same final inequality follows
from $\sum_jK_{ij}^2=S_i^2$. Thus \eqref{eq:noisy-moment-bound} holds in both cases.
We used only $M_i'\le \mathsf A_i$ and $S_i\le1$.

Here are the scalar comparisons omitted from the short main proof. Set
$g(x):=\mathsf a x^2+\mathsf s/[8(x+1)]$ for $x\ge0$.
If $x\le1$, then $g(x)\ge\mathsf s/16\ge Z_{\rm iso}/16$.
If $x\ge1$ and $x\ge r_\star$, then
$\mathsf a x^2\ge(\mathsf a\mathsf s^2)^{1/3}\ge Z_{\rm iso}$.
If $1\le x<r_\star$, then
$\mathsf s/[8(x+1)]\ge\mathsf s/(16x)>Z_{\rm iso}/16$.
Since $S_i^3\le1$, we have
\begin{equation}\label{eq:noisy-lower-complete}
\begin{aligned}
 \mathbb E_\theta\norm{x_{i+1}-\theta_i}_{aI}^2
 &\overset{\eqref{eq:noisy-age-lower},\eqref{eq:noisy-moment-bound}}{\ge}
 S_i^3\left(\mathsf a \mathsf A_i^2+\frac{\mathsf s}{8(\mathsf A_i+1)}\right)
 \ge S_i^3 Z_{\rm iso}/16.
\end{aligned}
\end{equation}
Using $S_i\to1$ together with the age floor gives
\begin{equation}\label{eq:noisy-limit-lower}
 \liminf_i\mathbb E_\theta\norm{x_{i+1}-\theta_i}_{aI}^2
 \overset{\eqref{eq:noisy-age-lower},\eqref{eq:noisy-lower-complete}}{\ge}
 \max\{\mathsf a\mathsf L_m^2,Z_{\rm iso}/16\}
 \ge\frac{Z_{\rm iso}+\mathsf a\mathsf L_m^2}{17}.
\end{equation}
The final inequality follows by writing
$Z_{\rm iso}+\mathsf a\mathsf L_m^2\le
16\max\{Z_{\rm iso}/16,\mathsf a\mathsf L_m^2\}+
\max\{Z_{\rm iso}/16,\mathsf a\mathsf L_m^2\}$.
Taking the policy infimum proves the lower bound for either class.
In particular, allowing deterministic per-call retuning below the cap does
not eliminate this order of risk.

\paragraph{Randomization independent of the responses.}
Let the weights, executed counts, and multipliers of
Definition~\ref{def:noisy-policy} be measurable functions of an additional
random element $\Xi$ and of the inputs permitted there. The rule and the
law of $\Xi$ are the same for every coefficient path, $\Xi$ is independent
of all response noises, and for every value of $\Xi$ the controls satisfy
the restrictions of the fixed or the capped class. Expectations include $\Xi$.
\begin{proposition}[Independent randomization does not change the bounds]\label{prop:noisy-randomized}
For each of the two classes so enlarged, \eqref{eq:noisy-matching} holds
with the same constants, including the lower bound
$\max\{Z_{\rm iso}/16,\mathsf a\mathsf L_m^2\}$.
\end{proposition}
\begin{proof}
Deterministic policies remain admissible, so the upper bound is unchanged.
Fix an enlarged policy and the straight path $\theta_j=x_0-(B+j\delta)u$,
which does not depend on $\Xi$. Conditionally on $\Xi$, the coefficients in
\eqref{eq:noisy-kernel} are deterministic and the batch noises keep their
law. The proof of \eqref{eq:noisy-limit-lower} therefore applies, for every
value of $\Xi$, to the conditional risk
$\varrho_i(\Xi):=\mathbb E_\theta[\norm{x_{i+1}-\theta_i}_{aI}^2\mid\Xi]$.
Fatou's lemma gives
\begin{equation}\label{eq:noisy-randomized-fatou}
 \limsup_i\mathbb E_\theta\norm{x_{i+1}-\theta_i}_{aI}^2
 \ge\liminf_i\mathbb E\varrho_i(\Xi)
 \ge\mathbb E\liminf_i\varrho_i(\Xi)
 \overset{\eqref{eq:noisy-limit-lower}}{\ge}
 \max\{\mathsf a\mathsf L_m^2,Z_{\rm iso}/16\}.
\end{equation}
Taking the policy infimum proves the lower bound.
\end{proof}
One path serves every value of $\Xi$, and the conditional bound is on a
limit inferior; no exchange of an expectation with a limit superior is used.
Controls fitted from earlier responses are not of this form, because they
are not independent of the noises; Appendix~\ref{app:noisy-independence}
still applies to them. In particular, the proposition does not cover
adaptation to unknown drift or noise levels.

\subsection{Exact uniform-window risk and the startup transient}
Execute $m$ calls with $\gamma_\star$ and retain the last $h$ batches, using
$\min\{h,i+1\}$ batches at startup. Let $Q:=Q_\star$ and define two probability
sequences on the nonnegative integers:
$g_0:=1-Q$, $g_k:=(1-Q)Q^k$ for $k\ge1$, and
$u_l:=\mathbf1_{\{0\le l<h\}}/h$.
Their convolution $p:=g*u$ has mean age
$\sum_{l\ge0}l p_l=Q/(1-Q)+(h-1)/2$.
For independent batch noises, its prediction variance is
$\mathsf s\sum_l p_l^2$. Geometric summation gives
\begin{equation}\label{eq:noisy-convolution-variance}
 \sum_l p_l^2
 =\frac{1-Q}{1+Q}\frac{h+2\sum_{l=1}^{h-1}(h-l)Q^l}{h^2}
 =\frac1h-\frac{2Q(1-Q^h)}{h^2(1-Q^2)}.
\end{equation}
For example, the inner product of $g$ with its shift by $l\ge0$ is
$(1-Q)Q^l/(1+Q)$; summing over the $h^2$ pairs of uniform-window entries
proves the first equality. The second follows by summing the finite
geometric series.
Also $Q(1-Q^h)/(1-Q^2)=\sum_{l=1}^hQ^l/(1+Q)$ is strictly increasing
on $[0,1)$: each summand has positive derivative on $(0,1)$, and the
$l=1$ derivative is positive at zero. Thus the variance in
\eqref{eq:noisy-convolution-variance} decreases with $Q$, whereas squared
lag increases. This proves the fixed-window qualitative comparison in the main text.
The convolution inequality and $\|u\|_1=\|g\|_1=1$ give
$\|p\|_2^2\le\min\{\|u\|_2^2,\|g\|_2^2\}$, proving
\eqref{eq:noisy-window-variance}.

To justify startup without assuming observations before time zero, first
consider the attaining straight path. For the proof only, extend this path
and independent Gaussian noises to all negative indices, and define the
time-invariant reference $\widetilde x_{i+1}:=\sum_{l\ge0}p_lz_{i-l}$ for
all integers $i$. This series exists in mean square because $p$ has finite
first moment and squared sum. The process itself follows the ramp; its
error about $\theta_i$ has a constant second moment. Write
\begin{equation}\label{eq:noisy-startup-constants}
 \begin{aligned}
 \mathcal E_\infty&:=\mathsf a[Q/(1-Q)+(h-1)/2]^2+\mathsf s\mathsf V_h(Q),\\
 C&:=\bigl(\mathbb E\norm{x_{h-1}-\widetilde x_{h-1}}_{aI}^2\bigr)^{1/2}.
 \end{aligned}
\end{equation}
The constant $C$ is finite, including for $h=1$ and arbitrary finite $B$.
It can depend on $B$; no burn-in bound uniform over unbounded initial errors
is asserted.
The actual policy uses only $\min\{h,i+1\}$ available batches, and from
stage $h-1$ onward its centers coincide with those of the reference.
Consequently
\begin{equation}\label{eq:noisy-startup-coupling}
 x_{i+1}-\widetilde x_{i+1}
 \overset{\eqref{eq:noisy-main-stage}}{=}
 Q^{i-h+2}(x_{h-1}-\widetilde x_{h-1})\qquad(i\ge h-1).
\end{equation}
For $h=1$, the incoming reference at stage zero is $\widetilde x_0$, formed
from proof-only negative-index observations. For $Q=0$, the difference is
zero as soon as $i\ge h-1$; no $0^0$ is used in this display.
Let $\mathcal E_i$ denote the finite-stage worst risk in
\eqref{eq:noisy-exact-clock} for this uniform-window policy.
The common attaining path and Cauchy--Schwarz give
\begin{equation}\label{eq:noisy-startup-risk-bound}
 |\mathcal E_i-\mathcal E_\infty|
 \overset{\eqref{eq:noisy-startup-constants},\eqref{eq:noisy-startup-coupling}}{\le}
 2\sqrt{\mathcal E_\infty}\,C Q^{i-h+2}+C^2 Q^{2(i-h+2)}.
\end{equation}
This argument does not assume that the initialization residual and reference
noise are independent. No negative-index observation is given to the algorithm.
For every admissible path, risk at stage $i$ is at most $\mathcal E_i$;
one fixed path attains it at every stage. Thus
\begin{equation}\label{eq:noisy-startup-quantifiers}
 \sup_{\theta\in\Theta_{v,B}}\limsup_i
 \mathbb E_\theta\norm{x_{i+1}-\theta_i}_{aI}^2
 \overset{\eqref{eq:noisy-exact-clock},\eqref{eq:noisy-startup-risk-bound}}{=}
 \lim_i\mathcal E_i\overset{\eqref{eq:noisy-startup-risk-bound}}{=}\mathcal E_\infty.
\end{equation}
This proves \eqref{eq:noisy-window-risk}.

For completeness, if $r_\star>1$ and $\mathsf L_m<r_\star$, the prescription
satisfies $h_m-1<2(r_\star-\mathsf L_m)$ and
$h_m\ge2(r_\star-\mathsf L_m)$. Therefore
\begin{equation}\label{eq:noisy-window-proof}
 \mathsf L_m+(h_m-1)/2\overset{\eqref{eq:noisy-window}}{\le}r_\star,\qquad
 \max\{h_m,2\mathsf L_m+1\}\overset{\eqref{eq:noisy-window}}{\ge}r_\star+1/2,
\end{equation}
so each term of \eqref{eq:noisy-window-risk} is at most $Z_{\rm iso}$.
If $\mathsf L_m\ge r_\star>1$, $h_m=1$ and its variance is at most
$\mathsf s/(2r_\star)=Z_{\rm iso}/2$. If $r_\star\le1$, then
$Z_{\rm iso}=\mathsf s$ and $h_m=1$. These three cases prove the uniform
upper constant in \eqref{eq:noisy-matching}.

\paragraph{Current-only retention with many calls.}
Take $h=1$ in \eqref{eq:noisy-window-risk}: retain only the newest batch
and execute all $m$ calls with $\gamma_\star$. The risk of this policy, in
the sense of \eqref{eq:noisy-policy-risk}, is
\begin{equation}\label{eq:noisy-current-risk}
 \mathcal E_m^{\rm cur}:=\mathsf a\mathsf L_m^2
 +\mathsf s\,\frac{1-Q_\star}{1+Q_\star}.
\end{equation}
\begin{corollary}[Current-only retention under many calls]\label{cor:noisy-current}
Under the assumptions of Theorem~\ref{thm:noisy-matching}, let
$r_\star\ge1$ and $Q_\star\le1/4$. Then, for either class,
\begin{equation}\label{eq:noisy-current-ratio}
 \mathcal E_m^{\rm cur}\ge\frac{3\mathsf s}5
 \ge\frac{r_\star}4\,\mathcal R_m(\Pi_m).
\end{equation}
If also $a\gamma_\star<1$, then
$\mathcal E_{m+1}^{\rm cur}>\mathcal E_m^{\rm cur}$, and
$\mathcal E_m^{\rm cur}\to\mathsf s$ as $m\to\infty$.
\end{corollary}
\begin{proof}
The condition $r_\star\ge1$ means $\mathsf s\ge\mathsf a$ and gives
$Z_{\rm iso}=\mathsf s/r_\star\ge\mathsf a$. For $Q_\star\le1/4$, the
variance term in \eqref{eq:noisy-current-risk} is at least $3\mathsf s/5$
and $\mathsf L_m\le1/3$, so \eqref{eq:noisy-matching} gives
$\mathcal R_m(\Pi_m)\le2(Z_{\rm iso}+\mathsf a/9)\le20\mathsf s/(9r_\star)$.
This proves \eqref{eq:noisy-current-ratio}. As a function of $Q:=Q_\star$,
the right side of \eqref{eq:noisy-current-risk} has derivative
\begin{equation}\label{eq:noisy-current-derivative}
 \frac{2\mathsf aQ}{(1-Q)^3}-\frac{2\mathsf s}{(1+Q)^2}
 \le\frac{32\mathsf a}{27}-\frac{32\mathsf s}{25}<0
 \qquad(0\le Q\le1/4).
\end{equation}
For $0<a\gamma_\star<1$, $Q_\star=(1-a\gamma_\star)^m$ decreases strictly to
zero as $m$ grows. This proves the remaining claims.
\end{proof}
The optimal risk is at most $20Z_{\rm iso}/9$ throughout this range. Thus,
once $Q_\star\le1/4$, every further executed call at window one moves the
risk toward the variance $\mathsf s$ of a single batch estimate. The loss
factor $r_\star/4=(\mathsf s/\mathsf a)^{1/3}/4$ grows as drift slows or
noise rises. This is the case $h=1$ of the fixed-window comparison after
Theorem~\ref{thm:noisy-matching}. It concerns executed calls: a larger
available budget cannot worsen the best policy. If $a\gamma_\star=1$, then
$\mathcal E_m^{\rm cur}=\mathsf s$ for every $m$. In
Figure~\ref{fig:noisy-v175}, $r_\star=100^{1/3}$, $Q_\star\le1/4$ for
$m\ge14$, and $\mathcal E_{40}^{\rm cur}=0.9709$.

\paragraph{Planning with misspecified drift or noise.}
The window \eqref{eq:noisy-window} depends on the supplied drift speed and
noise level only through $r_\star$; $\mathsf L_m$ involves neither. Suppose
that it is planned with $\alpha r_\star$ in place of $r_\star$, for some
$\alpha>0$:
\begin{equation}\label{eq:noisy-misspecified-window}
 h_m^\alpha:=\begin{cases}1,&\alpha r_\star\le1,\\
 \max\{1,\lceil2(\alpha r_\star-\mathsf L_m)\rceil\},&\alpha r_\star>1.
 \end{cases}
\end{equation}
An assumed speed $cv$ gives $\alpha=c^{-2/3}$, and an assumed noise variance
$c\sigma^2$ gives $\alpha=c^{1/3}$.
\begin{corollary}[A constant-factor error costs a constant factor]\label{cor:noisy-misspecified}
Under the assumptions of Theorem~\ref{thm:noisy-matching}, execute all $m$
calls with $\gamma_\star$ and retain the most recent $h_m^\alpha$ batches
uniformly. The risk of this policy, in the sense of
\eqref{eq:noisy-policy-risk}, is at most
\begin{equation}\label{eq:noisy-misspecified-risk}
 \mathsf a\mathsf L_m^2
 +2\max\{\alpha^2,1/\alpha\}(\mathsf a\mathsf s^2)^{1/3}.
\end{equation}
If $r_\star\ge1$, this is at most
$(1+32\max\{\alpha^2,1/\alpha\})\,\mathcal R_m(\Pi_m)$ for either class.
\end{corollary}
\begin{proof}
Write $h:=h_m^\alpha$, $r:=\alpha r_\star$, and
$\bar Z:=(\mathsf a\mathsf s^2)^{1/3}=\mathsf ar_\star^2=\mathsf s/r_\star$.
Since $(1-Q_\star)/(1+Q_\star)=1/(2\mathsf L_m+1)$,
\eqref{eq:noisy-window-risk} and \eqref{eq:noisy-window-variance} bound the
risk by
\begin{equation}\label{eq:noisy-misspecified-proof}
 \mathsf a[\mathsf L_m+(h-1)/2]^2
 +\frac{\mathsf s}{\max\{h,2\mathsf L_m+1\}}.
\end{equation}
If $h\ge2$, then $h-1<2(r-\mathsf L_m)\le h$. The first inequality bounds
the mean age $\mathsf L_m+(h-1)/2$ by $r$, so the squared bias is below
$\alpha^2\bar Z$. The second gives $\max\{h,2\mathsf L_m+1\}\ge r+1/2$, as in
\eqref{eq:noisy-window-proof}, so the variance is below
$\mathsf s/r=\bar Z/\alpha$. If $h=1$, the squared bias is
$\mathsf a\mathsf L_m^2$. For $r\le1$ the variance is at most
$\mathsf s=r_\star\bar Z\le\bar Z/\alpha$; for $r>1$, $h=1$ forces
$2\mathsf L_m+1\ge2r$, and the variance is at most $\bar Z/(2\alpha)$.
This proves \eqref{eq:noisy-misspecified-risk}. If $r_\star\ge1$, then
$\bar Z=Z_{\rm iso}$, and the lower bound
$\max\{Z_{\rm iso}/16,\mathsf a\mathsf L_m^2\}$ of
Theorem~\ref{thm:noisy-matching} gives the last claim.
\end{proof}
For $\alpha=1$ and $r_\star\ge1$ this recovers the upper bound in
\eqref{eq:noisy-matching}. A window that is too long pays $\alpha^2$ in
squared bias; one that is too short pays $1/\alpha$ in variance. An assumed
speed $v/4$ gives $\alpha=4^{2/3}$ and multiplies the second term of
\eqref{eq:noisy-misspecified-risk} by $6.3$; an assumed speed $4v$ multiplies it
by $2.5$. These are factors in the bound, not ratios of attained risks.
This is robustness of the prescription to a
constant-factor error, not adaptation: $\alpha$ is not chosen from the data.
For $r_\star<1$ the scale $(\mathsf a\mathsf s^2)^{1/3}$ exceeds
$Z_{\rm iso}=\mathsf s$ by the factor $1/r_\star$, and no comparison with the
optimum is claimed.

\paragraph{Further calls at a fixed window.}
Fix an integer $h\ge1$: retain the most recent $h$ batches uniformly,
truncated to the available history during startup, and execute all $m$
calls with $\gamma_\star$. By \eqref{eq:noisy-window-risk}, the risk of this
policy, in the sense of \eqref{eq:noisy-policy-risk}, is
\begin{equation}\label{eq:noisy-fixed-window-risk}
 \mathcal E_{h,m}:=\mathsf a[\mathsf L_m+(h-1)/2]^2
 +\mathsf s\mathsf V_h(Q_\star).
\end{equation}
At $Q_\star=0$ it equals $\bar{\mathcal E}(h)$, where
$\bar{\mathcal E}(x):=\mathsf a(x-1)^2/4+\mathsf s/x$ for real $x\ge1$.
This function is strictly convex and is smallest at the root
$h_{\rm c}\ge1$ of
\begin{equation}\label{eq:noisy-critical-window}
 h_{\rm c}^2(h_{\rm c}-1)=2r_\star^3.
\end{equation}
\begin{corollary}[Threshold window for further calls]\label{cor:noisy-window-threshold}
Under the assumptions of Theorem~\ref{thm:noisy-matching}, let
$0<a\gamma_\star<1$. If $h\ge h_{\rm c}$, then
$\mathcal E_{h,m+1}<\mathcal E_{h,m}$ for every $m\ge1$. If $h<h_{\rm c}$,
there is $\bar m\ge1$ such that $\mathcal E_{h,m+1}\le\mathcal E_{h,m}$ for
$m<\bar m$ and $\mathcal E_{h,m+1}>\mathcal E_{h,m}$ for every $m\ge\bar m$.
In both cases $\mathcal E_{h,m}\to\bar{\mathcal E}(h)$ as $m\to\infty$.
\end{corollary}
\begin{proof}
Let $\ell\ge0$ stand for $\mathsf L_m$, so that $Q_\star=\ell/(1+\ell)$, and
put $f_h(y):=(2+y)^{-1}(1+y)^{1-h}$ for $y>0$. Substitution in
\eqref{eq:noisy-convolution-variance} gives, for $\ell>0$,
\begin{equation}\label{eq:noisy-fixed-window-lag}
 h^2\mathsf V_h\!\left(\frac{\ell}{1+\ell}\right)
 =h-\frac12-\ell+\frac1{2(1+2\ell)}+2\ell f_h(1/\ell).
\end{equation}
Both factors $u,v$ of $f_h$ are positive, nonincreasing and convex, so every
term of $f_h''=u''v+2u'v'+uv''$ is nonnegative. Therefore
$(\ell f_h(1/\ell))''=f_h''(1/\ell)/\ell^3\ge0$. The last term of
\eqref{eq:noisy-fixed-window-lag} equals
$2\ell^{h+1}/[(1+2\ell)(1+\ell)^{h-1}]$; it vanishes at $\ell=0$ together
with its derivative. Hence
\begin{equation}\label{eq:noisy-fixed-window-function}
 \mathcal E_h(\ell):=\mathsf a[\ell+(h-1)/2]^2
 +\mathsf s\mathsf V_h\!\left(\frac{\ell}{1+\ell}\right)
\end{equation}
is strictly convex on $[0,\infty)$, with
$\mathcal E_{h,m}=\mathcal E_h(\mathsf L_m)$ and
\begin{equation}\label{eq:noisy-fixed-window-slope}
 \mathcal E_h'(0)
 \overset{\eqref{eq:noisy-fixed-window-lag}}{=}
 \mathsf a(h-1)-\frac{2\mathsf s}{h^2}
 =\frac{\mathsf a}{h^2}\bigl[h^2(h-1)-2r_\star^3\bigr].
\end{equation}
Since $x^2(x-1)$ increases on $[1,\infty)$, the bracket is nonnegative
exactly when $h\ge h_{\rm c}$. For $0<a\gamma_\star<1$, $\mathsf L_m$
decreases strictly to zero as $m$ grows; continuity of $\mathcal E_h$ at
zero gives the limit. If $h\ge h_{\rm c}$, then $\mathcal E_h'(0)\ge0$, so
$\mathcal E_h$ is strictly increasing. This proves the first claim.
If $h<h_{\rm c}$, then $\mathcal E_h'(0)<0$ and
$\mathcal E_h(\ell)\to\infty$ as $\ell\to\infty$. Thus, for some
$\ell_h>0$, $\mathcal E_h$ is strictly decreasing on $[0,\ell_h]$ and
strictly increasing on $[\ell_h,\infty)$. Let $\bar m$ be the first $m$
with $\mathcal E_{h,m+1}>\mathcal E_{h,m}$; it exists because
$\mathsf L_m\le\ell_h$ for all large $m$. Then
$\mathsf L_{\bar m+1}<\ell_h$, because $\mathcal E_h$ increases on
$[\ell_h,\infty)$. Hence $\mathsf L_{m+1}<\mathsf L_m<\ell_h$ for every
$m>\bar m$, and the risk increases at each such $m$.
\end{proof}
By \eqref{eq:noisy-fixed-window-lag}, $\mathcal E_h(\ell)$ agrees with
$\bar{\mathcal E}(h+2\ell)$ to first order in $\ell$: a residual lag $\ell$
acts like a window longer by $2\ell$, and further calls remove this
averaging. For this reason the threshold is the minimizer of
$\bar{\mathcal E}$. Corollary~\ref{cor:noisy-current} is the case $h=1$ with
explicit constants. In Figure~\ref{fig:noisy-v175}, $r_\star^3=100$ and
$h_{\rm c}\simeq6.20$. For $h=1$, $\bar m=3$: the risk is $0.229$ at $m=3$
and $0.971$ at $m=40$. ``Best uniform'' uses $h=6$ for $13\le m\le40$; for
this window $\bar m=29$, and the risk is $0.22904$ at $m=29$, $0.22910$ at
$m=40$, and tends to $0.22917$. For $h=7$ and $h=10$ it decreases at every
$m$. Thus the increase exceeds a factor of four at $h=1$ and is below
$0.1\%$ at $h=6$. For $r_\star>1$, $h_{\rm c}<2r_\star$, and the
prescribed window \eqref{eq:noisy-window} satisfies $h_m\ge h_{\rm c}$ once
$\mathsf L_m\le r_\star-h_{\rm c}/2$; further executed calls at such a
window lower the risk. As in Corollary~\ref{cor:noisy-current}, the
statement concerns executed calls at a fixed window: a larger available
budget cannot worsen the best policy. If $a\gamma_\star=1$, then
$\mathcal E_{h,m}=\bar{\mathcal E}(h)$ for every $m$.

\paragraph{A fixed anisotropic covariance.}
Corollary~\ref{cor:noisy-window-threshold} assumes $H_j=aI$. Now let every
batch have the same covariance $H_j=H$, and use its eigenbasis as
coordinates: $H=\operatorname{diag}(a_1,\ldots,a_d)$ with
$a_1\ge\cdots\ge a_d>0$ and $a_d<a_1$. These $a_k$ are unrelated to $a_i$
in \eqref{eq:stream-root}; a second subscript $k$ denotes a coordinate.
Let $a':=\max\{a_k:a_k<a_1\}$ and $J:=\{k:a_k=a_d\}$. The batch estimates
$z_j:=H^{-1}c_j$ are independent, with
$z_j\sim\mathcal N(\theta_j,\nu^2H^{-1})$. The paths are those of
Theorem~\ref{thm:noisy-matching}: $\theta\in\Theta_{v,B}$, with $t_i=i\tau$
and $\delta=v\tau$.

Retain the most recent $h$ batches uniformly, truncated to the available
history during startup. Then $G_i=H$, and $s_i$ is the average of the
retained $z_j$. In every stage execute $m\ge1$ steps of one kind: gradient
steps \eqref{eq:stream-gd-step} with $0<\gamma\le1/a_1$, or exact calls
whose multipliers \eqref{eq:matrix-planned-radius} realize one planned
parameter $\lambda>0$. By \eqref{eq:stream-gd-step} and
\eqref{eq:matrix-resolvent}, one step multiplies coordinate $k$ of $y-s_i$
by
\begin{equation}\label{eq:aniso-step-factor}
 q_k:=1-\gamma a_k\qquad\text{or}\qquad q_k:=(1+\lambda a_k)^{-1},
\end{equation}
respectively. In both cases $0\le q_k<1$, and $q_k<q_l$ whenever
$a_k>a_l$; thus $q_1<q_d$. Put
\begin{equation}\label{eq:aniso-scales}
 Q_k:=q_k^m,\qquad \mathsf L_{k,m}:=\frac{Q_k}{1-Q_k},\qquad
 \mathsf a_1:=a_1\delta^2,\qquad
 \mathcal N_{h,m}:=\nu^2\sum_{k=1}^d\mathsf V_h(Q_k),
\end{equation}
and
\begin{equation}\label{eq:aniso-excess}
 \varepsilon_{h,m}:=\frac{a'\,\mathsf L_{d,m}^2}{(h-1)(a_1-a')}
 \quad(h\ge2),\qquad
 \varepsilon_{1,m}:=\sqrt{a'/a_1}\,\mathsf L_{d,m}.
\end{equation}
The risk of this policy is
\begin{equation}\label{eq:aniso-risk}
 \mathcal R^H_{h,m}:=\sup_{\theta\in\Theta_{v,B}}\limsup_{i\to\infty}
 \mathbb E_\theta\norm{x_{i+1}-\theta_i}_H^2.
\end{equation}
\begin{corollary}[Late steps under a fixed anisotropic covariance]\label{cor:aniso-late-steps}
In this model the following holds for every $h\ge1$ and $m\ge1$.
\begin{enumerate}
\item On the ramp $\theta_j=x_0-j\Delta$, for any $\Delta\in\R^d$,
\begin{equation}\label{eq:aniso-ramp}
 \lim_{i\to\infty}\mathbb E_\theta\norm{x_{i+1}-\theta_i}_H^2
 =\sum_{k=1}^da_k\Delta_k^2\bigl[\mathsf L_{k,m}+(h-1)/2\bigr]^2
 +\mathcal N_{h,m}.
\end{equation}
\item The risk satisfies
\begin{equation}\label{eq:aniso-two-sided}
 \mathsf a_1\bigl[\mathsf L_{1,m}+(h-1)/2\bigr]^2+\mathcal N_{h,m}
 \le\mathcal R^H_{h,m}
 \le\mathsf a_1\bigl[\mathsf L_{1,m}+(h-1)/2+\varepsilon_{h,m}\bigr]^2
 +\mathcal N_{h,m}.
\end{equation}
\item $\mathcal R^H_{h,m+1}>\mathcal R^H_{h,m}$ for all sufficiently large
$m$, and $\mathcal R^H_{h,m}\to\mathsf a_1(h-1)^2/4+\mathsf s/h$ as
$m\to\infty$.
\end{enumerate}
\end{corollary}
\begin{proof}
Coordinate $k$ of every output $x_{i+1}$ coincides with the output of the
one-dimensional case of Definition~\ref{def:noisy-policy} with curvature
$a_k$, fixed multiplier $(1-q_k)/a_k\le1/a_k$, the same window, and batch
estimates $z_{j,k}\sim\mathcal N(\theta_{j,k},\nu^2/a_k)$: both follow
\eqref{eq:noisy-main-stage} with $Q_i=Q_k$. In that case
$\mathsf s=\nu^2$ and $Q_\star=Q_k$. Coordinate $k$ of the ramp is the
attaining path of Proposition~\ref{prop:noisy-clock} for $B=0$ and
increment $|\Delta_k|$. By that proposition and
\eqref{eq:noisy-startup-quantifiers}, neither of which uses a positive
increment, the risk of coordinate $k$ converges to
$a_k\Delta_k^2[\mathsf L_{k,m}+(h-1)/2]^2+\nu^2\mathsf V_h(Q_k)$. Since
$\norm x_H^2=\sum_ka_kx_k^2$, summation over $k$ gives claim~1.

The ramp with $\Delta=(\delta,0,\ldots,0)$ lies in $\Theta_{v,B}$, so
claim~1 gives the lower bound in \eqref{eq:aniso-two-sided}. For the upper
bound fix $\theta\in\Theta_{v,B}$ and $i\ge h$, and put
$c_i:=h^{-1}\sum_{j=i-h+1}^i\theta_j$, $g_i:=c_i-c_{i-1}$,
$e_i:=\mathbb Ex_{i+1}-c_i$, and
$\mathsf Q:=\operatorname{diag}(Q_1,\ldots,Q_d)$. Then
$\mathbb Es_i=c_i$, $\norm{c_i-\theta_i}\le\delta(h-1)/2$, and
$\norm{g_i}\le\delta$. Since $x_{i+1}=s_i+\mathsf Q(x_i-s_i)$, we have
$e_i=\mathsf Q(e_{i-1}-g_i)$, and therefore
\begin{equation}\label{eq:aniso-unrolled}
 e_i=\mathsf Q^{\,i-h+1}e_{h-1}
 -\sum_{r=1}^{i-h+1}\mathsf Q^{\,r}g_{i-r+1}.
\end{equation}
Every coordinate of $\mathbb Ex_h$ and of $c_{h-1}$ is a convex combination
of the corresponding coordinates of $x_0,\theta_0,\ldots,\theta_{h-1}$, so
$\norm{e_{h-1}}\le\sqrt d\,(B+(h-1)\delta)$. The mean error is
$\mu_i:=\mathbb Ex_{i+1}-\theta_i=(c_i-\theta_i)+e_i$. Let $u$ be a unit
vector and $w:=\sum_{k:a_k<a_1}u_k^2$. The coordinates with $a_k=a_1$ share
$Q_1$; the others have $a_k\le a'$ and $Q_k\le Q_d$. Hence
\begin{equation}\label{eq:aniso-norms}
 \norm{H^{1/2}u}\le\sqrt{a_1-(a_1-a')w},\qquad
 \norm{\mathsf Q^{\,r}H^{1/2}u}\le\sqrt{a_1}\,Q_1^r+\sqrt{a'w}\,Q_d^r .
\end{equation}
By the Cauchy--Schwarz inequality, \eqref{eq:aniso-unrolled}, and
$\sum_{r\ge1}Q_k^r=\mathsf L_{k,m}$,
\begin{equation}\label{eq:aniso-support}
 u^\top H^{1/2}\mu_i\le\delta\Bigl[\frac{h-1}2\sqrt{a_1-(a_1-a')w}
 +\sqrt{a_1}\,\mathsf L_{1,m}+\sqrt{a'w}\,\mathsf L_{d,m}\Bigr]
 +\sqrt{a_1}\,Q_d^{\,i-h+1}\norm{e_{h-1}}.
\end{equation}
If $h\ge2$, use $\sqrt{a_1-x}\le\sqrt{a_1}-x/(2\sqrt{a_1})$ and maximize the
resulting quadratic in $\sqrt w$; if $h=1$, use $w\le1$. In both cases the
bracket is at most
$\sqrt{a_1}\,[\mathsf L_{1,m}+(h-1)/2+\varepsilon_{h,m}]$. The maximum over
$u$ of the left side is $\norm{\mu_i}_H$, so
$\limsup_i\norm{\mu_i}_H^2\le
\mathsf a_1[\mathsf L_{1,m}+(h-1)/2+\varepsilon_{h,m}]^2$.
The risk at stage $i$ is $\norm{\mu_i}_H^2$ plus the variance of $x_{i+1}$.
This variance does not depend on the path, and it tends to
$\mathcal N_{h,m}$ by claim~1 with $\Delta=0$. This proves claim~2.

For claim~3 write $\mathsf V(\ell):=\mathsf V_h(\ell/(1+\ell))$,
$\ell_m:=\mathsf L_{d,m}$, and $D_m:=\ell_m-\ell_{m+1}>0$. By the proof of
Corollary~\ref{cor:noisy-window-threshold}, $\mathsf V$ is convex and
continuously differentiable on $[0,\infty)$, and
$\mathsf V'(0)=-2/h^2$ by \eqref{eq:noisy-fixed-window-slope}. By
\eqref{eq:noisy-convolution-variance}, $\mathsf V_h$ decreases with $Q$, so
no term of
$\mathcal N_{h,m+1}-\mathcal N_{h,m}
=\nu^2\sum_k[\mathsf V(\mathsf L_{k,m+1})-\mathsf V(\mathsf L_{k,m})]$
is negative, and convexity bounds each of the $|J|$ terms with $k\in J$
from below by $-\mathsf V'(\ell_m)D_m$. By \eqref{eq:aniso-two-sided},
\begin{equation}\label{eq:aniso-difference}
 \mathcal R^H_{h,m+1}-\mathcal R^H_{h,m}\ge
 -|J|\nu^2\mathsf V'(\ell_m)D_m-\mathsf a_1P_m,
\end{equation}
where
$P_m:=(\mathsf L_{1,m}-\mathsf L_{1,m+1}+\varepsilon_{h,m})
(h-1+\mathsf L_{1,m}+\mathsf L_{1,m+1}+\varepsilon_{h,m})$
is the difference of the squared brackets. Here
$\mathsf L_{1,m}\le q_1^m/(1-q_1)$, $\ell_m\le q_d^m/(1-q_d)$, and
$D_m\ge(1-q_d)q_d^m$, with $q_1<q_d$. If $h\ge2$, then
$\varepsilon_{h,m}$ is of order $q_d^{2m}$; if $h=1$, both factors of $P_m$
are of order $q_d^m$. In both cases $P_m/D_m\to0$, while
$-\mathsf V'(\ell_m)\to2/h^2$. Thus the right side of
\eqref{eq:aniso-difference} is positive for all large $m$. Both bounds in
\eqref{eq:aniso-two-sided} tend to $\mathsf a_1(h-1)^2/4+\mathsf s/h$,
because $\mathsf L_{k,m}\to0$ and $\mathsf V_h(0)=1/h$.
\end{proof}
In Corollary~\ref{cor:noisy-window-threshold} a window $h\ge h_{\rm c}$ is
never harmed by a further call. Claim~3 leaves no such window as soon as
two eigenvalues differ. The reason is visible in claim~2. When the output is
close to $s_i$, the worst path of $\Theta_{v,B}$ drifts along the highest
curvature, because $\norm{\cdot}_H\le\sqrt{a_1}\norm{\cdot}$. A residual
lag in the other coordinates then enters the squared bias only at second
order, through $\varepsilon_{h,m}$, whereas it averages their noise at
first order. Late steps remove this averaging. To first order in the lags,
\eqref{eq:aniso-two-sided} reads
\begin{equation}\label{eq:aniso-first-order}
 \mathcal R^H_{h,m}=\frac{\mathsf a_1(h-1)^2}4+\frac{\mathsf s}h
 +\Bigl[\mathsf a_1(h-1)-\frac{2n_1\nu^2}{h^2}\Bigr]\mathsf L_{1,m}
 -\frac{2\nu^2}{h^2}\sum_{k:a_k<a_1}\mathsf L_{k,m}
 +O(\mathsf L_{d,m}^2),
\end{equation}
where $n_1$ is the number of coordinates with $a_k=a_1$. These coordinates
carry the trade-off of Corollary~\ref{cor:noisy-window-threshold}; every
other coordinate only loses from a further step. The limit in claim~3 is
the risk when the output is $s_i$. It depends on $H$ only through $a_1$,
and over real windows it is smallest at the root $h_{\rm ex}\ge1$ of
$h_{\rm ex}^2(h_{\rm ex}-1)=2\mathsf s/\mathsf a_1$.

For example, let $d=2$, $a_1=1$, $a_2=1/10$, $\delta=1/10$, and
$\nu^2=1/2$, with gradient steps and $\gamma=1/10$. Then
$\mathsf a_1=0.01$ and $\mathsf s=1$ as in Figure~\ref{fig:noisy-v175}, so
the limits and $h_{\rm ex}\simeq6.20$ are those of the figure. In the
figure the risk of $h=7$ and of $h=10$ decreases at every $m$. Here
\eqref{eq:aniso-two-sided} bounds the risk of $h=7$ by $0.2143$ at $m=34$,
whereas its limit is $0.2329$, at least $8.6\%$ higher. For $h=10$ the
bound is $0.2960$ at $m=47$ and the limit is $0.3025$, at least $2.1\%$
higher. The two bounds show an increase at every $m\ge194$ for $h=7$ and at
every $m\ge254$ for $h=10$. The effect is small at long windows: for
$h=20$ the limit exceeds the risk at any $m$ by less than $0.2\%$.

Claim~1 shows how the answer depends on the path. Each coordinate carries
the function \eqref{eq:noisy-fixed-window-function} with its own drift
scale $a_k\Delta_k^2$, so
Corollary~\ref{cor:noisy-window-threshold} applies to each summand
separately, and a summand without drift does not decrease with $m$.
That the iteration count trades spectral bias against variance is
classical~\cite{marteau}; the corollary adds the retention window and the
worst path. It concerns one family of policies and is not a lower bound
over policies. It needs one covariance for all batches and steps that act
linearly on $y-s_i$. Exact calls with a fixed $\gamma$ are not covered,
because their effective parameter in \eqref{eq:matrix-resolvent} depends on
the responses. As in Corollary~\ref{cor:noisy-window-threshold}, the
statement concerns executed steps at a fixed window: a larger available
budget cannot worsen the best policy.

\paragraph{A limit on the retained history.}
Theorem~\ref{thm:noisy-matching} gives a sufficient window $h_m$.
How much of this history is necessary? In the same setting, restrict
each loss to the last $W$ batches, where $W\ge1$ is an integer. Thus
$w_{ij}=0$ whenever $i-j\ge W$. Older batches can still influence the
iterate. Write
\begin{equation}\label{eq:limit-scales}
 q:=1-a\gamma_\star\in[0,1),\qquad
 \mathsf L_j:=\frac{q^j}{1-q^j},\qquad
 \xi_j:=1+2\mathsf L_j=\frac{1+q^j}{1-q^j}\qquad(j\ge1).
\end{equation}
Then $Q_\star=q^m$, $\mathsf L_m$ is the delay in \eqref{eq:noisy-scales},
and $\xi_j$ is nonincreasing in $j$. Recall that
$Z_{\rm iso}=\min\{\mathsf s,\mathsf s/r_\star\}$ and
$\mathsf a r_\star^2=\mathsf s/r_\star$. Denote the fixed and capped
classes of Definition~\ref{def:noisy-policy} with this window restriction
by $\Pi^{\rm fix}_{m,W}$ and $\Pi^{\rm cap}_{m,W}$. In the fixed class a
stage may use any number of calls from zero to $m$. Write
$\Pi^{\rm all}_{m,W}$ for the subclass that uses all $m$ calls at every
stage. We use the risk in \eqref{eq:noisy-policy-risk}.
\begin{proposition}[When retained history is needed]\label{prop:window-limit}
Under the assumptions of Theorem~\ref{thm:noisy-matching}, let each loss use
only the last $W\ge1$ batches. If every stage executes all $m$ calls with
$\gamma_\star$, then
\begin{equation}\label{eq:limit-all}
 \max\Bigl\{\frac{Z_{\rm iso}}{16},\,
 \mathsf a\mathsf L_m^2+\frac{\mathsf s}{4(W+\mathsf L_m)}\Bigr\}
 \le\mathcal R_m(\Pi^{\rm all}_{m,W})
 \le2(Z_{\rm iso}+\mathsf a\mathsf L_m^2)
 +\frac{3\mathsf s}{2(W+\mathsf L_m)}.
\end{equation}
If a stage may execute fewer calls, then
\begin{equation}\label{eq:limit-fix}
 \max\Bigl\{\frac{Z_{\rm iso}}{16},\,
 \mathsf a\mathsf L_m^2+\frac{\mathsf s}{W\xi_1}\Bigr\}
 \le\mathcal R_m(\Pi^{\rm fix}_{m,W})
 \le\mathsf a\mathsf L_m^2+\frac{17}{4}Z_{\rm iso}
 +\frac{\mathsf s}{W\xi_1}.
\end{equation}
If step sizes below $\gamma_\star$ are also allowed, then
\begin{equation}\label{eq:limit-cap}
 \frac{Z_{\rm iso}+\mathsf a\mathsf L_m^2}{17}
 \le\mathcal R_m(\Pi^{\rm cap}_{m,W})
 \le\mathsf a\mathsf L_m^2+\frac54Z_{\rm iso},
\end{equation}
and a policy using only the current batch achieves this upper bound.
\end{proposition}
For the two fixed-step classes, put $D=W+\mathsf L_m$ in
\eqref{eq:limit-all} and $D=W\xi_1$ in \eqref{eq:limit-fix}. In either case
the optimal risk is of order $Z_{\rm iso}+\mathsf a\mathsf L_m^2+\mathsf s/D$.
If $D\ge r_\star$, then $\mathsf s/D\le Z_{\rm iso}$. If $D<r_\star$,
then $r_\star>1$ and $\mathsf L_m\le D<r_\star$, so
$\mathsf a\mathsf L_m^2<Z_{\rm iso}$ and
$\mathsf s/D=(r_\star/D)Z_{\rm iso}$. Thus the rate in
Theorem~\ref{thm:noisy-matching} is attainable if and only if
$D\gtrsim r_\star$, where the implicit constant is universal.
\begin{proof}
Restricting the window preserves both lower bounds of
Theorem~\ref{thm:noisy-matching}. This gives $Z_{\rm iso}/16$ in
\eqref{eq:limit-all} and \eqref{eq:limit-fix}, and the lower bound
in \eqref{eq:limit-cap}. Fix a policy and write
$x_{i+1}=F_ix_0+\sum_{j\le i}K_{ij}z_j$ as in \eqref{eq:noisy-kernel} and put
$C_i:=\sum_{j\le i}K_{ij}^2$. On the straight path
$\theta_j=x_0-(B+j\delta)u$, with $u$ a unit vector,
\eqref{eq:noisy-age-lower} bounds the risk at stage $i$ from below by
$\mathsf a\mathsf A_i^2+\mathsf sC_i$, and
$\liminf_i\mathsf A_i\ge\mathsf L_m$. Thus the worst-case risk of this
policy is at least
$\mathsf a\mathsf L_m^2+\mathsf s\liminf_iC_i$.

\emph{All calls executed.} Here $Q_i=Q_\star$ at every stage, so $s_{i-r}$ enters
$x_{i+1}$ with weight $(1-Q_\star)Q_\star^r$ for $0\le r\le i$. Put $k:=\max\{1,\lceil\mathsf L_m\rceil\}$
and let $i\ge W+k$. The $k$ most recent window means have total weight
$1-Q_\star^k$, and involve only the $W+k-1$ batches
$i-W-k+2,\ldots,i$. All coefficients are nonnegative, so these batches carry
total weight at least $1-Q_\star^k$, and the Cauchy--Schwarz inequality
gives $C_i\ge(1-Q_\star^k)^2/(W+k-1)$. If $\mathsf L_m>0$, then
$Q_\star^{-k}=(1+1/\mathsf L_m)^k\ge1+k/\mathsf L_m\ge2$. If
$\mathsf L_m=0$, then $Q_\star=0$. In both cases $1-Q_\star^k\ge1/2$. Since
$k-1\le\mathsf L_m$, we obtain $C_i\ge1/[4(W+\mathsf L_m)]$, which is the
lower bound in \eqref{eq:limit-all}. For the upper bound retain the most
recent $h:=\min\{W,h_m\}$ batches uniformly and execute all calls with
$\gamma_\star$. If $h=h_m$, Theorem~\ref{thm:noisy-matching} bounds the risk
by $2(Z_{\rm iso}+\mathsf a\mathsf L_m^2)$. If $h=W<h_m$, the first term of
\eqref{eq:noisy-window-risk} is smaller than at $h_m$, hence at most
$2(Z_{\rm iso}+\mathsf a\mathsf L_m^2)$, and
\eqref{eq:noisy-window-variance} bounds the second term by
$\mathsf s\min\{1/W,1/\xi_m\}$. This is at most
$3\mathsf s/[2(W+\mathsf L_m)]$, because
$\max\{W,\xi_m\}\ge(2W+\xi_m)/3\ge2(W+\mathsf L_m)/3$.

\emph{Fewer calls allowed.} If $k_i$ calls are executed in stage $i$, then
$Q_i=1$ for $k_i=0$ and $Q_i=q^{k_i}\le q$ otherwise. By
\eqref{eq:noisy-kernel}, $K_{ij}=Q_iK_{i-1,j}+(1-Q_i)w_{ij}$. The cross
term is nonnegative. At most $W$ weights $w_{ij}$ are positive and their
sum is one, so $\sum_j w_{ij}^2\ge1/W$. With
$C_{-1}:=0$,
\begin{equation}\label{eq:limit-recursion}
 C_i\ge Q_i^2C_{i-1}+\frac{(1-Q_i)^2}{W}
 \ge Q_i^2C_{i-1}+\frac{1-Q_i^2}{W\xi_1}.
\end{equation}
The second inequality is an equality for $Q_i=1$. For $Q_i\le q$ it states
that $(1+Q_i)/(1-Q_i)\le(1+q)/(1-q)=\xi_1$. Induction gives
$C_i\ge(1-F_i^2)/(W\xi_1)$. If $F_i$ has a positive limit, the risk is
infinite, as shown after \eqref{eq:noisy-age-lower}. Otherwise
$\liminf_iC_i\ge1/(W\xi_1)$, which is the lower bound in
\eqref{eq:limit-fix}.

For the upper bound, first suppose $\xi_m>r_\star$. Retain the newest batch only
and execute all calls. By \eqref{eq:noisy-window-risk} with $h=1$ the risk is
$\mathsf a\mathsf L_m^2+\mathsf s/\xi_m\le\mathsf a\mathsf L_m^2+Z_{\rm iso}$,
because $\xi_m\ge\max\{1,r_\star\}$. Now let $\xi_m\le r_\star$. Then
$r_\star\ge1$ and $Z_{\rm iso}=\mathsf s/r_\star=\mathsf a r_\star^2$. Let
$j\le m$ be the smallest index with $\xi_j\le r_\star$, and put
$b:=\min\{W,\lfloor r_\star/\xi_j\rfloor\}\ge1$. Divide the stream into
consecutive blocks of $b$ batches. At the end of each block, give its
batches equal weight and make $j$ calls. Make no calls between updates.

Let $i_k=kb-1$ be the last stage of block $k\ge1$ and put $p=q^j$.
At the next update the previous iterate has aged by $b$ stages and
the new block has mean age $(b-1)/2$. The blocks are disjoint, so
\[
 \mathsf A_{i_{k+1}}=p(\mathsf A_{i_k}+b)+(1-p)\frac{b-1}{2},
 \qquad C_{i_{k+1}}=p^2 C_{i_k}+\frac{(1-p)^2}{b}.
\]
Thus $\mathsf A_{i_k}\to b\mathsf L_j+(b-1)/2$ and
$C_{i_k}\to1/(b\xi_j)$. Between updates $C_i$ stays constant, while the
mean age increases by one per stage. Hence
$\limsup_i\mathsf A_i=b\mathsf L_j+3(b-1)/2$.
Since $F_{i_k}=p^k\to0$, Proposition~\ref{prop:noisy-clock} bounds the
limit superior of the squared bias on every path by
\[
 \mathsf a\bigl[b\mathsf L_j+3(b-1)/2\bigr]^2
 \le\mathsf a(3b\xi_j/2)^2\le\tfrac94\mathsf a r_\star^2
 =\tfrac94Z_{\rm iso}.
\]
The variance tends to $\mathsf s/(b\xi_j)$. If
$j=1$, then $b\xi_1\ge\min\{W\xi_1,r_\star/2\}$, because
$\lfloor x\rfloor\ge x/2$ for $x\ge1$. If $j>1$, then $\xi_{j-1}>r_\star$,
and the identity $\xi_{2l}=(\xi_l+1/\xi_l)/2$ gives
$\xi_j\ge\xi_{2(j-1)}\ge\xi_{j-1}/2>r_\star/2$. In both cases
$\mathsf s/(b\xi_j)\le\max\{\mathsf s/(W\xi_1),2Z_{\rm iso}\}$, and the risk
is at most $\frac{17}4Z_{\rm iso}+\mathsf s/(W\xi_1)$.

\emph{Tunable step size.} Retain the newest batch only and execute
all $m$ calls with one step size $0<\gamma\le\gamma_\star$. The delay is $\ell=Q/(1-Q)$ with $Q=(1-a\gamma)^m$. Since
$\mathsf V_1(Q)=(1-Q)/(1+Q)=1/(1+2\ell)$, \eqref{eq:noisy-window-risk} with
$\gamma$ in place of $\gamma_\star$ gives the risk
$\mathsf a\ell^2+\mathsf s/(1+2\ell)$. As $\gamma$ decreases from
$\gamma_\star$ to zero, $\ell$ increases continuously from $\mathsf L_m$ to
infinity. Choose $\gamma$ with $\ell=\max\{\mathsf L_m,(r_\star-1)/2\}$. Then
$1+2\ell\ge\max\{1,r_\star\}$, so
$\mathsf s/(1+2\ell)\le\min\{\mathsf s,\mathsf s/r_\star\}=Z_{\rm iso}$. If
$\ell=\mathsf L_m$, the first term is $\mathsf a\mathsf L_m^2$. Otherwise
$r_\star>1$ and
$\mathsf a\ell^2\le\mathsf a r_\star^2/4=Z_{\rm iso}/4$. This proves
\eqref{eq:limit-cap}.
\end{proof}

With a tunable step size, $W=1$ suffices. In fact, at $h=1$ the risk
in \eqref{eq:noisy-window-risk} equals $\bar{\mathcal E}(1+2\ell)$
for every delay $\ell$, using the extension of $\bar{\mathcal E}$
to real arguments.
In Figure~\ref{fig:noisy-v175}, three calls at $\gamma_\star=0.1$ on the
current batch give $\ell\simeq2.69$ and risk $0.2291$. The best integer
window under exact minimization gives $\bar{\mathcal E}(6)=0.2292$.
With all $40$ calls, the risk is $0.9709$ on the current batch and
$0.3036$ on the prescribed window $h_{40}=10$.
The trade-off between tracking lag and noise is classical~\cite{ljung-tracking}.
Here, even at a fixed step size, the window needed to attain the
rate depends on whether the learner may skip calls.

\subsection{Boundaries, planning, and the exact scope of optimality}
When $v=0$, the displayed cube-root prescription is replaced by cumulative
retention. Its empirical center has variance $\mathsf s/(i+1)$; stable
geometric filtering of these centers has vanishing root mean-square error
by the triangle inequality and a split into old and recent indices.
The initialization term also vanishes. Thus the optimal limiting risk is
zero for every positive multiplier and $m\ge1$. When $\sigma=0$ and $v>0$,
the exact optimum is $\mathsf a\mathsf L_m^2$, attained with current-only
retention and full calls. This extends, rather than replaces, the more general
noiseless policy result in Proposition~\ref{prop:stream-cap}. A fixed multiplier
at least $1/a$, or a cap permitting it, admits a one-call exact solve; the
additional delay cost disappears. Zero available calls throughout, or a zero
multiplier, do not satisfy Theorem~\ref{thm:noisy-matching}.

Formula~\eqref{eq:noisy-window} uses supplied $(a,v,\tau,\mathsf s,\gamma_\star,m)$
and requires only scalar planning. It is optimal within universal factors,
not an exact minimizer over windows. Corollary~\ref{cor:noisy-misspecified}
bounds the cost of planning with wrong drift or noise levels. Exact
integer-window optimization is
also finite for $v>0$: any window no worse than $h=1$ must satisfy
\begin{equation}\label{eq:noisy-finite-search}
 h\overset{\eqref{eq:noisy-window-risk}}{\le}
 1+2\left(\sqrt{\frac{\mathsf a\mathsf L_m^2+
 \mathsf s(1-Q_\star)/(1+Q_\star)}{\mathsf a}}-\mathsf L_m\right).
\end{equation}
One can enumerate these integers using \eqref{eq:noisy-convolution-variance}.
This is extra scalar planning; it does not establish an optimal window
for a response-dependent policy or an anisotropic covariance sequence.
Nor is monotonicity of the exactly optimal window asserted.

There is a precise finite-stage planning alternative for irregular arrivals.
Holding the deterministic coefficient history $(F_{i-1},K_{i-1,j})$ fixed,
fix the executed count
and multipliers, hence $Q_i$. Over a nonempty set of stored batches
whose availability was also chosen without using responses,
\eqref{eq:noisy-kernel} makes $K_{ij}$ and $\mathsf T_i$ affine in the
simplex weights $w_{ij}$. Minimizing the right side of
\eqref{eq:noisy-exact-clock} is therefore a convex quadratic program and gives
an exact worst-stage-risk optimum with that coefficient history and $Q_i$
held fixed. This is not conditioning on the realized, noisy iterate $x_i$.
Use response-independent deterministic tie-breaking. The program uses no
responses, but stores the deterministic coefficient
history and incurs optimization work beyond brox calls. It is not a globally
optimal multistage plan, and unavailable discarded batches cannot be selected.
The simple equal-clock prescription avoids this extra optimization.

Finally, coefficients chosen from responses are random and correlated with
batch noises. Then \eqref{eq:noisy-risk-decomposition} cannot be used with
unconditional deterministic coefficient squares, and the simultaneous-ramp
argument need not identify the worst risk. We therefore make no matching
claim for such policies. The changing-covariance certificate in
Theorem~\ref{thm:stream-budget} also remains a sufficient bound; the present
isotropic theorem does not establish its optimality. Classical linear
filtering, bias--variance formulas, and cube-root scaling remain inherited
ideas~\cite{donoho-recovery,mazzetto-drift,distributional-drift}. The additional
statement is the two-sided risk characterization for this specified noisy
brox trajectory class, with a constructive joint retention/budget choice.

\subsection{Experiment and independent identities}\label{app:noisy-experiment}
Figure~\ref{fig:noisy-v175} uses $a=1$, $d=2$, $n=24$, $\sigma=\sqrt{12}$,
unit gaps, $v=0.1$, $\gamma_\star=0.1$, $x_0=\theta_0=0$, and
$\theta_i=(-0.1i,0)^\top$. Thus $\mathsf s=1$, $\mathsf a=0.01$, and
$r_\star=100^{1/3}$. A deterministic full-rank design with
$A_i^\top A_i=24I$ realizes the model. Simulating
$z_i\sim\mathcal N(\theta_i,I/2)$ is exactly equivalent for these policies
to generating the response vectors and forming their sufficient statistics.
No prehistory is provided. Every plotted uniform-window policy executes the
full displayed budget; ``best uniform'' means the best such window, not the
best policy allowed to stop early. Searching $1\le h\le80$ is globally
sufficient by \eqref{eq:noisy-finite-search} for every plotted $1\le m\le40$.

With seed 1752311, 10,000 independent streams through stage 400 test the
prescribed windows at $m=1,3,8,20$. Their windows are $1,4,8,10$ and exact
limiting risks are approximately $0.86263,0.28601,0.28963,0.31268$.
The sample means are $0.86008,0.28508,0.28843,0.31062$; all differ from their
exact finite-stage predictions by less than one Monte Carlo standard error.
The finite-stage coefficient recursion \eqref{eq:noisy-kernel} agrees with
the limiting risk to $2\times10^{-15}$ for these configurations. Error bars
use one terminal loss per independent stream. The same complete noise stream
is reused across budgets; no independence across policies is assumed.
Updates use the exact isotropic identity, not a gradient approximation.

An additional 300 independently sampled deterministic policies vary irregular
arrival gaps, initialization offsets, retention weights, and per-call
multipliers. Direct ball projection agrees with the composed updates to
$8\times10^{-15}$; the mass, age, and attaining-ramp identities agree to
$3\times10^{-14}$. A further 3,000 parameter settings over several orders
of magnitude check the two scalar inequalities underlying the matching
bounds and the equivalent variance formulas.

\paragraph{Additional numerical checks.}
A separate check reconstructs observation coefficients by probing actual
isotropic ball projections, rather than reusing the coefficient recursion.
Across 220 irregular-clock configurations, including 419 zero-budget stages
and 181 stages with an executed terminal-cap call, the coefficients agree to
$4\times10^{-16}$. Exact Gaussian risks agree with the finite-clock and
next-target identities to $2\times10^{-13}$; 32 startup configurations check
\eqref{eq:noisy-startup-risk-bound}, including $Q=0$ and $h=1$.
The response-selection counterexample is also checked independently: at
$\beta=0.2$, its exact risk is $0.06546\ldots$, whereas ignoring the selection
dependence would give $0.04$.

\section{Experiments outside the assumptions}\label{app:beyond}
This appendix specifies Figure~\ref{fig:beyond} and, in
Section~\ref{app:mnist}, a test of Corollary~\ref{cor:aniso-late-steps} on
rotating MNIST. None of these experiments is
covered by Theorems~\ref{thm:stream-minimax} and~\ref{thm:noisy-matching}.
As in the main model, outputs are last iterates, budgets are deterministic, and
windows and multipliers do not depend on responses. Error means excess prediction
error for the current coefficient or teacher on fresh inputs, averaged over the
second half of the run and over independent runs.

\paragraph{Panel (a).}
Here $d=20$ and each batch has $n=40$ rows drawn from $\mathcal N(0,H)$, where
the eigenvalues of $H$ are spaced geometrically from $0.1$ to $1$. The noise
variance is $2$, so $\mathsf s=1$, and the coefficient moves by $0.1$ per stage
along a fixed direction. There are $400$ stages and $40$ runs. The learner keeps
the last $h$ batches and makes $m$ exact ball calls with
$\gamma=1/\lambda_{\max}(G_i)$, which depends on the designs only. Each ball
problem is solved in the eigenbasis of $G_i$ by bisection on the multiplier of
the ball constraint. Standard errors are below $0.9\%$ of
every plotted value. For $h=1$ the error rises from $0.237$ to
$1.757$; for $h=8$ it stays between $0.169$ and
$0.201$; for $h=32$ it falls from $1.022$ to $0.793$.

\paragraph{Panels (b) and (c).}
Inputs are standard Gaussian in dimension $10$. The teacher is
$x\mapsto v^\top\tanh(W_tx)$ with eight hidden units and $W_t=W_0R_t$, where
$R_t$ rotates five orthogonal input planes at speeds proportional to
$\sqrt{0.4},\sqrt{0.7},1,\sqrt{1.3},\sqrt{1.6}$, with root-mean-square
speed $0.03$ radians per stage. Labels carry Gaussian noise of standard
deviation $0.5$. The learner is a two-layer $\tanh$ network with $64$ hidden
units, initialized with independent Gaussian weights of variance one over the
fan-in and zero biases. A batch has $32$ examples, there are $400$ stages, and all settings of
one seed see the same stream. Stochastic gradient steps have size $0.05$ in
panel~(b) and use minibatches of $32$ examples drawn uniformly from the $h$
retained batches. An inexact ball call
from a point $c$ uses the full retained loss $f$, the radius
$\gamma\norm{\nabla f(c)}$, and $K$ projected gradient steps of size
$\min\{\gamma,0.05\}$ started at $c$. For $\gamma=0.05$ we use $K=2$; one step
attains $99.8\%$ of the decrease obtained with $K=40$, in line with the
linearization after \eqref{eq:stream-brox}.

Panel~(b) uses 10 seeds. For inexact ball calls and $h=1$, the error
at $m=64$ exceeds the error at $m=4$ by $0.143\pm0.004$
(paired difference and its standard error); for $h=32$, the error at $m=1$
exceeds the error at $m=16$ by $0.053\pm0.006$.
For stochastic gradient steps the corresponding factors are 3.5
and 1.66. Standard errors of the plotted means are at most
$12.8\%$; they reflect different teachers,
whereas the comparisons above are paired. With $256$ hidden units (5 seeds,
stochastic gradient steps) the first factor is 3.2 and the second
only 1.11.

Panel~(c) uses stochastic gradient steps with step sizes $0.02$, $0.05$, $0.1$,
$m\in\{1,2,4,8,16,32,64\}$, ten windows from $1$ to $32$, and 10 seeds.
The best window is the minimizer of the parabola through the three grid points
around the smallest mean error, in $\log h$. The curve is
$\max\{1,2(r-Q/(1-Q))\}$ with $Q=e^{-cx}$, $r=4.90$ and $c=2.67$,
where $x$ is the product of step size and number of steps; in
\eqref{eq:noisy-window}, $Q$ is $(1-a\gamma_\star)^m$. Different step sizes with
equal products give best windows within a factor 1.32. The fit has
$R^2=0.97$ in $\log h$.
At the two largest products for step size $0.1$ the best window keeps growing
($11.1$ and $16.2$) instead of saturating.

\paragraph{Window and step size.}
At 16 stochastic gradient steps per batch, both $h=1$ and $h=8$ have their
lowest mean error at the smallest step size of panel~(c). We added $0.0025$,
$0.004$, $0.005$, $0.006$, $0.0075$, $0.01$, $0.0125$ and $0.015$ to the grid.
On the ten streams of panel~(c) the mean error is then lowest at $0.006$ for
$h=1$ and at $0.015$ for $h=8$. We ran both windows on 20 new streams
(seeds 100--119). The mean errors for $h=1$ and $h=8$ are $0.0960$ and
$0.0477$ at the step size $0.05$ of panel~(b), $0.0474$ and $0.0550$ at
$0.006$, and $0.0540$ and $0.0449$ at $0.015$. With each window at its
selected step size, $h=8$ has the lower error on 19 of the 20 streams (mean
paired difference $0.00245$, standard error $0.00046$), a reduction of
$5.2\%$.

\paragraph{Larger multipliers.}
The table reports one inexact ball call per batch with larger multipliers
(10 seeds; $K=2,13,49,193$). At $\gamma=0.8$ and $3.2$, $K$ steps attain $99.6\%$
and $97.5\%$ of the decrease obtained with $2K$ steps. From $\gamma=0.05$ to
$3.2$ the newest-batch error grows by the factor 9.7: a larger ball acts like
additional optimization.
\begin{center}\small
\begin{tabular}{@{}lcccc@{}}
\toprule
$h$ & $\gamma=0.05$ & $0.2$ & $0.8$ & $3.2$\\\midrule
1 & 0.045 & 0.053 & 0.152 & 0.441\\
8 & 0.057 & 0.036 & 0.043 & 0.237\\
32 & 0.131 & 0.083 & 0.082 & 0.153\\
\bottomrule
\end{tabular}
\end{center}

\paragraph{Drift speed.}
With $16$ stochastic gradient steps of size $0.05$, $600$ stages, fourteen
windows from $1$ to $128$, and root-mean-square speeds from $0.0075$ to $0.12$,
the best window is
$21.4, 14.2, 8.7, 5.6, 3.5$. Its exponent in the speed is
$-0.65$ (bootstrap $5$--$95\%$: $-0.69$ to
$-0.62$; 10 seeds), and $-0.69$ with $256$ hidden units
(5 seeds). The linear model gives $-2/3$. The best error grows with exponent
$0.27$ rather than $2/3$; we do not claim the linear rate
for the network. The scripts for these experiments are available as ancillary
files on arXiv.

\subsection{Rotating MNIST: a test of the ramp formula}\label{app:mnist}
Corollary~\ref{cor:aniso-late-steps} assumes one known covariance and, in
claim~1, a straight path. On real images neither holds exactly. This test
asks whether \eqref{eq:aniso-ramp} still predicts the risk when its
constants are measured on the population and none is fitted to the stream.

\paragraph{Stream and learner.}
At stage $t$ the learner receives $n$ training digits of
MNIST~\cite{mnist}, drawn uniformly with replacement and rotated by
$\omega t$ degrees. The features are a constant and $20$ whitened principal
components of digits at random angles; this map is fixed. The responses are
the ten one-hot label coordinates, so the coefficient is a $21\times10$
matrix and risks are summed over its columns. The learner keeps the last
$h$ batches and makes $m$ gradient steps \eqref{eq:stream-gd-step} with
$\gamma=1/\lambda_{\max}(G_i)$; ``exact'' means the output $s_i$. There are
$400$ stages, $h\le40$, and $m\in\{1,2,4,\ldots,128\}$ or exact.

\paragraph{Population constants and prediction.}
For an angle $\alpha$ let $H(\alpha)$ and $\theta(\alpha)$ be the feature
covariance and the least-squares coefficient over the whole training set
rotated by $\alpha$, and let $S_o(\alpha)$ be the second moment of the
features weighted by the squared residual of response $o$. The stream
samples this set, so these are its population quantities. The measured
error is $\norm{x_{t+1}-\theta(\omega t)}_{H(\omega t)}^2$, summed over
responses and averaged over stages $200,208,\ldots,392$ and $10$ seeds.
The prediction is \eqref{eq:aniso-ramp} for each response, with
$H=H(\omega t)$, $\Delta=\theta(\omega t)-\theta(\omega(t-1))$ and
$q_k=1-a_k/a_1$, averaged over the same stages. The residuals are not
homoscedastic, so $\nu^2$ in the variance of coordinate $k$ is replaced by
$(U^\top S_oU)_{kk}/(a_kn)$, where $U$ diagonalizes $H$; the proof of
claim~1 uses the noise only through these coordinate variances.

\paragraph{Protocol.}
Three configurations have $n=320$ and $\omega=0.3$, $0.15$ and $0.6$
degrees per stage. The predictions and the tolerances were fixed before the
seeds reported here were run, and the second and third configurations had
not been run at all. A cell $(h,m)$ is compared if $(h-1)\omega\le12$
degrees, the range in which the path is treated as straight. The best
window at a budget is the minimizer of the parabola through the three grid
points around the smallest risk. The sign-change window of a pair $m\to2m$
is the first window at which the risk with $2m$ steps stops exceeding the
risk with $m$ steps, by linear interpolation. Both are computed alike for
prediction and measurement. Intervals are bootstrap $95\%$ ranges over
seeds.
\begin{center}\small
\begin{tabular}{@{}lccc@{}}
\toprule
$\omega$ (degrees per stage) & $0.3$ & $0.15$ & $0.6$\\\midrule
Cells compared & 360 & 360 & 189\\
Measured over predicted risk & 0.93--1.10 & 0.97--1.10 & 0.92--1.09\\
Best window, $m=1$ & 6.84 (6.72) & 14.19 (14.26) & 3.69 (3.56)\\
Best window, exact & 13.10 (13.12) & 20.68 (20.84) & 8.54 (8.37)\\
Sign change, $1\to2$ & 5.47 (5.20) & 13.42 (12.85) & 2.68 (2.52)\\
Sign change, $16\to32$ & 15.08 (14.78) & 23.52 (23.29) & 9.98 (9.70)\\
Sign change, $64\to128$ & 19.94 (19.20) & 30.98 (29.00) & 13.62 (12.68)\\
$16\to32$ minus best exact window & 1.98 [1.35, 2.45] & 2.84 [0.98, 4.00] & 1.44 [1.04, 1.85]\\
\bottomrule
\end{tabular}
\end{center}

\paragraph{Results.}
The table gives measured values, with predictions in parentheses. Of the
$909$ cells, $908$ have a measured risk within $10\%$ of the prediction.
The best windows at the nine budgets differ from the predicted ones by at
most $0.78$, and the seven sign-change windows by at most $7.5\%$; the
measured sign-change window is the larger one in all $21$ cases. The two
largest deviations of the risk have identifiable sources. For $h=1$ and
exact solves it is $9$--$10\%$ above the prediction: the covariance of one
batch is estimated from $320$ examples, which for Gaussian features would
raise the variance by the factor $320/298$. For the longest windows and
$m=1$ it is $3$--$8\%$ below: the output then depends on the oldest
batches, and the path curves.

For late steps the sign change lies above the best window for exact solves.
In the isotropic model of Corollary~\ref{cor:noisy-window-threshold} this
cannot happen: a window $h\ge h_{\rm c}$ gains from every call, and
$h_{\rm c}$ is the best window for exact solves. Claim~1 predicts it from
the measured constants. The coordinates of low curvature converge last, and
in this stream their thresholds are the longer ones on average. With drift
and noise summed over responses, the thresholds of
Corollary~\ref{cor:noisy-window-threshold} at the middle angle of the first
configuration average $17.4$ for the seven lowest curvatures and $11.7$ for
the seven highest.

\paragraph{Outside the range.}
With $n=32$ and $\omega=1$ the formula fails, in two directions stated in
advance. For $h=1$ the exact solve has $4.0$ times the predicted risk,
because a covariance in dimension $21$ is poorly estimated from $32$
examples; for Gaussian features the factor would be $32/10$. For $h=40$ the
risk is $0.72$ of the prediction, because the path curves over $40$ degrees.
Only $46\%$ of the cells are then within $10\%$.

\paragraph{What the test shows.}
The test concerns one stream and claim~1. It does not address the worst
path of claims~2 and~3, lower bounds, or networks. The constants are
population quantities, which a learner does not have: the test shows that
coordinates of different curvature, each with its own lag, account for the
measured risk; it does not show that a window can be chosen from data.
The ancillary files also contain the scripts for this test. The MNIST data are
not included.

\section*{Supporting general and spectral benchmarks}
The following results preserve the broader convex tracking theory and the
sharper policy-specific quadratic certificates. Their assumptions are local to
each model; they are not lower bounds for arbitrary causal estimators.

\section{General convex tracking: model and accuracy criterion}\label{sec:adaptive-question}
Fix an integer $d\ge1$ and $x_0\in\R^d$. For $i=0,1,\ldots$, stage $i$ optimizes
$f_i:\R^d\to\R$ from $x_i$ during $[t_i,t_{i+1})$ and returns $x_{i+1}$.
The supplied arrival times increase to infinity. If $\kappa_i>0$ is the
available number of complete updates per unit of physical time, define
\begin{equation}\label{eq:time-budget}
\tau_i:=t_{i+1}-t_i>0,\qquad m_i:=\lfloor\kappa_i\tau_i\rfloor\ge1.
\end{equation}
Rates may vary. Each counted update includes a gradient evaluation and an
exact ball solve; internal work, sampling, and planning are excluded.
Arrival times are physical, but charging these costs is necessary to establish
total runtime feasibility.
Calls completing at $t_{i+1}$ use $f_i$; unfinished calls are discarded.

\begin{assumption}[Objectives and exact calls]\label{ass:adaptive}
Every $f_i$ is differentiable and convex with nonempty minimizer set
$S_i:=\argmin_{x\in\R^d}f_i(x)$. The multiplier $\gamma>0$ is fixed and $m_i\ge1$.
Each ball is minimized exactly, with any minimizer permitted; a zero-radius
ball returns its center. Minima on these compact balls exist by continuity.
No Lipschitz-gradient bound is assumed.
\end{assumption}

\paragraph{Why the gradient norm?}
Use $\norm{x}:=\sqrt{x^\top x}$ and $\langle x,z\rangle:=x^\top z$.
For differentiable $f$ and $g:=\nabla f(x)\ne0$, Cauchy--Schwarz gives
\begin{equation}\label{eq:adaptive-linear-direction}
\argmin_{\norm{z-x}\le r}
\{f(x)+\langle g,z-x\rangle\}
=\left\{x-r\frac{g}{\norm g}\right\}\qquad(r>0).
\end{equation}
With $r(x):=\gamma\norm{\nabla f(x)}$, the right side becomes
$\{x-\gamma\nabla f(x)\}$, the constant-stepsize gradient update
\cite[Section~F.2]{brox}. This algebra does not require smoothness, nor does
it justify that approximate update. With a radius chosen in another way,
\eqref{eq:adaptive-linear-direction} is a normalized step; adaptive radii for
such steps in general norms are studied in~\cite{demidovich2026distance}.
For Byzantine-robust Muon, Malinovsky et al.~\cite[Section~4.3]{malinovsky2026byzantine}
model inexact orthogonalization as an additive error in the step direction.
We analyze broximity (brox) calls
\cite{brox} on the original objective. Writing $y_{i,k}$ for the parameter
after $k$ calls on stage $i$, the algorithm is
\begin{equation}\label{eq:adaptive-brox}
\begin{aligned}
y_{i,0}&:=x_i,\qquad
r_{i,k}:=\gamma\norm{\nabla f_i(y_{i,k})},\\
y_{i,k+1}&\in\argmin_{\norm{y-y_{i,k}}\le r_{i,k}}f_i(y)
\quad(0\le k<m_i),\qquad x_{i+1}:=y_{i,m_i},
\end{aligned}
\end{equation}
where minimization is over $y\in\R^d$. A zero gradient is already optimal
by convexity. Calls use only the current objective and gradient, with no
nearest-minimizer selection oracle.

\paragraph{Drift and errors.}
Define $\dist(x,S):=\inf_{s\in S}\norm{x-s}$, $[u]_+:=\max\{u,0\}$,
and the initialization set $S_{-1}:=\{x_0\}$.
\begin{assumption}[Directed displacement]\label{ass:drift}
For every $i\ge-1$, $\delta_i:=\sup_{s\in S_i}\dist(s,S_{i+1})<\infty$.
\end{assumption}
Thus $\delta_{-1}=\dist(x_0,S_0)$. Supply finite allowances
$\bar\delta_i\ge\delta_i$ for $i\ge-1$. This displacement controls every
old minimizer; it is not the minimum distance between the two sets. Projection
onto the closed convex set $S_i$ and the triangle inequality give, for every
$x\in\R^d$ and $i\ge-1$,
\begin{equation}\label{eq:switch}
\dist(x,S_{i+1})\overset{\text{Assumption~\ref{ass:drift}}}{\le}
\dist(x,S_i)+\delta_i.
\end{equation}
Define the errors relative to the objective optimized in stage $i$ by
\begin{equation}\label{eq:errors}
D_i:=\dist(x_i,S_i),\quad E_i:=\dist(x_{i+1},S_i)\quad(i\ge0),
\qquad E_{-1}:=0,
\end{equation}
\begin{equation}\label{eq:adaptive-gaps}
\Delta_{i,k}:=f_i(y_{i,k})-\min f_i\quad(0\le k\le m_i),\qquad
\Delta_i:=\Delta_{i,m_i}.
\end{equation}
An error envelope is a scalar sequence bounding these errors. If a physical-time drift rate $v\ge0$ is supplied, its meaning is
$\delta_i\le v\tau_i$ for $i\ge0$. More computation changes $m_i$, not
the elapsed time $\tau_i$ or this drift bound. Initialization is separate.

\begin{designproblem}[Sustained accuracy]\label{prob:adaptive}
Given $\gamma>0$, $\zeta>0$, the arrival schedule and rates, displacement
allowances, and an explicitly specified objective class $\mathcal F$
satisfying Assumption~\ref{ass:adaptive}, find quantitative sufficient
conditions such that every sequence $f_i\in\mathcal F$ and initial point
with $\delta_i\le\bar\delta_i$ for all $i\ge-1$, and every exact selection, satisfies
\begin{equation}\label{eq:adaptive-accuracy}
\exists I\ge0\quad\forall i\ge I:\qquad
f_i(x_{i+1})-\min f_i\le\zeta.
\end{equation}
The integer $I$ may depend on the run. A deadline version requires the same
bound for every $i=K,\ldots,T$, with supplied integers $0\le K\le T$.
Appendices~\ref{sec:matrix-prediction}--\ref{sec:anisotropic-frontier} pose
separate expected-prediction comparisons and explicitly change the radius policy.
\end{designproblem}
Exact finite attainment need not occur. Scaling $f_i$ scales its gradient
and balls without moving $S_i$, so persistent-drift guarantees require
quantitative objective information; Appendix~\ref{app:adaptive-example}
gives the scalar quadratic example.

\section{How drift and computation determine accuracy}\label{sec:adaptive-foundation}
\subsection{The inherited one-call mechanism}
\begin{lemma}[An exact adaptive call pays for objective error]\label{lem:adaptive-energy}
Let $f:\R^d\to\R$ be differentiable and convex with nonempty minimizer set
$S$. Fix $\gamma>0$ and let $u$ be any exact ball minimizer from $x$ with
radius $\gamma\norm{\nabla f(x)}$. If $u\notin S$, then
\begin{equation}\label{eq:adaptive-prox}
x-u=\eta\nabla f(u),\qquad
\eta:=\frac{\gamma\norm{\nabla f(x)}}{\norm{\nabla f(u)}}\ge\gamma.
\end{equation}
In particular, $u$ minimizes $z\mapsto f(z)+\norm{z-x}^2/(2\eta)$.
For every permitted output, including an optimal one,
\begin{equation}\label{eq:adaptive-energy}
\dist(u,S)^2+2\gamma\{f(u)-\min f\}\le\dist(x,S)^2.
\end{equation}
No nearest-minimizer selection is required.
\end{lemma}
\begin{proof}
An optimal output makes both terms in \eqref{eq:adaptive-energy} zero.
Otherwise ball optimality gives $x-u=\eta\nabla f(u)$ with $\eta>0$
and $\norm{x-u}=r_x:=\gamma\norm{\nabla f(x)}>0$.
Cauchy--Schwarz and gradient monotonicity give
\begin{equation}\label{eq:main-gradient-monotonicity}
\norm{\nabla f(x)}r_x\ge\langle\nabla f(x),x-u\rangle
\ge\langle\nabla f(u),x-u\rangle\overset{\eqref{eq:adaptive-prox}}{=}\norm{\nabla f(u)}r_x.
\end{equation}
Hence $\eta\ge\gamma$, proving \eqref{eq:adaptive-prox}.
For $s$ nearest to $x$ in $S$, expansion and convexity yield
\begin{equation}\label{eq:main-energy-expansion}
\norm{x-s}^2\overset{\eqref{eq:adaptive-prox}}{\ge}
\norm{u-s}^2+2\eta\{f(u)-\min f\}+\norm{x-u}^2.
\end{equation}
Use $\eta\ge\gamma$ and $\dist(u,S)\le\norm{u-s}$ to conclude.
The nearest point is used only in the proof, not by the oracle.
\end{proof}
\begin{proposition}[Static accuracy and stage energy]\label{prop:adaptive-static}
Under Assumption~\ref{ass:adaptive}, for any stage of \eqref{eq:adaptive-brox},
\begin{equation}\label{eq:adaptive-stage-energy}
E_i^2+2\gamma\sum_{k=1}^{m_i}\Delta_{i,k}\overset{\eqref{eq:adaptive-energy}}{\le}D_i^2,
\qquad E_i^2+2\gamma m_i\Delta_i\overset{\eqref{eq:adaptive-energy}}{\le}D_i^2.
\end{equation}
The sharper static last-iterate estimate is
\begin{equation}\label{eq:adaptive-static-rate}
\Delta_i\le\frac{D_i^2}{4\gamma m_i}.
\end{equation}
The rate \eqref{eq:adaptive-static-rate} is inherited from
\cite[Theorem~6.1]{sharper-bpm}; it is not a new static BPM guarantee.
\end{proposition}
Summing \eqref{eq:adaptive-energy} and using decreasing objective values
proves the stage energy. Appendix~\ref{app:adaptive-proofs} also proves
the inherited static estimate.

\subsection{Explicit factors and irregular arrival times}
\begin{theorem}[Uniform contraction without smoothness]\label{thm:adaptive-contraction}
Under Assumptions~\ref{ass:adaptive} and~\ref{ass:drift}, with supplied
allowances $\delta_i\le\bar\delta_i$ for every $i\ge-1$, suppose one of
the following holds uniformly over stages, with a supplied $\mu>0$:
\begin{enumerate}
\item \emph{Quadratic growth:}
$f_i(x)-\min f_i\ge\mu\dist(x,S_i)^2/2$ for every $x$.
Then one call contracts distance to $S_i$ by a factor at most
$q:=(1+\gamma\mu)^{-1/2}<1$.
\item \emph{Strong convexity:}
$f_i(z)\ge f_i(x)+\langle\nabla f_i(x),z-x\rangle+
\mu\norm{z-x}^2/2$ for every $x,z$.
Then one call contracts distance by a factor at most
$q:=[1-\gamma\mu]_+<1$.
\end{enumerate}
In the second case, if $\gamma\mu\ge1$, one call attains a minimizer at
every stage from every starting point. Otherwise, and in the first case,
$0<q<1$. For this $q$ and integers $m\ge1$, define
\begin{equation}\label{eq:adaptive-linear-constants}
Q_i:=q^{m_i},\qquad
\mathsf C_m(q):=\min_{1\le\ell\le m}
\frac{q^{2(m-\ell)}}{4\gamma\ell}.
\end{equation}
Define the incoming and outgoing distance envelopes by
\begin{equation}\label{eq:adaptive-linear-envelope}
\widehat D_0:=\bar\delta_{-1},\qquad
\widehat E_i:=Q_i\widehat D_i,\qquad
\widehat D_{i+1}:=\widehat E_i+\bar\delta_i,
\end{equation}
Then $D_i\le\widehat D_i$, $E_i\le\widehat E_i$, and
$\Delta_i\le\mathsf C_{m_i}(q)\widehat D_i^2$ for all $i\ge0$ and every exact selection.
For $q=0$, all stage-end distances and gaps are zero; no logarithmic
formula is needed.
\end{theorem}
\begin{proof}
For one call $x\mapsto u$ on $f$, set $S:=\argmin f$,
$D:=\dist(x,S)$ and $E:=\dist(u,S)$. Quadratic growth and
\eqref{eq:adaptive-energy} give $(1+\gamma\mu)E^2\le D^2$.
Under strong convexity, consider a nonoptimal output and write
$g_x:=\nabla f(x)$, $g_u:=\nabla f(u)$ and $r_x:=\gamma\norm{g_x}$.
Strong monotonicity and Cauchy--Schwarz imply
\begin{equation}\label{eq:main-strong-gradient}
\norm{g_x}r_x\ge\langle g_x,x-u\rangle
\ge\langle g_u,x-u\rangle+\mu r_x^2
\overset{\eqref{eq:adaptive-prox}}{=}\norm{g_u}r_x+\mu r_x^2.
\end{equation}
Thus $\norm{g_u}\le(1-\gamma\mu)\norm{g_x}$. This is impossible
if $\gamma\mu\ge1$; otherwise \eqref{eq:adaptive-prox} gives
$\eta\ge\gamma/(1-\gamma\mu)$. For the unique minimizer $s$, another
use of strong monotonicity gives
\begin{equation}\label{eq:main-strong-distance}
DE\ge\langle x-s,u-s\rangle
\overset{\eqref{eq:adaptive-prox}}{=}E^2+\eta\langle g_u,u-s\rangle
\ge(1+\eta\mu)E^2.
\end{equation}
Divide by $E>0$ to obtain $E\le(1-\gamma\mu)D$; optimal outputs
are immediate. Iterate, apply \eqref{eq:switch}, and reserve the last
$\ell$ calls for \eqref{eq:adaptive-static-rate}.
\end{proof}
In this proof, \eqref{eq:main-strong-distance} is the usual contraction
$E\le D/(1+\eta\mu)$ of a proximal step with parameter $\eta$ under strong
convexity (see, e.g.,~\cite{richtarik2024unified}); the radius rule contributes
$\eta\ge\gamma/(1-\gamma\mu)$.
Strong convexity is only a lower-curvature condition; for example,
$f(x):=\mu\norm{x}^2/2+c\norm{x}^4$ with $c>0$ has no globally
Lipschitz gradient. One-call attainment for $\gamma\mu\ge1$ concerns
an exact, potentially expensive solve, not a GD stepsize recommendation.

For arbitrary arrival times, use the actual $m_i=\lfloor\kappa_i\tau_i\rfloor$
in \eqref{eq:adaptive-linear-envelope}. If $\delta_i\le v\tau_i$,
setting $\bar\delta_i=v\tau_i$ separates physical drift from computation.
The explicit scalar floors and finite-total-movement consequences are in
Appendices~\ref{app:scalar-clock} and~\ref{sec:adaptive-finite}.

\section{Sharp prediction with changing covariance}\label{sec:matrix-prediction}
Scalar distance bounds discard directions that matter for prediction. We now
retain the full covariance geometry, allowing successive covariance matrices
to have different eigenvectors. The resulting guarantee is exact for a specified
class of radius policies, rather than a bound for all learning algorithms.

\paragraph{Observations, retention, and the comparison class.}
Fix a finite horizon $T\ge0$, dimension $d\ge1$, deterministic positive-definite
feature covariances $H_0,\ldots,H_T$, and coefficients $\theta_j\in\R^d$.
Write $I$ for the identity, $H^{1/2}$ for the symmetric positive square root,
and $\operatorname{tr}$ for the matrix trace. Batch $j$ has a deterministic feature matrix $A_j\in\R^{n\times d}$ with
$A_j^\top A_j=nH_j$, and responses $y_j:=A_j\theta_j+\epsilon_j$, where
$\epsilon_j\sim\mathcal N(0,\sigma^2I_n)$ independently across batches.
Here $n\ge d$, $\sigma\ge0$, and $x_0$ is deterministic. A fresh test feature $A\in\R^d$
has mean zero and covariance $H_i$, with response $Y=A^\top\theta_i+\epsilon$
and independent mean-zero noise of finite variance. Its squared-loss risk
$R_i(x):=\mathbb E(Y-A^\top x)^2/2$ satisfies
$2\{R_i(x)-R_i(\theta_i)\}=\norm{x-\theta_i}_{H_i}^2$, where
$\norm z_H:=\sqrt{z^\top Hz}$.

Choose deterministic retention weights $w_{ij}\ge0$ with
$\sum_{j=0}^i w_{ij}=1$; set $w_{ij}=0$ for $j>i$. These weights are
fixed independently of the unknown coefficient path and all response noises.
The full deterministic covariance sequence, schedule, and noise level may be
supplied before planning. Thus this benchmark permits future-design information,
unlike the past-only retention rule in the main paper. The formulas also apply
when the deterministic choices use only information available by that stage. Define
\begin{equation}\label{eq:matrix-data}
\begin{aligned}
z_j&:=(nH_j)^{-1}A_j^\top y_j,\quad \eta_j:=z_j-\theta_j,
&\Sigma_j&:=\operatorname{Cov}(\eta_j)=\frac{\sigma^2}{n}H_j^{-1},\\
f_i(x)&:=\frac1{2n}\sum_{j=0}^i w_{ij}\norm{A_jx-y_j}^2,
&G_i&:=\sum_{j=0}^i w_{ij}H_j,\\
\mathsf C_{ij}&:=w_{ij}G_i^{-1}H_j,
&s_i&:=\sum_{j=0}^i\mathsf C_{ij}z_j.
\end{aligned}
\end{equation}
The noises $\eta_j$ are independent; retained centers $s_i$ need not be.
Completing the square gives $f_i(x)-f_i(s_i)=\norm{x-s_i}_{G_i}^2/2$.
The matrices $G_i$ describe retained objectives, whereas $H_i$ measures current
prediction. Neither pairwise commutation nor a common eigenbasis is assumed.

\paragraph{Two distinct radius policies.}
For a quadratic with center $s$ and Hessian $G\succ0$, let $y^+$ be the
ball output from $y$, and put $e:=y-s$, $e^+:=y^+-s$. Every nonterminal
call has a unique effective parameter $\lambda>0$:
\begin{equation}\label{eq:matrix-resolvent}
e^+=(I+\lambda G)^{-1}e,\qquad
\norm{e-e^+}=\gamma\norm{Ge}.
\end{equation}
A ball containing $s$ returns $s$. This is the inherited brox--prox
relation~\cite{brox,sharper-bpm}. For fixed $\gamma$, $\lambda$ generally
depends on the observations. An alternative \emph{planned-parameter policy}
fixes the executed budgets $m_i$ and parameters $\lambda_{i,k}>0$ independently
of coefficients and noise. Keep this design fixed in the worst-case comparison.
Its multipliers may depend on observations: at each nonzero residual choose
\begin{equation}\label{eq:matrix-planned-radius}
\gamma_{i,k}:=
\frac{\norm{[I-(I+\lambda_{i,k}G_i)^{-1}](y_{i,k}-s_i)}}
{\norm{G_i(y_{i,k}-s_i)}}.
\end{equation}
At zero residual the output stays at $s_i$. This policy relaxes the fixed
multiplier in Assumption~\ref{ass:adaptive}. It also accesses the explicit
$G_i$: with $g:=\nabla f_i(y)$ and a supplied $\lambda>0$, let
\begin{equation}\label{eq:matrix-planned-gradient}
z:=(I+\lambda G_i)^{-1}g,\qquad
\gamma\overset{\eqref{eq:matrix-planned-radius}}{=}\lambda\frac{\norm z}{\norm g},
\qquad y^+\overset{\eqref{eq:matrix-resolvent}}{=}y-\lambda z\quad(g\ne0).
\end{equation}
The radius calculation already computes the next iterate, so an additional
ball call is unnecessary in an implementation. We count the represented
trajectory's calls, excluding this linear solve and parameter selection.
This is a realization of classical iterated Tikhonov regularization
\cite{marteau,tikhonov-2024}, not an implementation speedup.

\paragraph{Matrices that retain the actual history.}
Use $m_i=\lfloor\kappa_i\tau_i\rfloor\ge1$ and put
\begin{equation}\label{eq:matrix-kernels}
\begin{aligned}
\mathsf Q_i&:=\prod_{k=0}^{m_i-1}(I+\lambda_{i,k}G_i)^{-1},
&\mathsf F_{-1}&:=I,\quad \mathsf K_{-1,j}:=0,\\
\mathsf F_i&:=\mathsf Q_i\mathsf F_{i-1},
&\mathsf K_{ij}&:=\mathsf Q_i\mathsf K_{i-1,j}
 +(I-\mathsf Q_i)\mathsf C_{ij}\quad(0\le j\le T),\\
\mathsf A_{ip}&:=\mathsf F_i+\sum_{j=0}^{p}\mathsf K_{ij}
&& (0\le p<i).
\end{aligned}
\end{equation}
Here $\mathsf C_{ij}=0$ for $j>i$. Products within a stage commute; products
across stages retain the displayed order. These matrices are deterministic.
For $b_{\rm init},v\ge0$, let $\Theta$ be all deterministic coefficient paths
with $\norm{x_0-\theta_0}\le b_{\rm init}$ and
$\norm{\theta_{p+1}-\theta_p}\le v\tau_p$ for $0\le p<T$.
The constant $v$ is drift per unit of physical time, not per call.

\begin{theorem}[Exact prediction and an attained drift bound]\label{thm:matrix-risk}
Fix the deterministic design $(w_{ij},m_i,\lambda_{i,k})$ as above,
independently of every $\theta\in\Theta$ and of the response noises. Define
\begin{equation}\label{eq:matrix-bias-variance}
\begin{aligned}
\mu_i&:=\mathsf F_i(x_0-\theta_0)
 -\sum_{p=0}^{i-1}\mathsf A_{ip}(\theta_{p+1}-\theta_p),\\
\mathcal N_i&:=\sum_{j=0}^i
\operatorname{tr}(H_i\mathsf K_{ij}\Sigma_j\mathsf K_{ij}^{\top}),\\
\mathcal B_i&:=\max_{\norm u=1}\left\{
 b_{\rm init}\norm{\mathsf F_i^\top H_i^{1/2}u}
 +v\sum_{p=0}^{i-1}\tau_p\norm{\mathsf A_{ip}^\top H_i^{1/2}u}
\right\}.
\end{aligned}
\end{equation}
For every stage $0\le i\le T$, with expectation over training responses,
\begin{equation}\label{eq:matrix-exact-risk}
\begin{aligned}
\mathbb E\norm{x_{i+1}-\theta_i}_{H_i}^2
&=\norm{\mu_i}_{H_i}^2+\mathcal N_i,\\
\sup_{\theta\in\Theta}\mathbb E\norm{x_{i+1}-\theta_i}_{H_i}^2
&=\mathcal B_i^2+\mathcal N_i.
\end{aligned}
\end{equation}
For each fixed design and stage $i$, a deterministic path attains the
supremum. This path can depend on that design and stage; it need not work
for another design or attain every stage simultaneously.
For $\varepsilon\ge0$ and integers $0\le K\le T$,
$\mathcal B_i^2+\mathcal N_i\le\varepsilon^2$ for all $i=K,\ldots,T$
is equivalent to $\mathbb E_\theta\norm{x_{i+1}-\theta_i}_{H_i}^2
\le\varepsilon^2$ for every $\theta\in\Theta$ and every $i=K,\ldots,T$
under this fixed policy. It is not a simultaneous
high-probability guarantee.
\end{theorem}
\begin{proof}
Iterating the exact quadratic updates gives
\begin{equation}\label{eq:matrix-linear-output}
x_{i+1}\overset{\eqref{eq:matrix-resolvent},\eqref{eq:matrix-kernels}}{=}
\mathsf F_i x_0+\sum_{j=0}^i\mathsf K_{ij}z_j,
\qquad \mathsf F_i+\sum_{j=0}^i\mathsf K_{ij}\overset{\eqref{eq:matrix-kernels}}{=}I.
\end{equation}
Substitute $\theta_j=\theta_0+\sum_{p<j}(\theta_{p+1}-\theta_p)$.
The deterministic error is $\mu_i$; independent batch noises give
$\mathcal N_i$, including every reuse of a batch inside $\mathsf K_{ij}$.
Finally $\norm{H_i^{1/2}\mu_i}=\max_{\norm u=1}u^\top H_i^{1/2}\mu_i$.
Maximizing independently over the initial-error ball and each increment ball
gives $\mathcal B_i$. Compactness gives a maximizing $u$ and a path: align
the initial error with $\mathsf F_i^\top H_i^{1/2}u$ and each increment
oppositely to $\mathsf A_{ip}^\top H_i^{1/2}u$, at their allowed lengths.
Zero directions may be assigned zero vectors. This also proves the lower bound.
\end{proof}

This certificate can compare supplied retention windows, call allocations,
and planned parameters using their exact worst-case expected error. Optimizing
that design, including the sphere maximum, is additional work, not a counted
BPM call. Covariance changes enter the full matrices; replacing them by only
extreme eigenvalues loses sharpness. For fixed $\gamma$, the output
identity holds pathwise using realized matrices (set $\mathsf Q_i=0$ after
a terminal solve). Their dependence on noise prevents reusing the expectation formula.

\section{Prediction limits that survive retuning}\label{sec:anisotropic-frontier}
In the isotropic model $G=hI$, $m$ calls with multiplier $\gamma$ are exactly
one call with $\gamma_{\rm eff}:=[1-(1-\gamma h)^m]/h$ when $0<\gamma h<1$.
Anisotropy changes the answer
because one scalar radius cannot independently tune different eigendirections.

\paragraph{A two-direction prediction problem.}
Consider one stage with supplied incoming point $c\in\R^2$ and orthogonal
matrix $U$. Let $0<a<b$, $N,B>0$, and let $\epsilon,\zeta$ be independent
uniform signs in $\{-1,1\}$. Set
\begin{equation}\label{eq:spectral-model}
\begin{aligned}
G&:=H:=U\operatorname{diag}(a,b)U^\top,
&s&:=c+U(N\epsilon,B\zeta)^\top,\\
\theta&:=c+U(0,B\zeta)^\top,
&f(x)&:=\tfrac12\norm{x-s}_G^2.
\end{aligned}
\end{equation}
Thus the empirical center has mean-zero noise only in the first direction,
and the second direction contains signal. This is a separate collection
model from Section~\ref{sec:matrix-prediction}: use two observations with
feature matrix $A:=\sqrt2\operatorname{diag}(\sqrt a,\sqrt b)U^\top$ and
responses $y:=A\theta+(\sqrt{2a}N\epsilon,0)^\top$. Then $A^\top A=2G$
and $f(x)=\norm{Ax-y}^2/4$: only the first response is noisy.
Fresh test features $\varphi\in\R^2$
have covariance $H$, mean zero, and conditional mean response $\varphi^\top\theta$
with finite-variance response noise, so prediction error
is $\norm{x-\theta}_H^2$. All model parameters except the signs are supplied.
The comparison permits only sequential exact BPM outputs from $c$: each ball
is centered at the previous output, on this fixed objective and Euclidean metric.
A policy may use the observations, past outputs, and randomness to select
positive multipliers and a stopping count at most $m$; zero calls return $c$.
The final output must be the last iterate, without postprocessing. These are
trajectory restrictions, not an oracle-query complexity model. Projecting
$s$ onto $c+\operatorname{span}(U(0,1)^\top)$ recovers $\theta$ exactly
outside this class.

Write $\rho:=b/a>1$, $\mathsf n:=aN^2$, and $\mathsf b:=bB^2$.
For $m\ge1$ and $0<q\le1$, define
\begin{equation}\label{eq:spectral-frontier}
\begin{aligned}
\phi_m(q)&:=[1+\rho(q^{-1/m}-1)]^{-m},\qquad \phi_m(0):=0,\\
\mathcal L_m&:=\min_{0\le q\le1}
\{\mathsf n(1-q)^2+\mathsf b\phi_m(q)^2\}.
\end{aligned}
\end{equation}
\begin{theorem}[Sharp prediction frontier under scalar retuning]\label{thm:spectral-frontier}
For every realization of the signs in \eqref{eq:spectral-model}, any policy
using at most $m$ exact calls has prediction error at least $\mathcal L_m$,
even if each multiplier uses the observed signs. Equality is attained by
$m$ calls with one common effective proximal parameter
$\lambda:=(q_*^{-1/m}-1)/a$, where $q_*$ minimizes
\eqref{eq:spectral-frontier}, and multipliers chosen by
\eqref{eq:matrix-planned-radius}. The attaining multipliers depend only on supplied $a,b,N,B,m$, not on
the signs. Thus the optimal expected error in this class is $\mathcal L_m$.
For $\rho>1$ and $\mathsf n,\mathsf b>0$, the minimizer $q_*$ is unique
and $\mathcal L_{m+1}<\mathcal L_m$.
\end{theorem}
\begin{proof}
A nonterminal run has residual factors
$q:=\prod_k(1+a\lambda_k)^{-1}$ and
$q_b:=\prod_k(1+b\lambda_k)^{-1}$. Its prediction error is
$\mathsf n(1-q)^2+\mathsf b q_b^2$. Pad fewer than $m$ calls with zero
parameters. Put $t_k:=\log(1+a\lambda_k)$ and
$g(t):=\log(1+\rho(e^t-1))$. Since
$g''(t)=\rho(1-\rho)e^t/[1+\rho(e^t-1)]^2<0$, Jensen gives
\begin{equation}\label{eq:spectral-jensen}
-\log q_b=\sum_k g(t_k)\le m g\!\left(\frac{-\log q}{m}\right),
\qquad q_b\overset{\text{Jensen},\eqref{eq:spectral-frontier}}{\ge}\phi_m(q).
\end{equation}
Equal $t_k$ attain equality. Differentiation gives $\phi_m'>0$ and
$\phi_m''>0$, so the risk in \eqref{eq:spectral-frontier} is strictly convex.
A terminal call has error $\mathsf n$, and
zero calls have error $\mathsf b$; neither improves the minimum. The minimizer
is interior because the objective decreases from $q=0$ and increases toward
$q=1$. Strict concavity with $g(0)=0$ gives
$\phi_{m+1}(q)<\phi_m(q)$ for $0<q<1$, proving strict improvement.
\end{proof}

The matching upper bound permits different multipliers across calls; equal
proximal parameters need not mean equal $\gamma$. Nevertheless, the advantage
can survive a single constant multiplier for the entire stage.
\begin{proposition}[A fixed-multiplier separation and its limiting boundary]\label{prop:fixed-gamma-separation}
In \eqref{eq:spectral-model}, take $a=1$, $b=4$, $N=1$, and $B=1/2$.
Every one-call choice of $\gamma>0$ has error at least $2/9$, attained by
an appropriate radius. Two calls with the same $\gamma=1/8$ have error
less than $1/5$ for every sign pair. More generally, for any parameters in
\eqref{eq:spectral-model}, let $\mathcal C_m$ be the infimum expected error
over policies choosing one multiplier for the comparison stage and using
it unchanged for at most $m$ calls. It may be chosen from the observations
and retuned for each budget $m$. Then $\mathcal C_1=\mathcal L_1$ and
$\mathcal C_m>\mathcal L_m$ for every $m\ge2$, with
\begin{equation}\label{eq:spectral-limit}
\begin{aligned}
\mathcal C_m&\ge\mathcal L_m\ge\mathcal L_\infty
:=\min_{0\le q\le1}\{\mathsf n(1-q)^2+\mathsf b q^{2\rho}\}>0,\\
\lim_{m\to\infty}\mathcal C_m&=\mathcal L_\infty.
\end{aligned}
\end{equation}
\end{proposition}
\begin{proof}
A nonterminal one-call output has error
$[\lambda/(1+\lambda)]^2+[1/(1+4\lambda)]^2$.
The sum of the unsquared terms minus $2/3$ equals
$(2\lambda-1)^2/[3(1+\lambda)(1+4\lambda)]\ge0$.
Cauchy--Schwarz gives $2/9$, attained at $\lambda=1/2$.
Terminal and zero-call outputs have error $1$.
For two calls at $\gamma=1/8$, the increasing secular equation
\eqref{eq:matrix-resolvent} encloses the parameters by
$1/5<\lambda_0<41/200$ and $9/50<\lambda_1<19/100$. Hence the error is at most
\begin{equation}\label{eq:two-call-rational}
\left[1-\frac1{(1+41/200)(1+19/100)}\right]^2
+\frac1{(1+4/5)^2(1+36/50)^2}<\frac15.
\end{equation}
Appendix~\ref{app:anisotropic} supplies the rational sign checks.
For general parameters, equality in the frontier requires $m$ equal positive
proximal parameters; fewer calls have a larger frontier. Writing $e_k:=y_{i,k}-s$, the corresponding multipliers
$\gamma_k=\lambda\norm{Ge_{k+1}}/\norm{Ge_k}$
increase strictly because the high-curvature component decays faster.
The optimum over constant multipliers is attained by continuity on
$[0,\Gamma]$, where $\Gamma:=\sqrt{N^2+B^2}/\sqrt{a^2N^2+b^2B^2}$
solves the first call. Hence its gap
is strict for $m\ge2$; Appendix~\ref{app:strict-tuning} proves these details.
For the limit, $g(t)\le\rho t$ gives $q_b\ge q^\rho$ for every run.
Fix $t>0$ and use $\gamma:=t/(am)$ for $m>\rho t$.
The secular equation bounds each effective parameter between
$\gamma/(1-a\gamma)$ and $\gamma/(1-b\gamma)$.
Thus the residual factors tend uniformly over signs to $e^{-t}$ and
$e^{-\rho t}$; the multiplier is retuned with $m$, not held fixed in this limit. Let $q_\infty\in(0,1)$ minimize the expression in
\eqref{eq:spectral-limit}, and choose $t:=-\log q_\infty$. This proves the limit.
\end{proof}

The separation is already a static, one-stage effect. A preceding solved
stage can embed it after a noncommuting covariance switch, but that switch
does not cause the advantage (Appendix~\ref{app:anisotropic}). This is not a
lower bound for Gaussian drifting-data streams or for all causal learners.
Theorem~\ref{thm:matrix-risk} separately evaluates planned policies on general
covariance histories. The exact finite-$m$ constant-multiplier optimum remains
open. Proposition~\ref{prop:spectral-rate} adds call-count bounds in $\rho$
to the strict gap and matching limiting floor.

\paragraph{Rates in the condition number.}
Theorem~\ref{thm:spectral-frontier} and
Proposition~\ref{prop:fixed-gamma-separation} order the tuning classes but do
not show how much a call is worth. The next bounds do, in terms of $\rho$. Put
\begin{equation}\label{eq:spectral-call-counts}
 m_\rho:=\lceil\log_2\rho\rceil,\qquad
 \widetilde m_\rho:=\lceil\log\rho/\log(3/2)\rceil.
\end{equation}
\begin{proposition}[One call, logarithmically many calls, and the floor]\label{prop:spectral-rate}
In \eqref{eq:spectral-model}, for every $\rho>1$ and $\mathsf n,\mathsf b>0$,
\begin{align}
 \frac{2\min\{\mathsf n,\mathsf b\}}{(1+\sqrt\rho)^2}
 &\le\mathcal L_1\le\frac{\mathsf n+\mathsf b}{(1+\sqrt\rho)^2},
 \label{eq:spectral-one-call}\\
 \mathcal L_m&\le\frac{\mathsf n m_\rho^2+\mathsf b}{\rho^2}
 \quad(m\ge m_\rho),\qquad
 \mathcal C_m\le\frac{\mathsf n\widetilde m_\rho^2+\mathsf b}{\rho^2}
 \quad(m\ge\widetilde m_\rho),
 \label{eq:spectral-log-calls}\\
 \mathcal L_\infty&\ge\min\left\{\frac{\mathsf b}{\rho},
 \frac{\mathsf n(\log\rho)^2}{16\rho^2}\right\}.
 \label{eq:spectral-floor-rate}
\end{align}
The bound on $\mathcal C_m$ holds for the constant multiplier
$\gamma=1/(2b)$, stopped after $\widetilde m_\rho$ calls.
If $\mathsf n=\mathsf b$, then
$\mathcal L_1=2\mathsf n/(1+\sqrt\rho)^2\ge\mathsf n/(2\rho)$, and the
minimum in \eqref{eq:spectral-floor-rate} is its second term.
\end{proposition}
\begin{proof}
By \eqref{eq:spectral-frontier}, $\mathcal L_1$ minimizes
$\mathsf n(1-q)^2+\mathsf b\phi_1(q)^2$. Put $r:=\sqrt\rho$ and
$q=1/(1+t)$ with $0\le t<\infty$. Then $1-q=t/(1+t)$,
$\phi_1(q)=1/(1+\rho t)$, and
\begin{equation}\label{eq:spectral-one-call-identity}
 \frac t{1+t}+\frac1{1+\rho t}-\frac2{1+r}
 =\frac{(r-1)(rt-1)^2}{(r+1)(1+t)(1+\rho t)}\ge0.
\end{equation}
Since $x^2+y^2\ge(x+y)^2/2$, every such $q$ has error at least
$2\min\{\mathsf n,\mathsf b\}/(1+r)^2$; so does $q=0$, whose error is
$\mathsf n$. At $t=1/r$ both terms equal $1/(1+r)$. This proves
\eqref{eq:spectral-one-call}.

For the first bound in \eqref{eq:spectral-log-calls}, evaluate
\eqref{eq:spectral-frontier} with $m=m_\rho$ at
$q:=(1+1/\rho)^{-m_\rho}$, the residual of the common parameter
$\lambda=1/b$. Then $\phi_{m_\rho}(q)=2^{-m_\rho}\le1/\rho$, and Bernoulli's
inequality gives $1-q\le m_\rho/\rho$. The frontier $\mathcal L_m$
decreases with $m$.

Now use the constant multiplier $\gamma=1/(2b)$. Its radius is at most
$\norm e/2$, so no call is terminal. By \eqref{eq:matrix-resolvent},
$\gamma=\lambda\norm{G(I+\lambda G)^{-1}e}/\norm{Ge}$ lies between
$\lambda/(1+b\lambda)$ and $\lambda/(1+a\lambda)$. Hence
$1/(2b-a)\le\lambda_k\le1/b$ at every call and for every sign pair.
In the notation of the proof of Theorem~\ref{thm:spectral-frontier},
$\widetilde m_\rho$ calls give
$q_b\le(2/3)^{\widetilde m_\rho}\le1/\rho$ and
$1-q\le\sum_ka\lambda_k\le\widetilde m_\rho/\rho$, so the error
$\mathsf n(1-q)^2+\mathsf bq_b^2$ obeys the second bound. A policy with
budget $m\ge\widetilde m_\rho$ may stop after $\widetilde m_\rho$ calls.

Finally, write $q=e^{-u}$ in \eqref{eq:spectral-limit} and put
$u_0:=\log\rho/(2\rho)<1$. If $u<u_0$, then $q^{2\rho}>1/\rho$. Otherwise,
including at $q=0$, $1-q\ge1-e^{-u_0}\ge u_0/2$. This proves
\eqref{eq:spectral-floor-rate}. The statements for $\mathsf n=\mathsf b$
use $(1+\sqrt\rho)^2\le4\rho$ and $(\log\rho)^2\le16\rho$.
\end{proof}
For balanced scales $\mathsf n=\mathsf b$ and $\rho\ge2$, one call therefore
has error of order $\mathsf n/\rho$, whereas $m_\rho$ retuned calls, or
$\widetilde m_\rho$ calls with one constant multiplier, have error of order
$\mathsf n(\log\rho/\rho)^2$, and no further calls improve that order.
Against $m_\rho$ calls, one call loses at least the factor
$\rho/[2(m_\rho^2+1)]$.
Proposition~\ref{prop:fixed-gamma-separation} is the case $\rho=4$,
$\mathsf n=\mathsf b=1$: there \eqref{eq:spectral-one-call} returns $2/9$,
and its multiplier $1/8$ is $1/(2b)$. For unbalanced scales the same
displays apply, with $\mathsf n$ and $\mathsf b$ entering separately.
The constants are not optimized. Like the frontier itself, these are
statements about the supplied two-direction model and its trajectory class,
not lower bounds for drifting streams or for all causal learners.

\begin{figure}[t]
\centering
\begin{tikzpicture}
\begin{groupplot}[group style={group size=2 by 1,horizontal sep=1.8cm},width=.43\linewidth,height=4.2cm,tick label style={font=\scriptsize},yticklabel style={/pgf/number format/fixed,/pgf/number format/precision=2},label style={font=\small},title style={font=\small},legend style={font=\scriptsize,draw=none,fill=none,at={(0.5,-0.38)},anchor=north},legend cell align=left,grid=major,grid style={black!10}]
\nextgroupplot[title={(a) Retuning does not remove the gap},xlabel={Available exact calls},ylabel={Prediction error},xtick={1,2,4,6,8,10,12}]
\addplot[blue!65!black,mark=*,mark size=1pt] coordinates {(1,0.222222222222) (2,0.187708642449) (3,0.174894942227) (4,0.16825467657) (5,0.164197969583) (6,0.161463758495) (7,0.159496329339) (8,0.158012923021) (9,0.156854541455) (10,0.155924934808) (11,0.155162434218) (12,0.154525704285)};\addlegendentry{Constant multiplier}
\addplot[orange!85!black,dashed,mark=square*,mark size=1pt] coordinates {(1,0.222222222222) (2,0.187618803355) (3,0.174853558134) (4,0.16823348618) (5,0.164185860407) (6,0.161456235894) (7,0.159491351183) (8,0.158009463549) (9,0.156852042288) (10,0.155923071722) (11,0.155161008792) (12,0.154524589692)};\addlegendentry{Per-call retuning}
\addplot[gray,dotted] coordinates {(1,.147443395013)(12,.147443395013)};\addlegendentry{Limiting lower bound}
\nextgroupplot[title={(b) Changing covariance and drift},xlabel={Stage $i$},ylabel={Expected prediction error},xtick={0,3,6,9,12},scaled y ticks=false]
\addplot[blue!65!black,thick] coordinates {(0,0.0890852887376) (1,0.0597358811491) (2,0.0540065697919) (3,0.0702676953023) (4,0.0523002140754) (5,0.0504832695218) (6,0.0691542900155) (7,0.051941260017) (8,0.050427764116) (9,0.0690890919987) (10,0.0541903587644) (11,0.0595171591832) (12,0.10248642209)};\addlegendentry{Exact prediction}
\addplot[orange!85!black,only marks,mark=*,mark size=1pt,error bars/.cd,y dir=both,y explicit] coordinates {(0,0.0894274252181) +- (0,0.000440453652818) (1,0.0599390300775) +- (0,0.000410415361233) (2,0.0539642652665) +- (0,0.000375419871141) (3,0.0699947399304) +- (0,0.000391363725654) (4,0.0521607814914) +- (0,0.000325285054216) (5,0.0505173737132) +- (0,0.000316194962675) (6,0.0694663110479) +- (0,0.000363344284544) (7,0.0522439077004) +- (0,0.000320095867344) (8,0.0506510099781) +- (0,0.000317008614537) (9,0.069410211333) +- (0,0.000374963965556) (10,0.0543017287767) +- (0,0.000354772471967) (11,0.0592768606867) +- (0,0.000427093785955) (12,0.102203156636) +- (0,0.000600573157712)};\addlegendentry{Simulation}
\end{groupplot}
\end{tikzpicture}
\caption{(a) The two-direction model: feasible constant-multiplier upper bounds versus the attained per-call frontier; the former are not certified optima. The one-call optimum is $2/9$; two fixed-$\gamma=1/8$ calls give $0.1902$. (b) Noncommuting covariance, overlapping retention, and irregular arrivals: theory versus $50{,}000$ streams, with $\pm2$ standard errors. The terminal drift path matches the worst-case bound numerically. Details and oracle distinctions are in Appendix~\ref{app:aniso-experiment}.}
\label{fig:anisotropic-prediction}
\end{figure}
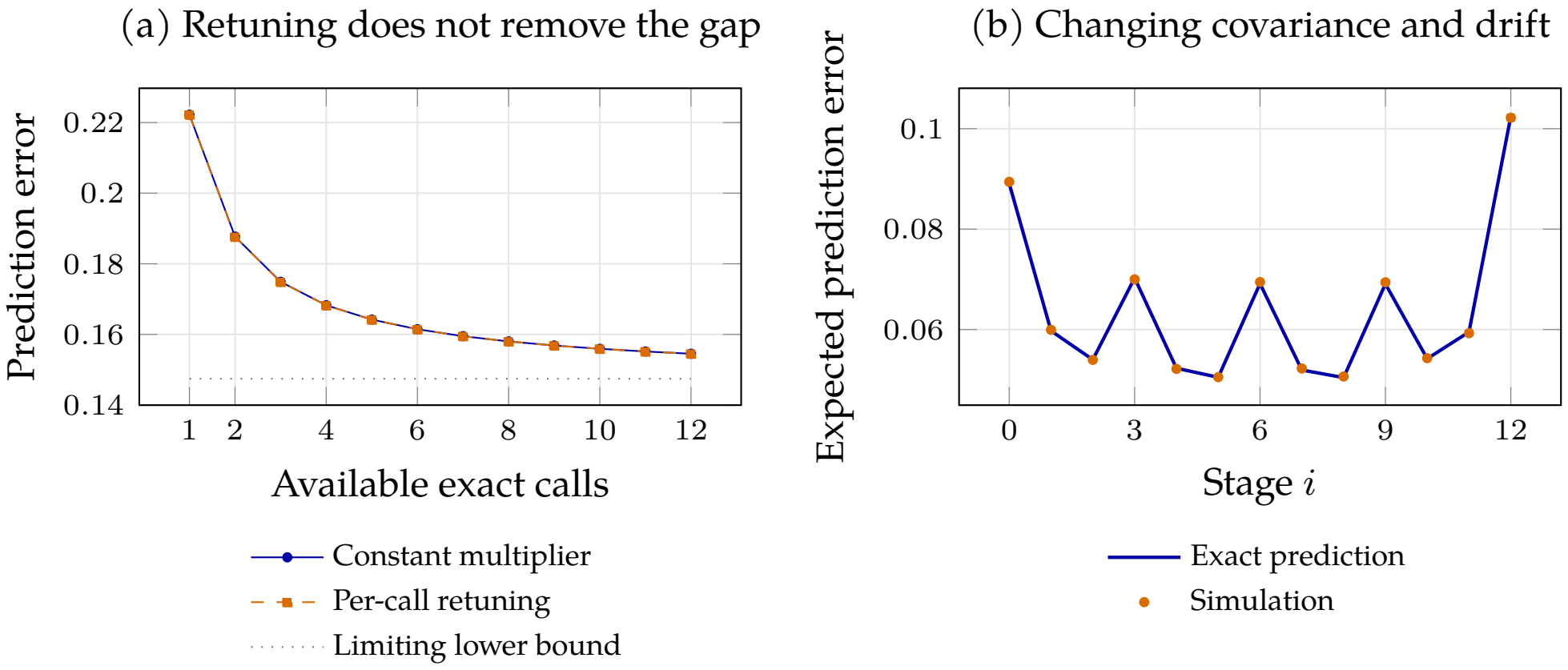

\section{Anisotropic prediction: complete checks and scope}\label{app:anisotropic}
The supporting quadratic results distinguish fixed gradient multipliers, freely retuned
multipliers, and planned effective proximal parameters. All three use exact
Euclidean ball minimization. Freely retuned multipliers include both other classes. Fixed multipliers
and deterministic proximal-parameter schedules need not contain one another;
none permits an arbitrary estimator after the final call.

\subsection{Exact realization and dependence on observations}
For $G\succ0$, minimizing $e^{+\top}Ge^+/2$ over the ball centered at $e$
gives, when the output is nonzero, $e-e^+=\lambda Ge^+$ with $\lambda>0$.
In an orthonormal eigenbasis, write $h$ for an eigenvalue and $e_h$ for
the corresponding coordinate. The radius equation in \eqref{eq:matrix-resolvent}
determines $\lambda$ uniquely because each squared coordinate displacement
$(\lambda h/(1+\lambda h))^2 e_h^2$ increases with $\lambda$ and at least
one coordinate is nonzero. Its norm ranges from zero to $\norm e$.
Conversely, any $\lambda>0$ gives a displacement strictly smaller than
$\norm e$ and the exact ball solution with radius in
\eqref{eq:matrix-planned-radius}. If $e=0$, no ratio is required.
A multiplier $\gamma\ge1/\lambda_{\min}(G)$ contains the center and solves
the empirical problem in one call. Hence an unrestricted tuning comparison
cannot have a nontrivial multi-call lower bound for empirical optimization
alone. Our lower bounds concern current prediction and a restricted output class.
Indeed, in the supplied two-direction model, projecting $s$ onto
$c+\operatorname{span}(U(0,1)^\top)$ recovers $\theta$ exactly. That postprocessing
is outside the comparison class. The positive floor is a limitation of
Euclidean scalar-radius BPM, not irreducible statistical uncertainty.

With fixed $\gamma$, the eigenvalues of $G$ and the coordinate magnitudes
of $e$ determine $\lambda$. Its dependence on noisy observations means that
conditioning on realized filters need not leave independent, centered
batch noises. In particular, the trace variance in
\eqref{eq:matrix-bias-variance} cannot be applied to such random filters.
The equality in \eqref{eq:matrix-linear-output} remains pathwise valid,
but taking its expectation then requires the joint law of filters and noises.
The proof uses independence across batches. Overlapping windows share
observations.

\subsection{The sharp drift path and how to use the certificate}
For a specified stage $i$, select a unit maximizer $u_*$ in
\eqref{eq:matrix-bias-variance}. Define $\operatorname{unit}(z):=z/\norm z$
for $z\ne0$ and $\operatorname{unit}(0):=0$. The path
\begin{equation}\label{eq:matrix-extremal-path}
\begin{aligned}
\theta_0&:=x_0-b_{\rm init}\operatorname{unit}(\mathsf F_i^\top H_i^{1/2}u_*),\\
\theta_{p+1}-\theta_p&:=-v\tau_p
\operatorname{unit}(\mathsf A_{ip}^\top H_i^{1/2}u_*)\quad(0\le p<i)
\end{aligned}
\end{equation}
attains the upper bound. All quantities defining it are deterministic,
chosen before observing any noise. Extend it constantly after stage $i$.
The path is allowed to depend on the supplied covariance sequence and policy,
as is usual for a worst-case bound; the learner receives no future coefficients.
For $i=0$ the increment sum is empty. Zero drift, zero initialization allowance,
and zero noise are included without limits. Gaussianity is unnecessary for
this expected-risk theorem: independent centered statistics with the specified
covariances suffice. The raw Gaussian regression model is a concrete realization.

If $\mathcal D$ is any supplied finite collection of retention/budget/planned-
parameter designs, each obeying the arrival capacities, define its score
\begin{equation}\label{eq:matrix-design-score}
J(\pi):=\max_{K\le i\le T}
\{\mathcal B_i(\pi)^2+\mathcal N_i(\pi)\},\qquad \pi\in\mathcal D.
\end{equation}
Selecting a minimizer of $J$ gives the smallest worst-stage expected error
\emph{within that collection}, since finite maximization over $i$ commutes
with the supremum over coefficient paths. This is an exact characterization,
not an efficient algorithm for the sphere maxima or continuous design problem.
The inequality $J(\pi)\le\varepsilon^2$ is equivalent to the specified
expected-accuracy requirement. If it fails, the path
\eqref{eq:matrix-extremal-path} at a failing stage is a matching counterexample.
No claim is made about simultaneous sample-path error, adaptive design chosen
from the noisy responses, or minimax optimality among all causal estimators.

\subsection{The two-eigenvalue frontier and boundary cases}
Theorem~\ref{thm:spectral-frontier} applies pointwise, even if a radius planner
has additional knowledge of the signal. For any nonterminal sequence, also
\begin{equation}\label{eq:spectral-full-envelope}
q^\rho\le\phi_m(q)\overset{\eqref{eq:spectral-jensen}}{\le}
q_b\le\phi_1(q),\qquad 0<q<1.
\end{equation}
The first inequality follows from $g(t)\le\rho t$, the second from
\eqref{eq:spectral-jensen}, and the last from
$g(s)+g(t)\ge g(s+t)$ for $s,t\ge0$. This last inequality follows from
concavity and $g(0)=0$. Equal positive proximal parameters attain the lower
finite-$m$ boundary. One positive parameter and the others zero attain the
upper boundary when unused calls are allowed; with positive calls only it is
a limit. Any terminal solve gives $q=q_b=0$; no calls give $q=q_b=1$.
The noise amplitude and signal amplitude are fixed, so all four sign pairs
have the same error for the attaining policy.

For $\mathsf n,\mathsf b>0$ the minimum defining $\mathcal L_m$ is attained
inside $(0,1)$. Near zero, $\phi_m(q)=\rho^{-m}q+o(q)$, so increasing $q$
from zero decreases the risk. At $q=1$, $\phi_m'(1)=\rho>0$, so moving
left also decreases it. Strict concavity of $g$ implies that
$m g(t/m)$ is strictly increasing in the integer $m$ for $t>0$; hence
\eqref{eq:spectral-frontier} proves strict improvement in the optimal risk.
As $m\to\infty$, $\phi_m(q)\to q^\rho$. The limiting risk has negative
right derivative at zero and positive left derivative at one, so its minimum
is interior. Its positive value follows because its nonnegative terms cannot
vanish at the same $q$ on the compact interval $[0,1]$. If $a=b$, every frontier is $\phi_m(q)=q$,
and the optimal error is $\mathsf n\mathsf b/(\mathsf n+\mathsf b)$,
independent of the budget. If either amplitude is zero, the optimal infimum
is zero (possibly requiring zero calls or a limiting zero radius); strict
improvement is no longer asserted.

\subsection{Policy quantifiers and the work hidden by radius realization}\label{app:policy-audit}
Theorem~\ref{thm:matrix-risk} fixes the design
$\pi:=(w_{ij},m_i,\lambda_{i,k})$ independently of the unknown coefficients
and responses. Its lower-bound quantifiers are
\begin{equation}\label{eq:matrix-sharp-quantifiers}
\forall\pi\quad\forall i\in\{0,\ldots,T\}\quad
\exists\theta^{\pi,i}\in\Theta:\qquad
\mathbb E_{\theta^{\pi,i}}\norm{x_{i+1}-\theta_i}_{H_i}^2
\overset{\eqref{eq:matrix-exact-risk}}{=}\mathcal B_i(\pi)^2+\mathcal N_i(\pi).
\end{equation}
The design and covariance path are supplied deterministic inputs. This does
not assert one adverse path for all policies, nor an optimum over all
policies. The selected path uses no realized observation noise. In particular,
\begin{equation}\label{eq:matrix-worst-stage}
\sup_{\theta\in\Theta}\max_{K\le i\le T}
\mathbb E_\theta\norm{x_{i+1}-\theta_i}_{H_i}^2
\overset{\eqref{eq:matrix-exact-risk}}{=}
\max_{K\le i\le T}\{\mathcal B_i^2+\mathcal N_i\}.
\end{equation}
This is a maximum of expectations, not an expectation of the maximum.
Choosing weights, budgets, or effective parameters from these noisy responses
invalidates the deterministic-kernel argument; conditioning on such a choice
does not restore its original noise law.

The planned policy requires the explicit Hessian $G_i$ in addition to the
current gradient. With $g:=\nabla f_i(y)$ and prescribed $\lambda>0$, solving
$(I+\lambda G_i)z=g$ gives both the radius $\lambda\norm z$ and the
next iterate $y-\lambda z$, by \eqref{eq:matrix-planned-gradient}.
Thus computing this radius already computes the proximal output; a subsequent
ball call is only a representation of that output. It is not an additional
source of computational efficiency. Forming retained sufficient statistics,
factoring matrices, solving these systems, selecting parameters, and solving
the sphere maximization are excluded work. The arriving-response budget
counts formal calls; physical-time feasibility with these costs charged is
not established. The support-function optimizer used to construct a worst-case
path is an analysis device, not information required by the learning update.

In the separate two-direction model, all of $a,b,N,B,c,U$ are supplied.
The optimum below uses the noise and signal magnitudes $N,B$; they are not
estimated from the two responses. Its attaining multipliers can
be computed before either sign is observed, using scalar formulas. This
stronger information assumption must accompany its use as a benchmark.

\subsection{Unique optimum and strict separation of the tuning classes}\label{app:strict-tuning}
Write $d_m(q):=\rho-(\rho-1)q^{1/m}$ for $0<q\le1$.
Differentiating the explicit frontier gives
\begin{equation}\label{eq:spectral-convexity}
\begin{aligned}
\phi_m(q)&\overset{\eqref{eq:spectral-frontier}}{=}q\,d_m(q)^{-m},\\
\phi_m'(q)&\overset{\eqref{eq:spectral-frontier}}{=}
\rho\,d_m(q)^{-m-1}>0,\\
\phi_m''(q)&\overset{\eqref{eq:spectral-frontier}}{=}
\frac{\rho(m+1)(\rho-1)}{m}
q^{1/m-1}d_m(q)^{-m-2}>0.
\end{aligned}
\end{equation}
Thus $q\mapsto\mathsf n(1-q)^2+\mathsf b\phi_m(q)^2$ is strictly convex.
Together with the endpoint derivative signs proved above, this shows that
$q_*$ is unique and is the unique root in $(0,1)$ of
\begin{equation}\label{eq:spectral-optimum-root}
\mathsf n(1-q_*)\overset{\text{optimality},\eqref{eq:spectral-frontier}}{=}
\mathsf b\,\phi_m(q_*)\phi_m'(q_*).
\end{equation}
Bisection on its strictly increasing risk derivative finds the global
minimum; a local scalar optimizer is not needed to certify the frontier.
The same argument makes $q_\infty$ unique: the limiting risk has negative
right derivative at zero and positive left derivative at one, and is
strictly convex. Its positive minimum follows by compactness because the
two nonnegative terms have no common zero. Also $\phi_m(q)>q^\rho$ for
$0<q<1$, so $\mathcal L_m>\mathcal L_\infty$ for every finite $m$.

For a common positive effective parameter $\lambda$, let
$e_k:=y_{i,k}-s$ in the two-direction comparison stage, initialized at $c$.
Exact quadratic updates give the sign-independent formula
\begin{equation}\label{eq:spectral-attaining-gamma}
\gamma_k
\overset{\eqref{eq:matrix-resolvent},\eqref{eq:matrix-planned-radius},\eqref{eq:spectral-model}}{=}
\lambda\sqrt{
\frac{(aN)^2(1+a\lambda)^{-2(k+1)}+(bB)^2(1+b\lambda)^{-2(k+1)}}
{(aN)^2(1+a\lambda)^{-2k}+(bB)^2(1+b\lambda)^{-2k}}}.
\end{equation}
This realizes the lower frontier without observing the signs or accessing the
unknown target. Define
$r_k:=(bB/(aN))^2[(1+a\lambda)/(1+b\lambda)]^{2k}$.
Since $0<a<b$ and $N,B,\lambda>0$, $r_k$ is strictly decreasing, and
\begin{equation}\label{eq:spectral-increasing-gamma}
\frac{\gamma_k^2}{\lambda^2}
\overset{\eqref{eq:spectral-attaining-gamma}}{=}
\frac{(1+a\lambda)^{-2}+r_k(1+b\lambda)^{-2}}{1+r_k}
<\frac{\gamma_{k+1}^2}{\lambda^2}.
\end{equation}
Indeed, the weighted average on the right decreases strictly with $r_k$
because $(1+a\lambda)^{-2}>(1+b\lambda)^{-2}$. Equal positive proximal
parameters therefore require strictly increasing gradient multipliers.

We now justify that nonattainment implies a strict gap, not merely an
unattained infimum. Set
$\Gamma:=\sqrt{N^2+B^2}/\sqrt{a^2N^2+b^2B^2}$.
Every $\gamma\ge\Gamma$ solves the first ball and has prediction error
$\mathsf n$. On $[0,\Gamma]$, each finite-call quadratic trajectory is
continuous in $\gamma$: the unique secular root is continuous for a
nonterminal call, its output tends to zero residual as the ball reaches
the center, and tends to the input residual as the radius tends to zero.
At zero input residual continuity follows from nonincrease of its norm.
Induction gives continuity after any fixed number of calls. At $\gamma=0$
interpret the output as the allowed zero-call output. All sign pairs have
the same error for a given multiplier and call count, since the secular
equation depends only on squared coordinate magnitudes. Consequently
$\mathcal C_m$ is the minimum over a compact interval and the finite set of
call counts $0,\ldots,m$; conditioning the chosen constant on the signs or
randomizing cannot improve it.

For $m\ge2$, fewer than $m$ calls have error at least
$\mathcal L_\ell>\mathcal L_m$ when $1\le\ell<m$; zero and terminal outputs
have errors $\mathsf b,\mathsf n>\mathcal L_m$. An $m$-call nonterminal
run could attain $\mathcal L_m$ only by equality in the strict Jensen step
\eqref{eq:spectral-jensen}, hence by equal positive $\lambda_k$.
Equation~\eqref{eq:spectral-increasing-gamma} rules this out for a constant
multiplier. Compact attainment proves $\mathcal C_m>\mathcal L_m$.
For $m=1$ the two policy classes coincide, giving $\mathcal C_1=\mathcal L_1$.
Both converge to $\mathcal L_\infty$ when the multiplier is retuned for each
budget, as in Proposition~\ref{prop:fixed-gamma-separation}. That statement
has quantifiers ``for each $m$, choose $\gamma_m$,'' not ``one $\gamma$
works optimally for all $m$.''

\subsection{A finite-budget bound for one constant multiplier}
Let $q_\infty\in(0,1)$ minimize \eqref{eq:spectral-limit} and put
$t_*:=-\log q_\infty>0$. Use one constant multiplier
$\gamma:=t_*/(am)$ for $m>\rho t_*$. Each nonzero residual then has
$\gamma/(1-a\gamma)\le\lambda_k\le\gamma/(1-b\gamma)$, as obtained by
bounding $\norm{\lambda_kG(I+\lambda_kG)^{-1}e}/\norm{Ge}$ between
$\lambda_k/(1+b\lambda_k)$ and $\lambda_k/(1+a\lambda_k)$.
For either eigenvalue $h\in\{a,b\}$, define
$S_h:=\sum_{k=0}^{m-1}\log(1+h\lambda_k)$ and $u_h:=ht_*/a$.
The elementary inequalities $z-z^2/2\le\log(1+z)\le z$ for $z\ge0$ give
\begin{equation}\label{eq:spectral-finite-exponent}
u_h-\frac{u_h^2}{2m}\le S_h\le
\frac{u_h}{1-\rho t_*/m},\qquad
|S_h-u_h|\le\frac{(\rho t_*)^2}{m(1-\rho t_*/m)}.
\end{equation}
Since $z\mapsto e^{-z}$ is 1-Lipschitz on $[0,\infty)$, and squaring
numbers in $[0,1]$ is 2-Lipschitz, the actual fixed-multiplier output obeys
\begin{equation}\label{eq:spectral-finite-risk}
\mathbb E\norm{y_{i,m}-\theta}_H^2
\overset{\eqref{eq:spectral-finite-exponent}}{\le}
\mathcal L_\infty+
\frac{2(\mathsf n+\mathsf b)(\rho t_*)^2}{m(1-\rho t_*/m)}.
\end{equation}
Here $y_{i,m}$ is the output after $m$ inner calls from $c$ at the specified
comparison stage $i$. For a desired excess $\varepsilon>0$, it suffices that
$m\ge2\rho t_*$ and
$m\ge4(\mathsf n+\mathsf b)(\rho t_*)^2/\varepsilon$.
The lower bound $\mathcal L_\infty$ matches this asymptotic guarantee.
No matching convergence rate is proved for this $O(1/m)$ upper bound.
For finite $m\ge2$ the lower frontier $\mathcal L_m$ is strictly
unattainable by one constant multiplier (Appendix~\ref{app:strict-tuning}).
The exact value of that constant-multiplier optimum remains unresolved.

\subsection{Rational verification of the strict two-call advantage}
For $h=(1,4)$ and residual magnitudes $e=(e_1,e_2)$, the increasing root
function at $\gamma=1/8$ is
\begin{equation}\label{eq:spectral-root-test}
F_e(\lambda):=\sum_{j=1}^2h_j^2e_j^2
\left[\frac{\lambda^2}{(1+h_j\lambda)^2}-\frac1{64}\right].
\end{equation}
Initially $e=(1,1/2)$, and direct rational substitution gives
$F_e(1/5)<0<F_e(41/200)$. The next residual magnitudes lie in
$[200/241,5/6]\times[25/91,5/18]$.
At $\lambda=9/50$ and $19/100$, the coefficient of $e_1^2$ is positive
and that of $e_2^2$ negative. Checking the four corners of that rectangle
gives respectively a negative and a positive value, enclosing the second
root by $9/50<\lambda_1<19/100$.
Consequently the low-direction residual is at least
$[(1+41/200)(1+19/100)]^{-1}$ and the high-direction residual is at most
$[2(1+4/5)(1+36/50)]^{-1}$. This proves
\eqref{eq:two-call-rational} without relying on numerical optimization.
For completeness, the extremal rational signs are
$F_{(1,1/2)}(1/5)=-5/5184$ and
$F_{(1,1/2)}(41/200)=48205875/30782000704$.
Over the four corners the largest value at $9/50$ is
$-5872489975/17543173310208$, and the smallest at $19/100$ is
$325624072975/171971752252608$. All signs are strict.
The exact one-call minimizer has $\lambda=1/2$ and
$\gamma=\sqrt{2/45}$. Thus the lower bound already allows the best
one-call retuning, including data-dependent or randomized choices.

\subsection{Covariance changes and the scope of the lower bound}
For any orthogonal $U$, the two-direction comparison is unchanged by rotating
all variables. To obtain noncommuting consecutive covariances, set the previous
stage covariance to $U R_\varphi\operatorname{diag}(a,b)R_\varphi^\top U^\top$,
where $R_\varphi$ is planar rotation, and the comparison-stage covariance to
$U\operatorname{diag}(a,b)U^\top$. For $0<|\varphi|<\pi/2$ these do not commute;
their operator-norm difference is $(b-a)|\sin\varphi|$, which can be arbitrarily
small. Make the preceding stage noiseless with coefficient $c$ and start at
$c$, so both comparison algorithms enter the new stage at $c$.
The coefficient displacement at the new stage has norm $B$; it obeys a
physical-time allowance whenever $v\tau\ge B$. The new-stage collection is
exactly the heteroscedastic, two-observation model
\eqref{eq:spectral-model}, not the Gaussian-response model of Theorem~\ref{thm:matrix-risk}.
The preceding covariance
has no effect on its already-optimal output $c$, so this embedding creates
no new tracking difficulty. The same separation holds without any covariance
change. It does not establish a computation lower bound caused by distribution
drift, nor a lower bound for the Gaussian model of Theorem~\ref{thm:matrix-risk}.

\subsection{Experiments that test the stated claims}\label{app:aniso-experiment}
The accompanying experiment uses exact quadratic ball solutions, solving the
monotone scalar radius equation to numerical precision. The two-direction
parameters are $(a,b,N,B)=(1,4,1,1/2)$ and all four sign cases have the same
risk. With two calls at $\gamma=1/8$, the measured risk is $0.1901923$;
the proved one-call optimum is $2/9=0.2222222$. Optimizing a constant
multiplier numerically gives $0.1877086$ for two calls. These numerical optima
are illustrations; the strict comparison is proved by rational bounds above.
The plotted lower curve is the attained frontier for per-call retuning.
Its global scalar optimum is independently checked by the unique root
\eqref{eq:spectral-optimum-root}. The constant-multiplier curve consists of
feasible upper bounds; local numerical tuning is not a proof of global optimality.

A separate experiment tests Theorem~\ref{thm:matrix-risk} over stages
$i=0,\ldots,12$ with $d=2$, $n=24$, $\sigma=1$, $x_0=0$,
$b_{\rm init}=0.4$, and $v=0.08$. Let $U_i$ rotate by $0.17i$ radians and set
$H_i:=U_i\operatorname{diag}(1,4+0.5\sin(0.3i))U_i^\top$.
The gaps repeat $(0.5,1,1.5)$, the call counts repeat $(1,2,3)$, and thus
$\kappa_i=2$ realizes all budgets. Retain the last $\min\{3,i+1\}$ batches
with equal weights and use $\lambda_{i,k}=0.6/m_i$. There is no prehistory.
The coefficient path is constructed by \eqref{eq:matrix-extremal-path} to
attain the terminal-stage worst-case bound. This path is fixed before noise
sampling, using the supplied horizon and policy.

The experiment generates $50{,}000$ independent sequences of the exact
Gaussian normal-equation statistics \eqref{eq:matrix-data}; these have the
same law as statistics from the stated raw-response batches. Overlapping
windows reuse the same sampled statistics. Actual calls with the multipliers
\eqref{eq:matrix-planned-radius} are checked independently against the radius
equation. The plot compares expected-risk formulas with Monte Carlo means
and tests the terminal worst-case equality. A $2^{20}$-point angular grid,
with the support function's operator-norm Lipschitz bound, places the
constructed terminal squared bias within $6\cdot10^{-7}$ of its global
maximum (numerical evaluation). The random seed is 20261123.
Neither experiment certifies approximate ball solves or wall-clock savings.
Proposition~\ref{prop:stream-inexact} addresses supplied error bounds rather
than the work needed to achieve them.

\subsection{What is inherited, and what the extension establishes}
The exact brox--prox relation and the gradient-scaled radius guarantee are
inherited from BPM~\cite{brox,sharper-bpm}. Carmon et
al.~\cite{ball-oracle} already study the ball-optimization oracle and its
unaccelerated iteration; their main focus is acceleration and oracle
complexity. Neumaier's Proposition~5.2
\cite{neumaier} gives the repeated-Tikhonov residual filter
$(1+\lambda h)^{-m}$. Marteau~\cite[Eq.~(1.5), Section~3.2, Example~3]{marteau}
explicitly analyzes spectral bias and variance and the effect of iteration
count. These precedents already explain why several regularization steps
can differ from retuning one. Our product-filter representation and the
existence of such differences are not new principles. The exponential filter
$e^{-tG}$ is likewise the classical asymptotic-regularization limit.
Minimax filtering with bounded driving inputs has an established history
\cite{minimax-filter}.

Theorem~\ref{thm:matrix-risk} is a policy-specific calculation: unroll a linear
estimator, aggregate repeated batch usage before computing variance, and use
support functions to maximize deterministic drift. Its contribution is an
exact certificate in the specified retention/arrival model, with an explicit
attaining path; the risk decomposition and support-function mechanism are
standard. It does not identify an optimal general radius policy or a lower
bound for learning from a given amount of data or computation.

Theorem~\ref{thm:spectral-frontier} and Proposition~\ref{prop:fixed-gamma-separation}
make a narrower comparison: the explicit frontier of sequential Euclidean
BPM outputs in the supplied two-observation model, its equality conditions,
the strict gap for a constant gradient multiplier, and the rational two-call
separation. Proposition~\ref{prop:spectral-rate} adds rates in $\rho$ for
logarithmic call budgets. The log-resolvent concavity argument is elementary. We have not
identified these exact gradient-multiplier comparisons in the cited sources.
They refine the correspondence
between BPM tuning and classical regularization rather than establish an
unrestricted statistical-computational lower bound. The signal direction is
supplied and a projection solves the illustrative prediction problem; hence
its positive BPM floor is entirely a trajectory restriction. A covariance
switch can accompany this static example without causing the separation.

The sharp comparison is therefore narrower than the continual-learning
question that motivates it.
Outstanding questions include fixed-multiplier risk under general noisy
covariance drift, data-driven policy choice without supplied signal parameters,
and actual costs. Approximate solvers and historical-task preservation remain
separate research tasks.

\section{Finite total movement}\label{sec:adaptive-finite}
For $g:\R^d\to\R$, define
$\operatorname{osc}(g):=\sup_{x,z\in\R^d}(g(x)-g(z))$, allowing infinity.
Let the current risk $R_i:\R^d\to\R$ attain its minimum. A supplied
finite $b_i\ge0$ with
\begin{equation}\label{eq:adaptive-mismatch}
\operatorname{osc}(R_i-f_i)\le b_i
\end{equation}
gives, for a minimizer $z_i$ of $R_i$,
\begin{equation}\label{eq:adaptive-risk-transfer}
\begin{aligned}
R_i(x)-R_i(z_i)
&\le f_i(x)-\min f_i+\operatorname{osc}(R_i-f_i)\\
&\overset{\eqref{eq:adaptive-mismatch}}{\le}f_i(x)-\min f_i+b_i,
\end{aligned}
\end{equation}
by subtracting $f_i$ at $x$ and $z_i$. Regression uses a sharper comparison.
\begin{theorem}[Drift pays for cumulative optimization error]\label{thm:adaptive-variation}
Under Assumptions~\ref{ass:adaptive} and~\ref{ass:drift}, for every integer
$T\ge0$, put $V_T:=\sum_{j=-1}^{T-1}\delta_j$. Then
\begin{equation}\label{eq:adaptive-dynamic-energy}
\begin{aligned}
E_T^2+2\gamma\sum_{i=0}^T m_i\Delta_i
&\le\delta_{-1}^2+\sum_{i=0}^{T-1}(2E_i\delta_i+\delta_i^2)
\le V_T^2.
\end{aligned}
\end{equation}
An empty sum is zero. In particular, if
$V:=\sum_{j=-1}^{\infty}\delta_j<\infty$, then
\begin{equation}\label{eq:adaptive-summability}
\sum_{i=0}^{\infty}m_i\Delta_i\le\frac{V^2}{2\gamma},\qquad
\Delta_i\longrightarrow0.
\end{equation}
For each $\zeta>0$, the total call budget assigned to stages with
$\Delta_i>\zeta$ is at most $V^2/(2\gamma\zeta)$.
If \eqref{eq:adaptive-mismatch} also holds, current excess risk is at most
$\Delta_i+b_i$; it tends to zero when $b_i\to0$.
All these conclusions hold for every exact ball-minimizer selection.
\end{theorem}
\begin{proof}
Use the geometric switch bound \eqref{eq:switch}. With $E_{-1}=0$, it and \eqref{eq:adaptive-stage-energy} give
\begin{equation}\label{eq:adaptive-switch-energy}
E_i^2+2\gamma m_i\Delta_i
\overset{\eqref{eq:adaptive-stage-energy},\eqref{eq:switch}}{\le}
(E_{i-1}+\delta_{i-1})^2\qquad(i\ge0).
\end{equation}
At $i=0$ the incoming distance is exactly $\delta_{-1}$, so the same
inequality holds. Summation telescopes the squares and proves the first
inequality in \eqref{eq:adaptive-dynamic-energy}. Moreover,
\begin{equation}\label{eq:adaptive-path-distance}
E_i\overset{\eqref{eq:adaptive-switch-energy}}{\le}
\sum_{j=-1}^{i-1}\delta_j.
\end{equation}
Substituting this in the drift sum gives the telescoping expansion of
$V_T^2$, proving the second inequality. Let $T\to\infty$ and use $m_i\ge1$
to obtain summability and $\Delta_i\to0$. For stages with
$\Delta_i>\zeta$, sum $m_i\zeta<m_i\Delta_i$; the asserted bound follows.
Finally apply \eqref{eq:adaptive-risk-transfer} at $x=x_{i+1}$.
\end{proof}
A late displacement can delay accuracy: the theorem bounds the number of
inaccurate stages, not their last index. Neither finite attainment nor distance
convergence is asserted.

\section{Scalar tracking floors and arrival budgets}\label{app:scalar-clock}
\begin{corollary}[Tracking floors and physical-time budgets]\label{cor:adaptive-clock}
In Theorem~\ref{thm:adaptive-contraction}, let $0<q<1$ and assume
$\delta_i\le\delta$ for $i\ge0$, with a constant budget $m$.
Put $Q:=q^m$. Then
\begin{equation}\label{eq:adaptive-constant-envelope}
E_i\le Q^{i+1}\bar\delta_{-1}
+\frac{Q\delta(1-Q^i)}{1-Q},\qquad
\limsup_{i\to\infty}\Delta_i\le
\frac{\mathsf C_m(q)\delta^2}{(1-Q)^2}.
\end{equation}
If \eqref{eq:adaptive-mismatch} holds with a fixed finite $\bar b\ge0$ and
$b_i\le\bar b$, current excess
risk has limit superior at most the last bound plus $\bar b$. Any strictly
larger tolerance is met at every sufficiently late stage; equality to the
limiting upper bound alone does not certify a finite deadline.

For arbitrary arrival times and rates, use
$m_i=\lfloor\kappa_i\tau_i\rfloor\ge1$ in
\eqref{eq:adaptive-linear-envelope}. If $\delta_i\le v\tau_i$ and $e>0$
is a desired distance tolerance, the sufficient maintenance conditions are
\begin{equation}\label{eq:adaptive-clock-budget}
q^{m_0}\bar\delta_{-1}\le e,\qquad
q^{m_{i+1}}(e+v\tau_i)\le e\quad(i\ge0).
\end{equation}
The latter condition is ensured by
\begin{equation}\label{eq:adaptive-clock-log}
m_{i+1}\overset{\eqref{eq:adaptive-clock-budget}}{\ge}
\left\lceil\frac{\log(1+v\tau_i/e)}{-\log q}\right\rceil.
\end{equation}
These guarantee $E_i\le e$ at every stage end. Gap and prediction accuracy
are then checked using \eqref{eq:adaptive-linear-envelope} and
$\mathsf C_{m_i}(q)\widehat D_i^2+b_i$.
\end{corollary}
\begin{proof}
Solving the affine recursion \eqref{eq:adaptive-linear-envelope} with
$\bar\delta_i=\delta$ gives the displayed distance bound. Its incoming
limit is at most $\delta/(1-Q)$, so the gap estimate in
Theorem~\ref{thm:adaptive-contraction} proves the limit-superior claim.
Add $b_i$ using \eqref{eq:adaptive-risk-transfer}. For irregular arrivals,
induct on \eqref{eq:adaptive-clock-budget}; taking logarithms gives
\eqref{eq:adaptive-clock-log}. Drift over interval $i$ is repaired by
computation in interval $i+1$.
\end{proof}

\section{Complete tracking proofs and further consequences}\label{app:adaptive-proofs}
\subsection{Initialization and the linear-model interpretation}
The initialization and supplied-allowance identities used throughout are
\begin{equation}\label{eq:initial-displacement}
\delta_{-1}\overset{\text{Assumption~\ref{ass:drift}}}{=}\dist(x_0,S_0).
\end{equation}
\begin{equation}\label{eq:intro-admissible}
\delta_i\le\bar\delta_i\qquad(i\ge-1).
\end{equation}
For a nonzero gradient and $r(x)=\gamma\norm{\nabla f(x)}$, the linear-model
identity is
\begin{equation}\label{eq:adaptive-linear-model}
\argmin_{\norm{z-x}\le r(x)}
\{f(x)+\langle\nabla f(x),z-x\rangle\}
\overset{\eqref{eq:adaptive-linear-direction}}{=}
\{x-\gamma\nabla f(x)\}.
\end{equation}
This identity alone is not a descent guarantee. If
$\norm{\nabla f(x)-\nabla f(z)}\le L\norm{x-z}$ for all $x,z$ and $L>0$,
then the familiar condition $0<\gamma\le1/L$ gives descent for the gradient
step. No such upper-gradient bound is imposed on exact brox calls.

\subsection{Proof of Lemma~\ref{lem:adaptive-energy}}
\begin{proof}
If $\nabla f(x)=0$, then $x$ is optimal and the radius is zero. If $u$ is
optimal, both terms on the left of \eqref{eq:adaptive-energy} vanish.
Otherwise the radius $r_x:=\gamma\norm{\nabla f(x)}$ is positive, the
output lies on the boundary, and ball optimality gives
$\nabla f(u)=\lambda(x-u)$ for some $\lambda>0$. This proves the identity
in \eqref{eq:adaptive-prox}. Gradient monotonicity and Cauchy--Schwarz give
\begin{equation}\label{eq:adaptive-gradient-monotone}
\norm{\nabla f(x)}\,r_x
\ge\langle\nabla f(x),x-u\rangle
\ge\langle\nabla f(u),x-u\rangle
\overset{\eqref{eq:adaptive-prox}}{=}\norm{\nabla f(u)}\,r_x.
\end{equation}
Thus $\eta\ge\gamma$. The proximal characterization follows from the
unconstrained first-order optimality condition. For any $s\in S$, convexity
and the identity in \eqref{eq:adaptive-prox} yield
\begin{equation}\label{eq:adaptive-fejer}
\begin{aligned}
\norm{x-s}^2
&\overset{\eqref{eq:adaptive-prox}}{=}
\norm{u-s}^2+2\eta\langle\nabla f(u),u-s\rangle+\norm{x-u}^2\\
&\ge\norm{u-s}^2+2\eta\{f(u)-\min f\}+\norm{x-u}^2.
\end{aligned}
\end{equation}
Choose $s$ nearest to $x$, lower-bound $\norm{u-s}$ by $\dist(u,S)$, use
$\eta\ge\gamma$, and discard the last nonnegative term. This proves
\eqref{eq:adaptive-energy}. The parameter $\eta$ and the gradient at $u$
are used only in the proof; the algorithm need not compute them.
\end{proof}
\subsection{Proof of Proposition~\ref{prop:adaptive-static}}
\begin{proof}
Sum \eqref{eq:adaptive-energy} over the stage. The objective values are
nonincreasing because every ball contains its center, so
$\Delta_{i,k}\ge\Delta_i$ for $k\le m_i$. This proves
\eqref{eq:adaptive-stage-energy}.

Here is a direct proof of the inherited constant $1/4$. Suppress the stage
index and write $z_0,\ldots,z_m$ for its iterates. If $z_m$ is optimal,
there is nothing to prove. Otherwise no preceding output is optimal, and
\eqref{eq:adaptive-prox} gives
$z_{j-1}-z_j=\eta_j g_j$, where $g_j:=\nabla f(z_j)$ and $\eta_j\ge\gamma$.
Put $h_j:=f(z_j)-\min f$, $G_j:=\norm{g_j}$, and
$\Lambda:=\sum_{j=1}^m\eta_j$. The norms $G_j$ are nonincreasing by
\eqref{eq:adaptive-gradient-monotone}. Convexity gives
\begin{equation}\label{eq:adaptive-static-descent}
h_{j-1}-h_j\overset{\eqref{eq:adaptive-prox}}{\ge}\eta_jG_j^2.
\end{equation}
Summing these differences and using $G_\ell\ge G_m$ gives
\begin{equation}\label{eq:adaptive-static-gap-sum}
h_j\overset{\eqref{eq:adaptive-static-descent}}{\ge}
h_m+G_m^2\sum_{\ell=j+1}^m\eta_\ell.
\end{equation}
For $s$ nearest to $z_0$, put $d:=\norm{z_m-s}$. Summing
\eqref{eq:adaptive-fejer} relative to this fixed $s$ yields
\begin{equation}\label{eq:adaptive-static-four}
\begin{aligned}
\dist(z_0,S)^2
&\overset{\eqref{eq:adaptive-fejer}}{\ge}
d^2+2\sum_{j=1}^m\eta_jh_j+\sum_{j=1}^m\eta_j^2G_j^2\\
&\overset{\eqref{eq:adaptive-static-gap-sum}}{\ge}
d^2+2\Lambda h_m+\Lambda^2G_m^2
\ge4\Lambda h_m.
\end{aligned}
\end{equation}
For the last inequality, convexity gives $h_m\le G_md$, and
$d^2+\Lambda^2G_m^2\ge2\Lambda G_md\ge2\Lambda h_m$.
Since $\Lambda\ge\gamma m$, \eqref{eq:adaptive-static-rate} follows.
\end{proof}
\subsection{Persistent drift and lower growth}\label{sec:adaptive-persistent}
\begin{assumption}[Supplied lower growth profiles]\label{ass:adaptive-growth}
For each $i\ge0$, a continuous nondecreasing function
$\chi_i:[0,\infty)\to[0,\infty)$ with $\chi_i(0)=0$ is supplied and satisfies
\begin{equation}\label{eq:adaptive-growth}
f_i(x)-\min f_i\ge\chi_i(\dist(x,S_i))\qquad(x\in\R^d).
\end{equation}
The zero function is permitted. No upper growth or gradient-Lipschitz
bound is assumed.
\end{assumption}
For $D\ge0$, define $\mathcal P_i(D)$ as the unique $u\ge0$ satisfying
$u^2+2\gamma\chi_i(u)=D^2$. The left side is continuous and strictly
increasing from zero to infinity, so this map exists, is increasing, and
is at most the identity. Superscripts mean composition, with
$\mathcal P_i^0(D):=D$. For integers $m\ge1$, set
\begin{equation}\label{eq:adaptive-profile-maps}
\mathcal H_{i,m}(D):=\min_{1\le\ell\le m}
\frac{\{\mathcal P_i^{m-\ell}(D)\}^2}{4\gamma\ell}.
\end{equation}
\begin{theorem}[Drift, computation, and prediction envelopes]\label{thm:adaptive-envelope}
Under Assumptions~\ref{ass:adaptive}, \ref{ass:drift}, and
\ref{ass:adaptive-growth}, let finite supplied allowances satisfy
$\delta_i\le\bar\delta_i$ for all $i\ge-1$. Define
\begin{equation}\label{eq:adaptive-envelope}
\widehat D_0:=\bar\delta_{-1},\qquad
\widehat E_i:=\mathcal P_i^{m_i}(\widehat D_i),\qquad
\widehat D_{i+1}:=\widehat E_i+\bar\delta_i\quad(i\ge0).
\end{equation}
Then, for every $i\ge0$ and every exact selection,
\begin{equation}\label{eq:adaptive-envelope-guarantee}
D_i\le\widehat D_i,\qquad E_i\le\widehat E_i,\qquad
\Delta_i\le\mathcal H_{i,m_i}(\widehat D_i).
\end{equation}
If \eqref{eq:adaptive-mismatch} holds, then
\begin{equation}\label{eq:adaptive-prediction-envelope}
R_i(x_{i+1})-\min R_i
\le\mathcal H_{i,m_i}(\widehat D_i)+b_i.
\end{equation}
Thus an upper bound at most $\zeta$ on the last term of
\eqref{eq:adaptive-envelope-guarantee} for all $i\ge I$ answers Learning
problem~\ref{prob:adaptive}; the same test on $K,\ldots,T$ certifies a
finite-horizon deadline. The prediction test includes the additional $b_i$.
\end{theorem}
\begin{proof}
For one call on $f_i$ with incoming and outgoing distances $D,E$,
\begin{equation}\label{eq:adaptive-profile-step}
E^2+2\gamma\chi_i(E)
\overset{\eqref{eq:adaptive-growth},\eqref{eq:adaptive-energy}}{\le}D^2,
\qquad E\le\mathcal P_i(D).
\end{equation}
Iterate this increasing map and use \eqref{eq:switch} to prove the first
two bounds by induction, including initialization. Before the last $\ell$
calls of stage $i$, the distance is at most
$\mathcal P_i^{m_i-\ell}(\widehat D_i)$. Applying
\eqref{eq:adaptive-static-rate} to those calls and minimizing over $\ell$
proves the gap bound. Equation~\eqref{eq:adaptive-risk-transfer} gives the
prediction bound. All envelopes use supplied deterministic bounds, not
future observed gradients or exact minimizers.
\end{proof}

\subsection{The zero-growth specialization}
With $\chi_i\equiv0$, the theorem still gives the unconditional finite-stage
bound
\begin{equation}\label{eq:adaptive-no-growth}
\Delta_i
\overset{\eqref{eq:adaptive-envelope},\eqref{eq:adaptive-profile-maps}}{\le}
\frac{(\bar\delta_{-1}+\sum_{j=0}^{i-1}\bar\delta_j)^2}{4\gamma m_i}.
\end{equation}
It may deteriorate under persistent drift. A positive lower growth profile
can keep the distance envelope bounded and make a fixed budget useful.

\subsection{Proof of Theorem~\ref{thm:adaptive-contraction}}
\begin{proof}
Quadratic growth in \eqref{eq:adaptive-energy} gives
$(1+\gamma\mu)E^2\le D^2$ for each call, proving the first factor.
For strong convexity, consider a nonoptimal output $u$. With
$r_x=\gamma\norm{\nabla f(x)}$, strong monotonicity gives
\begin{equation}\label{eq:adaptive-strong-gradient}
\begin{aligned}
\norm{\nabla f(x)}\,r_x
&\ge\langle\nabla f(x),x-u\rangle\\
&\ge\langle\nabla f(u),x-u\rangle+\mu r_x^2
\overset{\eqref{eq:adaptive-prox}}{=}
\norm{\nabla f(u)}\,r_x+\mu r_x^2.
\end{aligned}
\end{equation}
Hence $\norm{\nabla f(u)}\le(1-\gamma\mu)\norm{\nabla f(x)}$.
A nonoptimal output is impossible when $\gamma\mu\ge1$. If
$0<\gamma\mu<1$, \eqref{eq:adaptive-prox} therefore yields
$\eta\ge\gamma/(1-\gamma\mu)$. Let $s$ be the unique minimizer.
Strong monotonicity relative to $s$ gives
\begin{equation}\label{eq:adaptive-strong-distance}
\begin{aligned}
\norm{x-s}\,\norm{u-s}
&\ge\langle x-s,u-s\rangle\\
&\overset{\eqref{eq:adaptive-prox}}{=}
\norm{u-s}^2+\eta\langle\nabla f(u),u-s\rangle
\ge(1+\eta\mu)\norm{u-s}^2.
\end{aligned}
\end{equation}
Dividing and substituting the lower bound on $\eta$ gives
$E\le(1-\gamma\mu)D$. An optimal output satisfies either claimed
contraction automatically. Repeated contraction and \eqref{eq:switch}
prove the envelope. Applying \eqref{eq:adaptive-static-rate} to every
possible final block of $\ell$ calls proves the stated gap bound.
\end{proof}
\subsection{Products and superlinear lower growth}
The general envelope also permits stage-dependent growth profiles, not just
a common $q$. Under a common $q$, its explicit form is
\begin{equation}\label{eq:adaptive-products}
\widehat E_i
\overset{\eqref{eq:adaptive-linear-envelope}}{=}
\bar\delta_{-1}\prod_{k=0}^iQ_k+
\sum_{j=0}^{i-1}\bar\delta_j\prod_{k=j+1}^iQ_k.
\end{equation}
Each past displacement is multiplied by the contractions produced by all
subsequent available calls. This is how irregular computation enters the
accuracy certificate; elapsed physical time controls the drift separately.

\begin{corollary}[Persistent drift under superlinear growth]\label{cor:adaptive-power-growth}
Under Assumption~\ref{ass:adaptive}, suppose
$f_i(x)-\min f_i\ge c\dist(x,S_i)^p$ for every $x,i$, with fixed $c>0$
and $p>1$. Use $m$ calls per stage and assume $\delta_i\le\delta$ for
$i\ge0$. For any $e>0$ satisfying
\begin{equation}\label{eq:adaptive-power-tube}
2\gamma mc e^p>2e\delta+\delta^2,
\end{equation}
every initialization eventually has $E_i\le e$ at all subsequent stages
and $\Delta_i\le(e+\delta)^2/(4\gamma m)$ at all sufficiently late stages.
Such an $e$ exists for every finite $\delta$.
\end{corollary}
\begin{proof}
Let $J_m(D)$ be the unique nonnegative solution $u$ of
$u^2+2\gamma mc u^p=D^2$. The stage energy and growth assumption give
\begin{equation}\label{eq:adaptive-power-map}
E_{i+1}\overset{\eqref{eq:adaptive-stage-energy},\eqref{eq:switch}}{\le}
J_m(E_i+\delta).
\end{equation}
For $t\ge e$, \eqref{eq:adaptive-power-tube} and $p>1$ imply
$2\gamma mc t^p>2t\delta+\delta^2$, hence $J_m(t+\delta)<t$.
The map is increasing and continuous, so $[0,e]$ is invariant. If $E_0>e$,
the positive continuous function $t-J_m(t+\delta)$ has a positive minimum
on $[e,E_0]$. Each stage remaining in that interval decreases the error by
at least this minimum, so entry occurs after finitely many stages. Once
inside, the next incoming distance is at most $e+\delta$, and
\eqref{eq:adaptive-static-rate} gives the gap bound. Finally, the left side
of \eqref{eq:adaptive-power-tube} grows faster with $e$ than the right side.
\end{proof}
This covers, for example, translates of $c\norm{x}^p$. They are
convex and differentiable for $p>1$, but their gradients are not globally
Lipschitz when $p\ne2$. No claim of necessity or optimal constants is made
for the supplied growth profiles.

\subsection{Gradient-scaled balls: a quadratic illustration}\label{app:adaptive-example}
This calculation concerns the protocol \eqref{eq:adaptive-brox}.
It explains why Learning problem~\ref{prob:adaptive}
uses an accuracy tolerance and an objective class with quantitative information.

\begin{proposition}[Exact adaptive calls on scalar quadratics]\label{prop:adaptive-quadratic}
Fix $\gamma>0$, an integer $m\ge1$, and $0<\lambda<1/\gamma$.
For the scalar objective $f_i(x):=\lambda(x-s_i)^2/2$, one update of
\eqref{eq:adaptive-brox} satisfies
\begin{equation}\label{eq:adaptive-quadratic-step}
y_{i,k+1}-s_i\overset{\eqref{eq:adaptive-brox}}{=}(1-\gamma\lambda)(y_{i,k}-s_i).
\end{equation}
Consequently a stationary target is approached geometrically and is never
attained from a nonoptimal initial point in finitely many calls.
For targets $s_i:=i\delta$ with $\delta>0$, initialize $x_0=0$ and use $m$
calls per stage. Put $q:=(1-\gamma\lambda)^m\in(0,1)$. Then
\begin{equation}\label{eq:adaptive-quadratic-lag}
E_i\overset{\eqref{eq:adaptive-quadratic-step}}{=}\frac{q\delta(1-q^i)}{1-q},\qquad
\lim_{i\to\infty}\{f_i(x_{i+1})-\min f_i\}
\overset{\eqref{eq:adaptive-quadratic-step}}{=}\frac{\lambda}{2}\left(\frac{q\delta}{1-q}\right)^2.
\end{equation}
For fixed $\gamma,m,\delta>0$, this limiting gap is unbounded as
$\lambda\downarrow0$, although all these sequences have identical target
motion and zero initial error.
\end{proposition}
\begin{proof}
The radius at a center $y$ is $\gamma\lambda|y-s_i|<|y-s_i|$ whenever
$y\ne s_i$. The minimizer on the resulting interval is its endpoint toward
$s_i$, proving \eqref{eq:adaptive-quadratic-step}; at $y=s_i$ the update
stays there. Repeated multiplication by $1-\gamma\lambda\in(0,1)$ proves
the stationary assertion. For the moving target the parameter always lies
at or to its left. With $D_i=s_i-x_i\ge0$, the recursions are
\[
E_i\overset{\eqref{eq:adaptive-quadratic-step}}{=}qD_i,
\qquad D_{i+1}=E_i+\delta,\qquad D_0=0.
\]
Solving them gives \eqref{eq:adaptive-quadratic-lag}. Finally,
$1-q\sim m\gamma\lambda$ as $\lambda\downarrow0$, so the limiting gap is
asymptotic to $\delta^2/(2m^2\gamma^2\lambda)$ and diverges. Thus target
motion alone supplies no uniform accuracy level for this class.
\end{proof}

\section{Notation and reading guide}\label{app:notation}
The main causal model is defined in Section~\ref{sec:stream-model}; its
statistical and budget results are in Sections~\ref{sec:stream-minimax}
and~\ref{sec:stream-computation}, with the noisy matching specialization in
Section~\ref{sec:noisy-matching}. The supporting appendices change assumptions
only when stated. The same stage convention is used throughout: $x_i$ enters the optimization
of $f_i$ and $x_{i+1}$ leaves it. Both $D_i$ and $E_i$ measure distance to
$\argmin f_i$, before and after those calls, respectively. In regression,
$s_i$ and $\theta_i$ are different targets; exact recovery of $s_i$
does not identify the population target.

Table~\ref{tab:notation} groups the key notation by model and points to its
definition. An appendix extension replaces the objective or assumptions
only as stated in that extension. Local proof variables are introduced where
used; they are not additional algorithm inputs. Scalar $\mathsf A_i$ in the
noisy proof is an age, whereas $A_i$ always denotes a feature matrix in that model.

We use $\overline B_c(x)=\{y\in\R^d:\norm{y-x}\le c\}$ for a closed
Euclidean ball ($c\ge0$) and $\mathbb S^{d-1}=\{u:\norm u=1\}$ for the
unit sphere. A map power denotes repeated composition, with its zeroth
power the identity. Empty sums are zero. All unspecific stage indices are
nonnegative integers.

\begingroup
\small
\setlength{\tabcolsep}{4pt}
\renewcommand{\arraystretch}{1.13}
\begin{longtable}{@{}p{.23\linewidth}p{.56\linewidth}p{.16\linewidth}@{}}
\caption{Key symbols, meanings, and definition locations. Rows identify the relevant model when a symbol has a local meaning.}\label{tab:notation}\\
\toprule
Symbol & Meaning & Definition\\
\midrule
\endfirsthead
\multicolumn{3}{@{}l}{\textit{Table~\ref{tab:notation} continued}}\\
\toprule
Symbol & Meaning & Definition\\
\midrule
\endhead
\midrule
\multicolumn{3}{r@{}}{\textit{Continued on the next page}}\\
\endfoot
\bottomrule
\endlastfoot
\multicolumn{3}{@{}l}{\textbf{Causal regression and current-prediction benchmark}}\\*[3pt]
$A_j,Y_j,H_j,c_j$ & Features, responses, feature Gram matrix, and response sufficient statistic of batch $j$. & \eqref{eq:stream-data}, \eqref{eq:stream-loss}\\
$\Theta_v$, $v$ & Deterministic coefficient paths with Euclidean speed at most $v$ per physical time; unrestricted initial coefficient. & \eqref{eq:stream-paths}\\
$\mu,L,\chi$ & Supplied covariance eigenvalue bounds and ratio $\chi=L/\mu$. & Assumption~\ref{ass:stream-data}\\
$\nu^2,\mathsf s$ & $\sigma^2/n$ and $d\sigma^2/n$, respectively. & Section~\ref{sec:stream-model}\\
$\mathfrak R_i$, $\overline{\mathfrak R}_N$ & Minimax current risk and minimax average risk over all causal estimators. & \eqref{eq:stream-minimax-def}, \eqref{eq:stream-average-def}\\
$a_i,\ell_i$ & Positive noise--age balance root and physical-time cutoff $t_i-a_i/v$ for $v>0$. & \eqref{eq:stream-root}\\
$\mathcal J_i,h_i$ & Retained suffix and its number of batches. & \eqref{eq:stream-root}\\
$M_i,G_i,s_i$ & Sum and average of retained covariance matrices; retained empirical minimizer. & \eqref{eq:stream-loss}\\
$b_i,q_i$ & Statistical RMS envelope and exact-call contraction factor. & \eqref{eq:stream-b-envelope}\\
$d_i,U_i,m_i^{\rm req}$ & Incoming/outgoing RMS certificates and sufficient calls. & \eqref{eq:stream-rms-recursion}, \eqref{eq:stream-needed-calls}\\
$\varepsilon_{i,k},\mathsf E_i,\beta_i$ & RMS bounds on call errors, their geometrically weighted sum, and the floor under uniform errors. & Proposition~\ref{prop:stream-inexact}\\
$\bar\gamma,e_i^*$ & Multiplier cap and sharp noiseless tracking error under that cap. & Proposition~\ref{prop:stream-cap}\\
$\Psi_i,\Phi_N,Z$ & Irregular-window scale, equal-clock scale, and persistent average-error scale. & \eqref{eq:stream-window-scale}, \eqref{eq:stream-average-def}\\
\addlinespace[6pt]
\multicolumn{3}{@{}l}{\textbf{Noisy isotropic fixed/capped policies}}\\*[3pt]
$a,B,\Theta_{v,B}$ & Scalar feature curvature; initial error bound; paths respecting that bound and speed $v$. & Definition~\ref{def:noisy-policy}\\
$z_j,w_{ij},\gamma_\star,\Pi_m$ & Batch estimate; response-independent nonnegative retention weights; fixed multiplier or cap; one of the two permitted policy classes. & Definition~\ref{def:noisy-policy}\\
$Q_i,F_i,K_{ij}$ & Actual stage residual; initial-point mass; coefficient of noisy batch $j$ in output $i$. & \eqref{eq:noisy-kernel}\\
$\mathsf T_i,T_i^{\min},\mathsf A_i$ & Physical mean age relative to $t_i$, its cap-based lower bound, and update-age $\mathsf A_i=\mathsf T_i/\tau$ for equal gaps. & Proposition~\ref{prop:noisy-clock}, \eqref{eq:noisy-irregular-floor}\\
$\underline Q_i,\underline F_i$ & Full-cap residual allowed by budget $m_i$ and its product; lower bounds for the actual $Q_i,F_i$. & \eqref{eq:noisy-clock-cap}, \eqref{eq:noisy-irregular-floor}\\
$Q_\star,\mathsf L_m,\mathsf a,Z_{\rm iso},r_\star$ & Equal-clock full-budget residual (distinct from $Q_i$), extra age in updates, squared drift scale, statistical risk scale, and reference window size. & \eqref{eq:noisy-scales}\\
$\mathcal R_m(\Pi_m),h_m,\mathsf V_h(Q)$ & Optimal asymptotic worst-path risk in the specified class; prescribed window; exact noise variance factor. & \eqref{eq:noisy-policy-risk}--\eqref{eq:noisy-window-variance}\\
$\Xi,\mathcal E_m^{\rm cur}$ & Independent random element for response-independent controls; asymptotic current-only prediction risk. & Proposition~\ref{prop:noisy-randomized}, \eqref{eq:noisy-current-risk}\\
$\alpha,h_m^\alpha$ & Factor by which the planned $r_\star$ is misspecified, and the window planned with it. & Corollary~\ref{cor:noisy-misspecified}\\
$\mathcal E_{h,m},\bar{\mathcal E},h_{\rm c},\bar m$ & Risk of a fixed uniform window $h$ with all $m$ calls; its value at $Q_\star=0$ for a real window; threshold window; first budget at which a further call raises this risk. & Corollary~\ref{cor:noisy-window-threshold}\\
$a_k,a',J$ & Fixed anisotropic covariance: its eigenvalues, the largest one below $a_1$, and the coordinates of lowest curvature. & Corollary~\ref{cor:aniso-late-steps}\\
$q_k,Q_k,\mathsf L_{k,m}$ & Residual factor of one step and of $m$ steps in coordinate $k$; its extra age in updates. & \eqref{eq:aniso-step-factor}, \eqref{eq:aniso-scales}\\
$\mathsf a_1,\mathcal N_{h,m},\varepsilon_{h,m},\mathcal R^H_{h,m}$ & Squared drift scale of the highest curvature; limiting variance; excess age in the upper bound; worst-path risk over $\Theta_{v,B}$. & \eqref{eq:aniso-scales}--\eqref{eq:aniso-risk}\\
$W,q,\mathsf L_j,\xi_j$ & Maximum window length, residual of one fixed step, delay after $j$ calls and corresponding effective window length $1+2\mathsf L_j$. & \eqref{eq:limit-scales}\\
$\Pi^{\rm all}_{m,W},\Pi^{\rm fix}_{m,W},\Pi^{\rm cap}_{m,W}$ & Policies restricted to the last $W$ batches, with all calls at the fixed step size, optional calls at that size, or adjustable step sizes up to the cap. & Proposition~\ref{prop:window-limit}\\
\addlinespace[6pt]
\multicolumn{3}{@{}l}{\textbf{Geometry and mathematical conventions}}\\*[3pt]
$d$, $\R^d$ & Positive integer parameter dimension and its Euclidean space. & Section~\ref{sec:adaptive-question}\\
$\norm{x}$, $\langle x,y\rangle$ & Euclidean norm and inner product; $x^\top$ is transpose. & Section~\ref{sec:adaptive-question}\\
$[u]_+$ & Positive part $\max\{u,0\}$ of a real number. & Section~\ref{sec:adaptive-question}\\
$\dist(x,S)$, $P_Sx$ & Distance to $S$; unique Euclidean projection when $S$ is nonempty, closed, and convex. & Section~\ref{sec:adaptive-question}\\
$\operatorname{excess}(S,T)$ & $\sup_{s\in S}\dist(s,T)$; directed displacement, potentially infinite and not symmetric. & Assumption~\ref{ass:drift}\\
$\overline B_c(x)$, $\mathbb S^{d-1}$ & Closed radius-$c$ ball centered at $x$; unit sphere. & This appendix\\
$I$, $H\preceq G$, $H\succ0$ & Identity; $G-H$ positive semidefinite; $H$ symmetric positive definite. & Section~\ref{sec:stream-model}\\
$\lambda_{\min}(H)$, $\lambda_{\max}(H)$ & Smallest and largest eigenvalues of symmetric $H$; largest divided by smallest defines its condition number when $H\succ0$. & Section~\ref{sec:stream-model}\\
$H^{1/2}$, $\norm{x}_H$ & Symmetric positive-definite square root; $\sqrt{x^\top Hx}$ for $H\succ0$. & Section~\ref{sec:stream-model}; Appendix~\ref{sec:matrix-prediction}\\
$\mathbb E$, $\mathbb P$, $\operatorname{Cov}$, $\operatorname{tr}$ & Expectation, probability, covariance (cross-covariance with two arguments), and matrix trace. & Regression models\\
$\mathcal N(0,V)$ & Centered Gaussian law with covariance $V$. & \eqref{eq:stream-data}\\
$\lfloor u\rfloor$, $\lceil u\rceil$ & Greatest integer at most $u$; least integer at least $u$. & \eqref{eq:stream-clock}, \eqref{eq:stream-needed-calls}\\
\addlinespace[6pt]
\multicolumn{3}{@{}l}{\textbf{Stage protocol and errors}}\\*[3pt]
$i$, $t_i$, $\tau_i$ & Stage index, update time, and gap $t_{i+1}-t_i$; stage $i$ uses $f_i$. & \eqref{eq:adaptive-brox}, \eqref{eq:time-budget}\\
$m_i$, $m$ & Positive integer number of calls in stage $i$; constant-budget specialization. & \eqref{eq:stream-clock}, \eqref{eq:time-budget}\\
$x_i$, $y_{i,k}$, $x_{i+1}$ & Stage input, iterate after $k$ calls on $f_i$, and final output $y_{i,m_i}$, which starts the next stage. & \eqref{eq:adaptive-brox}\\
$f_i$, $S_i$ & Actual optimized objective, held fixed within stage $i$, and its minimizer set $\argmin f_i$. & Section~\ref{sec:adaptive-question}\\
$D$, $D_i$, $E_i$ & Generic input distance for a static stage; incoming and outgoing distances for stage $i\ge0$. At stage zero the incoming distance is $\delta_{-1}$. & \eqref{eq:errors}\\
$S_{-1}$, $\delta_{-1}$, $\bar\delta_{-1}$ & Initialization set $\{x_0\}$; actual initial error $\dist(x_0,S_0)$; its supplied upper bound. & \eqref{eq:initial-displacement}, \eqref{eq:intro-admissible}\\
$E_{-1}$ & Auxiliary outgoing error, defined as zero to include initialization in the tracking recursion. & \eqref{eq:errors}\\
$\delta_i$, $\bar\delta_i$, $\delta$ & For $i\ge0$: actual displacement from $S_i$ to $S_{i+1}$; its supplied upper bound; common bound on these subsequent displacements. For singletons, $\delta_i=\norm{s_{i+1}-s_i}$. & Assumption~\ref{ass:drift}, \eqref{eq:intro-admissible}\\
$V$ & Total displacement including initialization. & Theorem~\ref{thm:adaptive-variation}\\
$v$ & Upper bound on minimizer-set drift per unit of physical time: $\delta_i\le v\tau_i$ for $i\ge0$. It is not a per-call bound. & Corollary~\ref{cor:adaptive-clock}\\
$\kappa_i$, $\kappa$ & Exact calls per unit of physical time during stage $i$; constant-rate specialization. Each call takes $1/\kappa_i$ time units. & \eqref{eq:time-budget}\\
\addlinespace[6pt]
\multicolumn{3}{@{}l}{\textbf{Gradient-scaled tracking and prediction}}\\*[3pt]
$\gamma$, $r_{i,k}$ & Positive scale, fixed except in the explicitly retuned models, and radius $\gamma\norm{\nabla f_i(y_{i,k})}$ at the current inner iterate. & \eqref{eq:adaptive-brox}\\
$\mathcal F$, $\zeta$ & Supplied differentiable convex objective class and positive optimization-gap tolerance. & Learning problem~\ref{prob:adaptive}\\
$I$, $K$, $T$ (accuracy) & Run-dependent eventual-accuracy index; supplied first required stage; final stage of a finite horizon. & Learning problem~\ref{prob:adaptive}\\
$\Delta_{i,k}$, $\Delta_i$ & Objective gaps after inner call $k$ and at stage end, measured relative to $\min f_i$. & \eqref{eq:adaptive-gaps}\\
$\eta$, $\Lambda$ & Effective proximal parameter for a nonoptimal exact call; sum of these parameters in a static-stage proof. Neither is an extra algorithm input. & \eqref{eq:adaptive-prox}, Proposition~\ref{prop:adaptive-static}\\
$V_T$ & Initial error plus all target displacements preceding the end of stage $T$. & Theorem~\ref{thm:adaptive-variation}\\
$\mathcal P_i$, $\mathcal H_{i,m}$ & Scalar distance map from supplied lower growth; last-iterate loss envelope using a split of $m$ calls. & \eqref{eq:adaptive-profile-maps}\\
$\widehat D_i$, $\widehat E_i$ & Certified incoming and outgoing distance envelopes for the adaptive protocol. & \eqref{eq:adaptive-envelope}\\
$\mu$, $q$, $Q_i$ & Supplied uniform growth or strong-convexity parameter; one-call and $m_i$-call contraction factors. & Theorem~\ref{thm:adaptive-contraction}\\
$\mathsf C_m(q)$ & Static loss coefficient after distance contraction and a final block of calls. & \eqref{eq:adaptive-linear-constants}\\
$\lambda$, $q$ (scalar example) & Curvature and per-stage factor $(1-\gamma\lambda)^m$, local to the appendix illustration. & Proposition~\ref{prop:adaptive-quadratic}\\
$\operatorname{osc}(g)$ & $\sup_{x,y}(g(x)-g(y))$, allowing infinity; ignores additive constants. & Appendix~\ref{sec:adaptive-finite}\\
$\chi_i$ & Lower objective-growth function; $\chi_i^{-1}$ is the inverse when specified. & \eqref{eq:adaptive-growth}\\
\addlinespace[6pt]
\multicolumn{3}{@{}l}{\textbf{Changing-covariance prediction and retuning}}\\*[3pt]
$w_{ij}$, $\mathsf C_{ij}$ & Pre-noise retention weight and its normal-equation matrix weight. & \eqref{eq:matrix-data}\\
$z_j$, $\eta_j$, $\Sigma_j$ & Batch coefficient estimate, centered estimation noise, and its covariance in the matrix model. & \eqref{eq:matrix-data}\\
$\lambda_{i,k}$, $\gamma_{i,k}$ & Precommitted effective parameter and realized gradient multiplier; the general radius-planning solve already computes the next iterate. & \eqref{eq:matrix-planned-radius}\\
$\mathsf Q_i$, $\mathsf F_i$, $\mathsf K_{ij}$ & Stage residual matrix, initial-state matrix, and total matrix weight of batch $j$ at stage $i$. Sans-serif $\mathsf Q_i$ differs from the earlier scalar $Q_i$. & \eqref{eq:matrix-kernels}\\
$\mathsf A_{ip}$, $\mu_i$ & Matrix weight of coefficient increment $p$; expected current coefficient error. & \eqref{eq:matrix-kernels}, \eqref{eq:matrix-bias-variance}\\
$b_{\rm init}$, $\Theta$, $v$ & Initial current-coefficient error allowance, admissible deterministic coefficient paths, and coefficient drift per physical time. & Theorem~\ref{thm:matrix-risk}\\
$\mathcal B_i$, $\mathcal N_i$ & Exact worst-case bias norm and expected prediction variance for a planned policy. & \eqref{eq:matrix-bias-variance}\\
$c$, $U$, $N$, $B$ & Incoming point, rotation, noise amplitude, and signal amplitude in the separate two-direction model. & \eqref{eq:spectral-model}\\
$\rho$, $\mathsf n$, $\mathsf b$ & Eigenvalue ratio $b/a$, low-direction noise weight $aN^2$, and high-direction signal weight $bB^2$, local to Section~\ref{sec:anisotropic-frontier}. & \eqref{eq:spectral-frontier}\\
$m_\rho,\widetilde m_\rho$ & Sufficient two-direction call counts for per-call retuning and one constant multiplier. & Proposition~\ref{prop:spectral-rate}\\
$\phi_m$, $\mathcal L_m$, $\mathcal C_m$, $\mathcal L_\infty$ & Spectral frontier; optimal risk with per-call retuning; minimum with one multiplier held constant within a comparison stage and at most $m$ calls; common limiting lower bound after retuning for each budget. The scalar $\mathcal C_m$ here differs from the old capture set $\mathcal C_m(H,r)$. & Theorem~\ref{thm:spectral-frontier}, \eqref{eq:spectral-limit}\\
$q_*$, $q_\infty$, $\gamma_k$ & Unique optimal low-curvature residual factors at finite and limiting budgets; the attaining per-call multipliers in the two-direction model increase strictly. & \eqref{eq:spectral-optimum-root}, \eqref{eq:spectral-attaining-gamma}\\
\end{longtable}
\endgroup

\paragraph{Success criteria and resources.}
The main criteria are expected current prediction error in
\eqref{eq:stream-minimax-def} and worst-path limiting risk in
\eqref{eq:noisy-policy-risk}. In the supporting convex theory, sustained
optimization accuracy is \eqref{eq:adaptive-accuracy}. These criteria are different.
A \emph{terminal} call has an output in its current minimizer set;
\emph{nonterminal} and \emph{nonoptimal output} mean the opposite.

\section{Open directions and disclosure}\label{app:discussion}
The main paper separates information limits from restrictions on optimization
trajectories. Its causal retention rule matches the all-estimator statistical
scale up to conditioning factors. One unrestricted exact call reaches that
scale. Under a prescribed small multiplier or cap, the noisy isotropic theorem
instead characterizes the additional lag cost within universal factors over
response-independent positive-weight policies. These are different comparison
classes, and none supplies an inner-solve runtime lower bound.

The priority extension is a matching noisy theory for changing anisotropic
covariances and response-dependent retention or tuning. The existing general
RMS certificate is sufficient, and the spectral call-count bounds of
Proposition~\ref{prop:spectral-rate} concern a narrower two-direction family;
neither closes this gap. Corollary~\ref{cor:noisy-misspecified} covers
constant-factor errors in the supplied drift and noise levels. Adaptation to
unknown levels,
singular batch designs, realistic solve costs, and historical-task preservation
also remain unresolved. The supporting convex theory separately gives
growth-based tracking and finite-total-movement guarantees without an upper
curvature bound.

\paragraph{Inexact BPM.}\label{par:inexact-bpm}
Proposition~\ref{prop:stream-inexact} admits additive call errors with supplied
bounds in the certificate of Theorem~\ref{thm:stream-budget}; the errors may
depend on the data and on one another. Abdikarimova et
al.~\cite{perturbed-bpm} treat ball-solve errors for one fixed objective.
For inexact stochastic proximal steps, Tovmasyan et al.~\cite{tovmasyan2025revisiting}
assume a bound on the gradient norm of the proximal subproblem that decreases
with the number of inner iterations. Inexact tracking for general convex
objectives, without the contraction of Lemma~\ref{lem:stream-contract}, remains
open, as does the work needed to certify inner accuracy.
\paragraph{Use of AI-assisted tools.}
AI-assisted tools were used in developing mathematical arguments, preparing
experimental code, and restructuring the manuscript. This use includes
proposed proof constructions, not only language editing. The mathematical
claims are supported by the explicit proofs and numerical checks reported
here; responsibility for verification, originality, and the submitted work
rests with the authors.


\begin{thebibliography}{99}
\bibitem{brox}
K. Gruntkowska, H. Li, A. Rane, and P. Richt\'{a}rik.
\newblock The Ball-Proximal (=``Broximal'') Point Method: a New Algorithm,
Convergence Theory, and Applications.
\newblock arXiv:2502.02002, 2025, version 2.
\newblock \url{https://arxiv.org/abs/2502.02002}.
\bibitem{sharper-bpm}
P. Richt\'{a}rik and H. Li.
\newblock A Sharper Theory of Ball-Proximal Optimization: Convergence and
Radius Selection.
\newblock arXiv:2609.35147, 2026.
\newblock \url{https://arxiv.org/abs/2609.35147}.
\bibitem{hall-willett}
E. Hall and R. Willett. Dynamical Models and Tracking Regret in Online Convex Programming.
\emph{Proceedings of ICML}, PMLR 28(1):579--587, 2013.
\url{https://proceedings.mlr.press/v28/hall13.html}.
\bibitem{averaged-tracking}
A. Simonetto.
\newblock Time-Varying Convex Optimization via Time-Varying Averaged Operators.
\newblock arXiv:1704.07338, 2017.
\newblock \url{https://arxiv.org/abs/1704.07338}.
\bibitem{memory-cl}
X. Chen, C. Papadimitriou, and B. Peng.
\newblock Memory Bounds for Continual Learning.
\newblock \emph{FOCS}, 2022.
\newblock \url{https://arxiv.org/abs/2204.10830}.
\bibitem{perfect-memory-cl}
J. Knoblauch, H. Husain, and T. Diethe.
\newblock Optimal Continual Learning has Perfect Memory and is NP-hard.
\newblock \emph{ICML}, PMLR 119:5327--5337, 2020.
\newblock \url{https://proceedings.mlr.press/v119/knoblauch20a.html}.
\bibitem{dpp-cl}
N. Shah, G. Arya, B. N. Bharath, and R. Prasad.
\newblock Theoretical Foundations of Continual Learning via Drift-Plus-Penalty.
\newblock \emph{Transactions on Machine Learning Research}, 2026;
arXiv:2606.08452v1.
\newblock \url{https://arxiv.org/abs/2606.08452v1}.
\bibitem{ideal-cl}
L. Peng, P. V. Giampouras, and R. Vidal.
\newblock The Ideal Continual Learner: An Agent That Never Forgets.
\newblock \emph{ICML}, PMLR 202:27585--27610, 2023.
\newblock \url{https://proceedings.mlr.press/v202/peng23a.html}.
\bibitem{distributional-drift}
J. Cutler, D. Drusvyatskiy, and Z. Harchaoui.
\newblock Stochastic optimization under distributional drift.
\newblock \emph{Journal of Machine Learning Research}, 24(147):1--56, 2023.
\newblock \url{https://jmlr.org/papers/v24/21-1410.html}.

\bibitem{marteau}
C. Marteau.
\newblock Risk hull method for spectral regularization in linear statistical inverse problems.
\newblock \emph{ESAIM: Probability and Statistics}, 14:409--434, 2010.
\newblock \url{https://doi.org/10.1051/ps/2009011}.
\bibitem{neumaier}
A. Neumaier.
\newblock Solving ill-conditioned and singular linear systems: a tutorial on regularization.
\newblock \emph{SIAM Review}, 40(3):636--666, 1998.
\newblock \url{https://doi.org/10.1137/S0036144597321909}.
\bibitem{tikhonov-2024}
W. Chang, N. D'Ascenzo, and Q. Xie.
\newblock A relaxed iterated Tikhonov regularization for linear ill-posed inverse problems.
\newblock \emph{Journal of Mathematical Analysis and Applications}, 530(2):127754, 2024.
\newblock \url{https://doi.org/10.1016/j.jmaa.2023.127754}.
\bibitem{minimax-filter}
A. J. Krener and W. Kang.
\newblock Linear time invariant minimax filtering.
\newblock \emph{Annual Reviews in Control}, 35(2):166--171, 2011.
\newblock \url{https://doi.org/10.1016/j.arcontrol.2011.10.006}.

\bibitem{donoho-recovery}
D. L. Donoho.
\newblock Statistical estimation and optimal recovery.
\newblock \emph{The Annals of Statistics}, 22(1):238--270, 1994.
\newblock \url{https://doi.org/10.1214/aos/1176325367}.
\bibitem{mazzetto-drift}
A. Mazzetto and E. Upfal.
\newblock Nonparametric Density Estimation under Distribution Drift.
\newblock \emph{ICML}, PMLR 202:24251--24270, 2023.
\newblock \url{https://proceedings.mlr.press/v202/mazzetto23a.html}.
\bibitem{moroshko-drift}
E. Moroshko and K. Crammer.
\newblock A Last-Step Regression Algorithm for Non-Stationary Online Learning.
\newblock \emph{AISTATS}, PMLR 31:451--462, 2013.
\newblock \url{https://proceedings.mlr.press/v31/moroshko13a.html}.
\bibitem{rar}
Y. Zhang, B. Pfahringer, E. Frank, A. Bifet, N. J. S. Lim, and Y. Jia.
\newblock A Simple but Strong Baseline for Online Continual Learning: Repeated Augmented Rehearsal.
\newblock \emph{NeurIPS}, 35, 2022.
\newblock \url{https://arxiv.org/abs/2209.13917}.
\bibitem{budgeted-cl}
A. Prabhu, H. A. Al Kader Hammoud, P. Dokania, P. H. S. Torr, S.-N. Lim, B. Ghanem, and A. Bibi.
\newblock Computationally Budgeted Continual Learning: What Does Matter?
\newblock \emph{CVPR}, 3698--3707, 2023.
\newblock \url{https://arxiv.org/abs/2303.11165}.
\bibitem{realtime-cl}
Y. Ghunaim, A. Bibi, K. Alhamoud, M. Alfarra, H. A. Al Kader Hammoud, A. Prabhu, P. H. S. Torr, and B. Ghanem.
\newblock Real-Time Evaluation in Online Continual Learning: A New Hope.
\newblock \emph{CVPR}, 2023.
\newblock \url{https://arxiv.org/abs/2302.01047}.
\bibitem{ljung-tracking}
L. Ljung and S. Gunnarsson.
\newblock Adaptation and tracking in system identification---A survey.
\newblock \emph{Automatica}, 26(1):7--21, 1990.
\newblock \url{https://doi.org/10.1016/0005-1098(90)90154-A}.
\bibitem{nonstationary}
O. Besbes, Y. Gur, and A. Zeevi.
\newblock Non-Stationary Stochastic Optimization.
\newblock \emph{Operations Research}, 63(5):1227--1244, 2015.
\newblock \url{https://arxiv.org/abs/1307.5449}.
\bibitem{zinkevich}
M. Zinkevich. Online Convex Programming and Generalized Infinitesimal Gradient Ascent.
\emph{Proceedings of ICML}, 2003.
\url{https://www.cs.cmu.edu/afs/cs.cmu.edu/Web/People/maz/publications/ICML03.pdf}.
\bibitem{cl-survey}
L. Wang, X. Zhang, H. Su, and J. Zhu.
\newblock A Comprehensive Survey of Continual Learning: Theory, Method and Application.
\newblock \emph{IEEE Transactions on Pattern Analysis and Machine Intelligence}, 46(8):5362--5383, 2024.
\newblock \url{https://doi.org/10.1109/TPAMI.2024.3367329}.
\bibitem{parsimony}
Y. Ma, D. Tsao, and H.-Y. Shum.
\newblock On the Principles of Parsimony and Self-Consistency for the Emergence of Intelligence.
\newblock \emph{Frontiers of Information Technology \& Electronic Engineering}, 23(9):1298--1323, 2022.
\newblock \url{https://doi.org/10.1631/FITEE.2200297}.
\bibitem{helmbold-long}
D. P. Helmbold and P. M. Long.
\newblock Tracking Drifting Concepts by Minimizing Disagreements.
\newblock \emph{Machine Learning}, 14(1):27--45, 1994.
\newblock \url{https://doi.org/10.1007/BF00993161}.
\bibitem{tsybakov}
A. B. Tsybakov.
\newblock \emph{Introduction to Nonparametric Estimation}.
\newblock Springer, 2009.
\newblock \url{https://doi.org/10.1007/b13794}.
\bibitem{ball-oracle}
Y. Carmon, A. Jambulapati, Q. Jiang, Y. Jin, Y. T. Lee, A. Sidford, and K. Tian.
\newblock Acceleration with a Ball Optimization Oracle.
\newblock \emph{NeurIPS}, 33, 2020.
\newblock \url{https://proceedings.neurips.cc/paper/2020/hash/dba4c1a117472f6aca95211285d0587e-Abstract.html}.
\bibitem{perturbed-bpm}
A. Abdikarimova, A. Mahran, and P. Richt\'{a}rik.
\newblock Convergence Guarantees for the Broximal Point Method under Perturbations.
\newblock arXiv:2611.01933v1, 2026.
\newblock \url{https://arxiv.org/abs/2611.01933v1}.
\bibitem{inexact-tracking}
A. Ajalloeian, A. Simonetto, and E. Dall'Anese.
\newblock Inexact Online Proximal-gradient Method for Time-varying Convex Optimization.
\newblock \emph{American Control Conference}, 2020; arXiv:1910.02018v4.
\newblock \url{https://arxiv.org/abs/1910.02018v4}.
\bibitem{forgetting-linear}
I. Evron, E. Moroshko, R. Ward, N. Srebro, and D. Soudry.
\newblock How catastrophic can catastrophic forgetting be in linear regression?
\newblock \emph{COLT}, PMLR 178:4028--4079, 2022.
\newblock \url{https://proceedings.mlr.press/v178/evron22a.html}.
\bibitem{optimal-cl}
R. Levinstein, A. Attia, M. Schliserman, U. Sherman, D. Soudry, T. Koren, and I. Evron.
\newblock Optimal Rates in Continual Linear Regression via Increasing Regularization.
\newblock \emph{NeurIPS}, 38, 2025.
\newblock \url{https://proceedings.neurips.cc/paper_files/paper/2025/hash/5712575413bb58ae6c7a17aa4f2d64a2-Abstract-Conference.html}.
\bibitem{memory-statistics}
H. Li, J. Wu, and V. Braverman.
\newblock Memory-Statistics Tradeoff in Continual Learning with Structural Regularization.
\newblock \emph{ICLR}, 2026.
\newblock \url{https://arxiv.org/abs/2504.04039}.
\bibitem{mnist}
Y. LeCun, L. Bottou, Y. Bengio, and P. Haffner.
\newblock Gradient-based learning applied to document recognition.
\newblock \emph{Proceedings of the IEEE}, 86(11):2278--2324, 1998.
\newblock \url{https://doi.org/10.1109/5.726791}.
\bibitem{richtarik2024unified}
Peter Richt{\'a}rik, Abdurakhmon Sadiev, and Yury Demidovich.
\newblock A unified theory of stochastic proximal point methods without
smoothness.
\newblock \href{https://arxiv.org/abs/2405.15941}{\emph{arXiv preprint arXiv:2405.15941}}, 2024.
\bibitem{demidovich2023guide}
Yury Demidovich, Grigory Malinovsky, Igor Sokolov, and Peter Richt{\'a}rik.
\newblock
  \href{https://proceedings.neurips.cc/paper_files/paper/2023/hash/484d254ff80e99d543159440a06db0de-Abstract-Conference.html}%
  {A guide through the zoo of biased SGD}.
\newblock \emph{Advances in Neural Information Processing Systems},
volume~36, pages~\mbox{23158--23171}, 2023.
\bibitem{demidovich2026distance}
Yury Demidovich, Abhishek Chakraborty, Grigory Malinovsky, Angelia Nedi{\'c}, and
Peter Richt{\'a}rik.
\newblock Distance-Aware Muon: Adaptive Step Scaling for Normalized Optimization.
\newblock \href{https://arxiv.org/abs/2605.18999}{\emph{arXiv~preprint arXiv:2605.18999}}, 2026.
\bibitem{malinovsky2026byzantine}
Grigory Malinovsky, Yury Demidovich, and Peter Richt{\'a}rik.
\newblock Byzantine-Robust Muon: Resilient Momentum Orthogonalization for
Distributed Learning.
\newblock \href{https://arxiv.org/abs/2611.13137}{\emph{arXiv preprint arXiv:2611.13137}}, 2026.
\bibitem{malinovskiy2020local}
Grigory Malinovskiy, Dmitry Kovalev, Elnur Gasanov, Laurent Condat, and Peter Richt{\'a}rik.
\newblock \href{https://proceedings.mlr.press/v119/malinovskiy20a.html}%
  {From local SGD to local fixed-point methods for federated learning}.
\newblock In \emph{International Conference on Machine Learning}, pages
6692--6701. PMLR, 2020.
\bibitem{tovmasyan2025revisiting}
Zhirayr Tovmasyan, Grigory Malinovsky, Laurent Condat, and Peter Richt{\'a}rik.
\newblock Revisiting stochastic proximal point methods: Generalized smoothness and
similarity.
\newblock \href{https://arxiv.org/abs/2502.03401}{\emph{arXiv preprint arXiv:2502.03401}}, 2025.
\end{thebibliography}
\end{document}